\documentclass[10pt,twocolumn,letterpaper]{article}

\usepackage[pagenumbers]{cvpr}

\usepackage{cuted} %

\usepackage{currfile} %

\usepackage{caption} %

\usepackage{microtype}

\usepackage{tikz}
\usetikzlibrary{arrows.meta,positioning,calc}
\usepackage{pifont}

\definecolor{cvprblue}{rgb}{0.21,0.49,0.74}
\usepackage[pagebackref,breaklinks,colorlinks,allcolors=cvprblue]{hyperref}

\title{CondGaze: Field-Mediated Gaze Forecasting and Generation in Video}

\author{
Tuan-Anh Le$^{1}$ \quad Anh Mai Vu$^{1}$ \quad Son Thai Ly$^{1}$ \quad Carol C. Wu$^{2}$ \quad Ngan Le$^{3}$ \quad
Hien Van Nguyen$^{1}$\\[0.4em]
{\small $^{1}$University of Houston \quad $^{2}$The University of Texas MD Anderson Cancer Center \quad
$^{3}$University of Arkansas}\\[0.3em]
{\small\tt tle99@cougarnet.uh.edu, mvu9@cougarnet.uh.edu, stly@cougarnet.uh.edu,}\\
{\small\tt ccwu1@mdanderson.org, thile@uark.edu, hvnguy35@central.uh.edu}
}

\begin{document}
\maketitle
\begin{strip}
\centering
\vspace{-2.2em}
\begin{tikzpicture}[x=1cm, y=1cm,
  arr/.style={-{Stealth[length=4pt]}, draw=black!75, line width=0.6pt},
  img/.style={inner sep=0, draw=black!55, line width=0.4pt},
  head/.style={font=\scriptsize\bfseries, text=black!85, anchor=south, inner sep=2pt},
  capt/.style={font=\scriptsize, text=black!75, align=center, inner sep=1pt},
  lever/.style={draw=orange!75!black, fill=orange!7, rounded corners=3pt, line width=0.5pt},
  txt/.style={font=\scriptsize, text=black!85, align=left, anchor=north west, inner sep=0}]
\node[img, anchor=south west] (video) at (2.6,1.78) {\includegraphics[height=1.4cm]{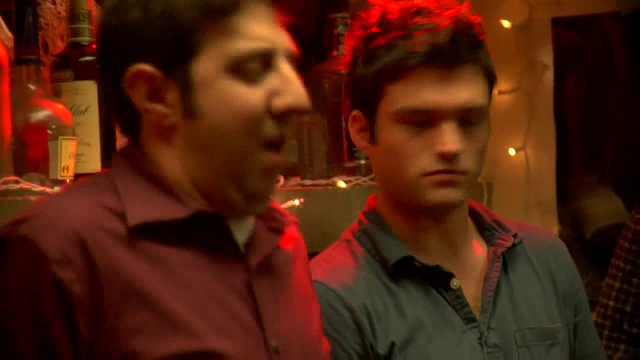}};
\node[head] at (video.north) {video $V$};
{\node[img, anchor=south west] at (7.46+0.22,1.78+0.22) {\includegraphics[height=1.4cm]{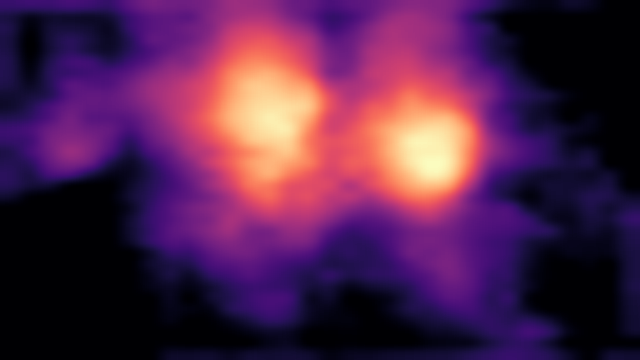}};}
{\node[img, anchor=south west] at (7.46+0.11,1.78+0.11) {\includegraphics[height=1.4cm]{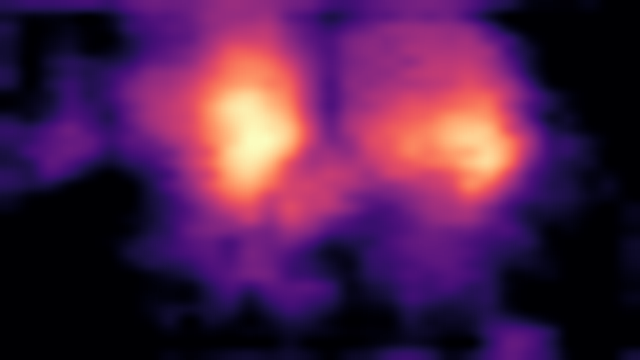}};}
{\node[img, anchor=south west] at (7.46+0,1.78+0) {\includegraphics[height=1.4cm]{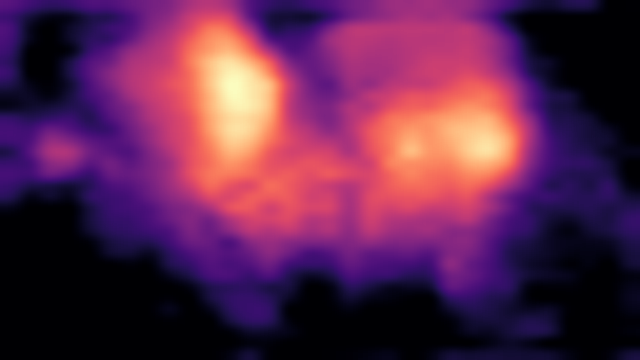}};}
\node[inner sep=0, anchor=south west, minimum width=2.49cm, minimum height=1.4cm] (field) at (7.46,1.78) {};
\node[head, text=orange!60!black] at (8.82,3.4) {where-field $M=f(V)$};
\draw[arr] (video.east) -- node[capt, above] {field $f$} node[capt, below] {trained once} (field.west);
\node[img, anchor=south west] (fc) at (12.4,1.78) {\includegraphics[height=1.4cm]{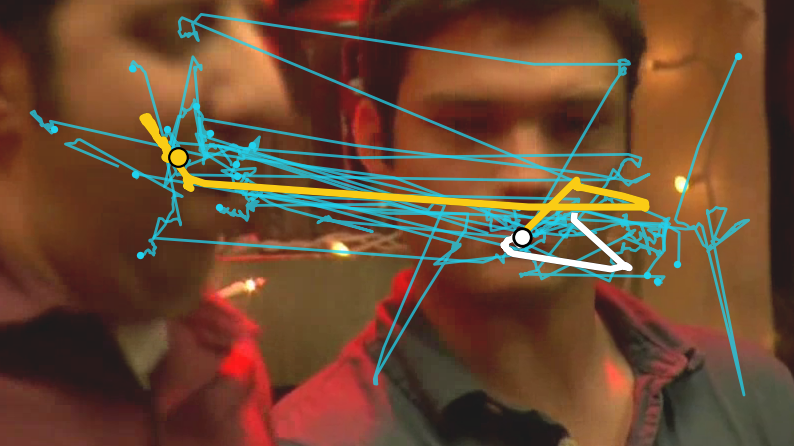}};
\node[head] at (fc.north) {forecast, next 2\,s (detail)};
\draw[arr] (10.28,2.48) -- node[capt, above] {CondGaze} node[capt, below] {$p_\theta(Y\mid H,M)$} (fc.west);
\draw[lever] (0,0) rectangle (5.6,1.4);
\node[img, anchor=south west] at (0.1,0.1) {\includegraphics[height=1.2cm]{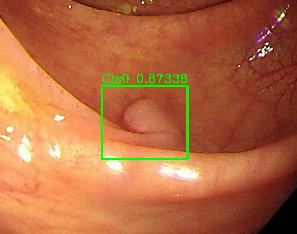}};
\node[txt, text width=3.75cm] at (1.75,1.3) {\textbf{Edit the video} (colonoscopy: a detector's box). With a field that saw boxed gaze, CondGaze predicts the box's
pull, never seeing one.};
\draw[lever] (5.8,0) rectangle (11.6,1.4);
\node[img, anchor=south west] at (5.9,0.1) {\includegraphics[height=1.2cm]{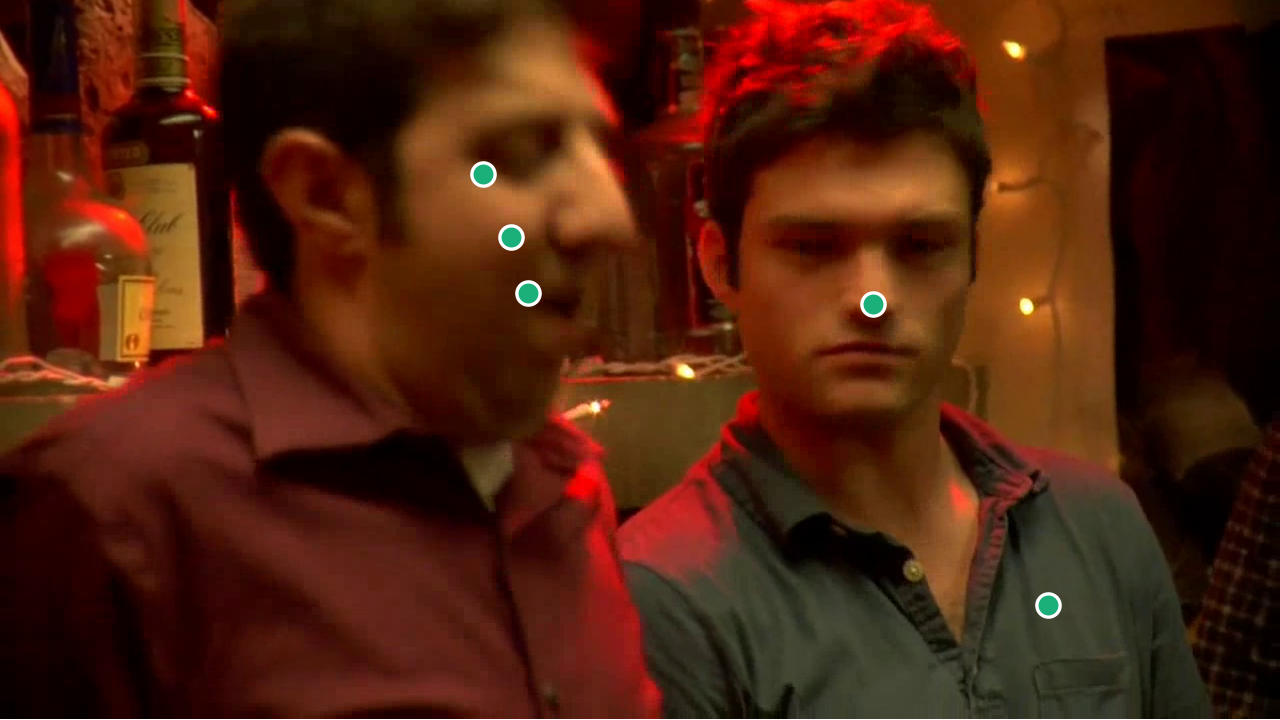}};
\node[txt, text width=3.3cm] at (8.17,1.3) {\textbf{Other viewers.} Their gaze $C$ mixed into the field,
$(1{-}\lambda)M{+}\lambda C$: 8.1\% lower ES on DIEM.};
\draw[lever] (11.8,0) rectangle (17.45,1.4);
{\node[img, anchor=south west, draw=orange!70!black, densely dashed] at (11.95,0.38) {\includegraphics[height=0.5cm]{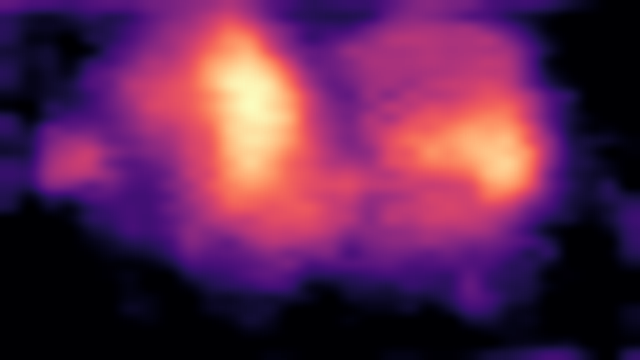}};}
{\node[img, anchor=south west, draw=orange!70!black, densely dashed] at (12.6,0.38) {\includegraphics[height=0.5cm]{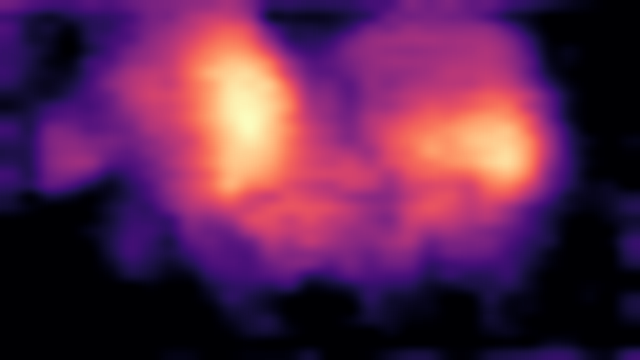}};}
{\node[img, anchor=south west, draw=orange!70!black, densely dashed] at (13.25,0.38) {\includegraphics[height=0.5cm]{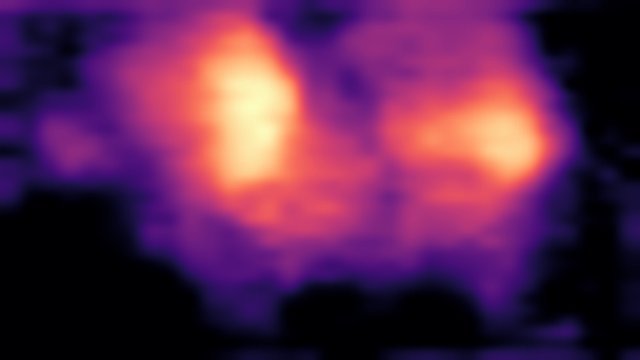}};}
\node[capt] at (13.07,0.22) {anticipated maps};
\node[txt, text width=3.05cm] at (14.3,1.3) {\textbf{Live.} The maps ahead of now are forecast from the past
second: 0.6--9.2\% higher ES.};
\draw[orange!70!black, line width=0.6pt] (2.8,1.4) -- (2.8,1.6) -- (14.62,1.6) -- (14.62,1.4);
\draw[orange!70!black, line width=0.6pt] (8.7,1.4) -- (8.7,1.6);
\draw[arr, draw=orange!70!black] (8.7,1.6) -- (8.7,1.78);
\end{tikzpicture}

\captionof{figure}{\textbf{Field mediation.} CondGaze forecasts a viewer's next two seconds of gaze (white: the observed
second; cyan: 16 samples; yellow: what the viewer did) by reading a where-field predicted from the video. As the video
enters only through the field, an edited video, other viewers' gaze or a forecast of the field change the forecast with
the trajectory model unchanged (\cref{sec:mediation,sec:analysis,sec:application}). Top: a DIEM test window (other methods:
\cref{fig:teaser}). The levers act on any video's field; the edit is drawn on another video, a colonoscopy video
with a detector's box (\cref{fig:endogaze_examples}).}
\label{fig:mediation_teaser}
\vspace{0.6em}
\end{strip}

\begin{abstract}
Video saliency models predict where people tend to look; many applications need where a particular viewer will look
next, and how that would change if the video did. We forecast a viewer's next two seconds of gaze from one second of it,
as a distribution over trajectories. In CondGaze, a diffusion prior of eye movements trained on gaze alone learns,
through zero-initialized cross-attention, to read a where-field predicted from the video. Under the energy score, a
strictly proper score of whole trajectories, CondGaze is clearly better than the baselines, the recent Infinite Gaze included, in 22 of
24 comparisons on four test sets (by 3 to 35\%). Learning to read the field beats steering the same prior with it by 7 to 11\% on three
of four datasets, and a mixture head instead of diffusion is clearly worse on three. As the video enters only through
this field, the field is the single interface to the video: an edit needs only a field that has seen it, other viewers'
gaze can sharpen it, and a forecast of it lets CondGaze run live, at a cost of 0.6 to 9.2\%. In an application to
colonoscopy, endoscopists read videos with and without a detector's boxes: reading the boxed video's field, CondGaze forecasts the boxed
sessions far better (energy score 0.950 against 1.211) and predicts the boxes' average pull on gaze, even if only its field saw
one, whereas the same model reading fixed video features predicts almost none; as a six-parameter layer of the field, the
box is learned from one reader. Chained from a point of the field, its forecasts also generate gaze for whole videos with
none observed, clearly better than Infinite Gaze, which also generates gaze for whole videos, in every time band of
four test sets.
\end{abstract}

\section{Introduction}
\label{sec:intro}

Where will this viewer look in the next two seconds? Video saliency models predict where a population of viewers tends to
look in each frame~\cite{wang2018revisiting,min2019tased,droste2020unified}, not where a particular viewer goes next: in
the next second they may hold a fixation, follow a moving object or jump to one of several plausible targets, depending
on their own recent gaze as much as on the content. Forecasting the individual matters wherever a system must act before
the eyes arrive, \eg to prepare a high-resolution region for gaze-contingent display, and it has been studied with
dedicated sensors in virtual reality and egocentric settings~\cite{xu2018gaze,hu2020dgaze,hu2021fixationnet,ryan2026forecasting}.
Viewers who share the same past diverge, so the target is a distribution over continuous trajectories, and a forecaster
must be judged on whether its samples are accurate and well spread.

A forecaster needs to know \emph{where} people look, which saliency models estimate, and \emph{how} gaze moves, which
statistical models of eye movements capture. Classical scanpath models combine the two by steering a random walk with a
saliency map~\cite{boccignone2004modelling,lemeur2015saccadic}, and with a diffusion model of eye movements the
counterpart is guidance at sampling time~\cite{dhariwal2021diffusion,chung2023diffusion}; either way the map is trusted
equally in every scene, and the eye-movement model never sees the video. Recent generators of raw gaze, such as Infinite
Gaze~\cite{kang2026infinite} for video, learn both jointly, and are evaluated with DTW or Fr\'echet distances, best of
several or averaged, which do not check the predictive distribution~\cite{zhao2026stdiffeye}. We make
four contributions.

\textbf{Field mediation: one interface between the video and a gaze forecaster.} CondGaze keeps three parts apart
(\cref{fig:overview}). A content-free diffusion prior learns how gaze moves from gaze recordings alone; a where-field
predicts from the video where people look; and zero-initialized cross-attention turns the prior into a conditional model
of the next two seconds that reads the field around each sample's own noisy position. The video enters only through the
field, so the field is where the video, and anything else known about where people look, reaches the forecast
(\cref{sec:mediation}): an edit of the video needs only a field that has seen the edit, other viewers' recorded gaze can
update the field, and a forecast of the field lets CondGaze run live, each time with the trajectory model unchanged or
only fine-tuned. Endoscopists read the same colonoscopy video with and without a detection system's boxes drawn
in~\cite{zhu2025eyetracking}; reading the boxed video's field, CondGaze predicts how strongly, on average, the boxes pull
gaze even if only its field saw a box, whereas the same model reading fixed video features predicts almost no pull
(\cref{sec:application}). To our knowledge, no gaze forecaster has been tested against such an intervention. Written as a
six-parameter layer of the field, the box is learned from a single reader's gaze. On four test sets, two of them never
used for training or selection, CondGaze has the lowest energy score and is clearly better than the baselines in 22 of 24 declared
comparisons (every seed, $\geq$2\%, 95\% interval above zero; \cref{sec:metric}).

\textbf{Gaze for whole videos, with none observed.} A 2-s forecast needs only a starting point: one drawn from the field
at the first frame, then the sample's own last point. Chained so, with no recorded gaze, CondGaze generates
gaze to the end of every test clip, clearly better than Infinite Gaze on four test sets and in every time band
(\cref{tab:wholevideo,fig:wholevideo}); a field point starts as well as the viewer's own first gaze.

\textbf{Learning to read the field beats steering with it.} Sampling-time composition uses the same prior and
field, so only the combination differs: learning it lowers the energy score by 7 to 11\% on DIEM, GazeCom and
LEDOV, and the two are level on DHF1K. Diffusion matters too: a
mixture head on the same trunk is clearly worse on DIEM, DHF1K and LEDOV, and its samples neither move like eyes nor,
in-domain, spread like the real uncertainty (\cref{fig:diffusion}).

\textbf{An evaluation that rewards the right uncertainty.} We score whole 2-s trajectories with the energy score, a
strictly proper score, with every choice made on validation data and every comparison declared before testing. The distances commonly used for gaze generators misjudge forecasts: averaged
over samples, they cannot tell CondGaze from a forecast that stays still, and the best of several samples ignores their
spread (\cref{sec:supp_seq}). Under the energy score, Infinite Gaze is less accurate than a prior that ignores the video.

\section{Related work}
\label{sec:related}

\paragraph{Video saliency.}
Since the bottom-up model of Itti \etal~\cite{itti1998model}, saliency prediction has moved to deep spatio-temporal
networks trained on eye-tracking benchmarks such as
DHF1K~\cite{wang2018revisiting,min2019tased,droste2020unified,jain2021vinet}. These models output a per-frame density of
where a population looks. CondGaze uses such a density, built from frozen DINOv2 features~\cite{oquab2024dinov2}, optical
flow and UNISAL saliency~\cite{droste2020unified}, as an input; our contribution lies in how a gaze generator uses it.

\paragraph{Models of scanpaths and raw gaze.}
Classical scanpath models steer a stochastic walk with a saliency map and eye-movement
statistics~\cite{boccignone2004modelling,lemeur2015saccadic}. Deep models predict the next fixation given an image and
the fixations so far~\cite{kummerer2022deepgaze,yang2024unifying} or model fixations as a temporal point
process~\cite{damelio2025tpp}, and diffusion models generate scanpaths~\cite{cartella2025modeling} and raw
trajectories~\cite{kara2025diffeye,zhao2026stdiffeye} for static images. For dynamic scenes, ScanDy~\cite{roth2023objects}
simulates object-based gaze, Beyond Scanpaths~\cite{palmer2026beyond} unrolls a mixture density of raw gaze over an object
graph of driving scenes, and Infinite Gaze~\cite{kang2026infinite} generates raw gaze for videos of arbitrary length with
an autoregressive diffusion model that cross-attends to compressed UNISAL latents. CondGaze also conditions a gaze
diffusion model on the video, but only through an explicit probability field over the forecast window, read at the
positions of its own noisy samples by an eye-movement model pretrained without video; reading video features instead
is clearly worse (\cref{sec:analysis}). We compare against Infinite Gaze, also on whole videos.

\paragraph{Gaze forecasting.}
Predicting a viewer's upcoming gaze from their past gaze and the content has been studied for 360$^\circ$
video~\cite{xu2018gaze}, for virtual reality with head motion as an additional
signal~\cite{hu2019sgaze,hu2020dgaze,hu2021fixationnet}, and in egocentric video~\cite{zhang2017deep,ryan2026forecasting}.
These methods predict a single future gaze point, a fixation sequence or a gaze map; we adapt one of them as a baseline. We
forecast a distribution over the next two seconds of raw gaze in free-viewing video, score it as a distribution, and test
it against an intervention on the video.

\paragraph{Conditioning and composing diffusion models.}
A trained diffusion model can be steered at sampling time by a classifier or likelihood
gradient~\cite{dhariwal2021diffusion,chung2023diffusion}, by classifier-free guidance~\cite{ho2022classifier}, or by
composing models as a product of experts~\cite{liu2022compositional,du2023reduce}; our composition baseline tilts the
eye-movement prior by the field with posterior-sampling guidance~\cite{chung2023diffusion}. A pretrained
model can also be extended with new conditioning paths whose outputs start at zero, as in
ControlNet~\cite{zhang2023adding}. CondGaze takes this route and, like TRACE~\cite{rempe2023trace}, reads its condition along the
noisy trajectory. Diffusion models also forecast pedestrian and vehicle
trajectories~\cite{gu2022stochastic,jiang2023motiondiffuser}; Y-net~\cite{mangalam2021goals} predicts scene-conditioned goal maps.

\paragraph{Evaluating probabilistic forecasts.}
Proper scoring rules reward a forecaster only for reporting its true belief~\cite{gneiting2007strictly}; the energy score
extends the continuous ranked probability score to multivariate outcomes~\cite{gneiting2008assessing}, K\"ummerer and Bethge~\cite{kummerer2021state} score scanpaths by fixation likelihoods, and
ST-DiffEye~\cite{zhao2026stdiffeye} made sequence distances proper for static-image gaze. Unlike best-of-$N$ distances,
the energy score penalizes over-dispersed samples, and unlike sample-averaged distances it does not
reward collapsing them onto one path (\cref{tab:seq}).

\providecommand{\ovsmall}{\fontsize{7}{8}\selectfont}
\providecommand{\frozen}{{\fontsize{8}{8}\selectfont\color{cyan!55!blue}\ding{100}}}
\providecommand{\trained}{\tikz[baseline=-0.25mm, x=1.15mm, y=1.15mm]{%
  \fill[orange!85!red] (0,0) .. controls (-0.75,0.15) and (-0.75,1.05) .. (0.05,1.9) .. controls (0.1,1.35) and (0.75,1.1)
    .. (0.55,0.4) .. controls (0.45,0.1) and (0.25,0) .. (0,0);
  \fill[yellow!85!orange] (0.02,0.12) .. controls (-0.35,0.25) and (-0.32,0.7) .. (0.05,1.05) .. controls (0.1,0.75)
    and (0.4,0.6) .. (0.28,0.28) .. controls (0.22,0.15) and (0.12,0.1) .. (0.02,0.12);}}
\begin{figure*}[t]
\centering
\begin{tikzpicture}[
  font=\scriptsize, x=1cm, y=1cm,
  >={Stealth[length=1.6mm]},
  arr/.style={->, draw=black!75, line width=0.5pt},
  group/.style={draw=black!45, dashed, rounded corners=4pt, line width=0.5pt},
  img/.style={inner sep=0, draw=black!55, line width=0.4pt},
  capt/.style={font=\ovsmall, text=black!75, align=center},
  tok/.style={draw=black!60, line width=0.35pt, minimum size=0.24cm, inner sep=0, rounded corners=0.6pt},
  hist/.style={tok, fill=blue!35},
  fut/.style={tok, path picture={\fill[black!80] (path picture bounding box.south west) rectangle +(0.08,0.08)
    ++(0.08,0.08) rectangle +(0.08,0.08) ++(-0.16,0) rectangle +(0.08,0.08) ++(0.08,-0.16) ++(0.08,0) rectangle +(0.08,0.08);}},
  mem/.style={tok, fill=orange!45},
  outtok/.style={tok, fill=cyan!35},
  blk/.style={draw=blue!50!black, fill=blue!9, rounded corners=2pt, line width=0.5pt, minimum height=2.3cm,
    inner sep=0, align=center},
  newblk/.style={blk, draw=orange!75!black, fill=orange!16},
  norm/.style={blk, draw=yellow!45!black, fill=yellow!22, minimum width=0.3cm},
  plus/.style={circle, draw=black!70, fill=white, inner sep=0, minimum size=0.28cm, line width=0.45pt},
]
\draw[group, fill=yellow!3] (0.05,3.95) rectangle (8.95,6.55);
\node[anchor=north west] at (0.12,6.5) {\textbf{Where-field}\enspace{\scriptsize\color{black!75}trained once on DIEM gaze, then fixed}};
{\node[img, anchor=south west] (f0) at (0.25+0, 4.35+0) {\includegraphics[width=1.85cm]{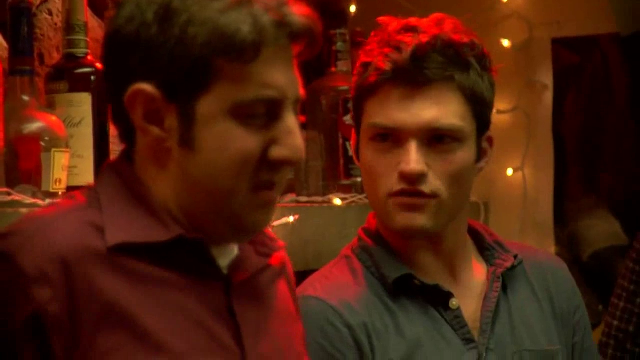}};}
{\node[img, anchor=south west] (f1) at (0.25+0.14, 4.35+0.14) {\includegraphics[width=1.85cm]{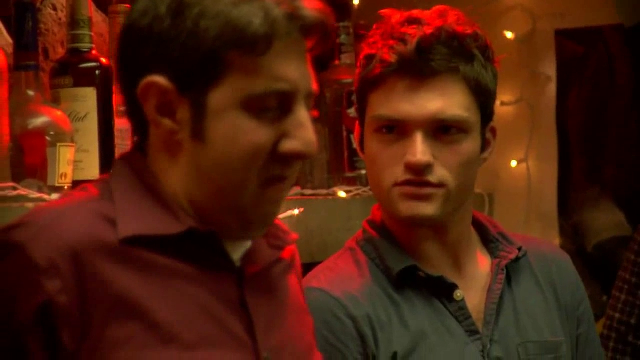}};}
{\node[img, anchor=south west] (f2) at (0.25+0.28, 4.35+0.28) {\includegraphics[width=1.85cm]{fig/overview/frame2.png}};}
\node[capt] at (1.3,4.12) {video $V$ (4\,Hz)};
{\draw[draw=black!60, fill=yellow!18, line width=0.45pt, rounded corners=1pt]
    (2.62,5.85-0.31) -- (3.78,5.85-0.2) -- (3.78,5.85+0.2) -- (2.62,5.85+0.31) -- cycle;
  \node[font=\ovsmall] at (3.18,5.85) {DINOv2};
  \node[font=\ovsmall, inner sep=0] at (3.76,5.85+0.26) {\frozen};
  \draw[arr] (f2.east) -- (2.62,5.85);
  \node[img] (tdino) at (4.38,5.85) {\includegraphics[width=0.85cm]{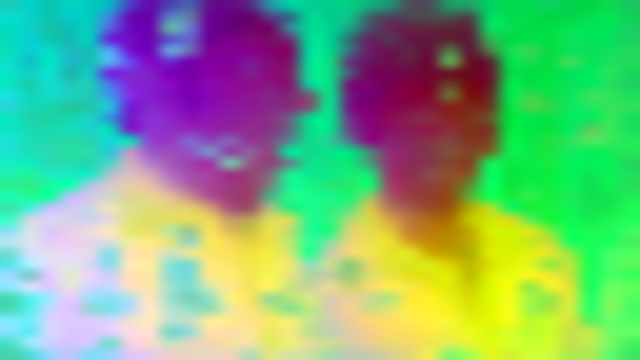}};
  \draw[arr] (3.78,5.85) -- (tdino.west);}
{\draw[draw=black!60, fill=green!18, line width=0.45pt, rounded corners=1pt]
    (2.62,5.1-0.31) -- (3.78,5.1-0.2) -- (3.78,5.1+0.2) -- (2.62,5.1+0.31) -- cycle;
  \node[font=\ovsmall] at (3.18,5.1) {Flow};
  \node[font=\ovsmall, inner sep=0] at (3.76,5.1+0.26) {\frozen};
  \draw[arr] (f2.east) -- (2.62,5.1);
  \node[img] (tflow) at (4.38,5.1) {\includegraphics[width=0.85cm]{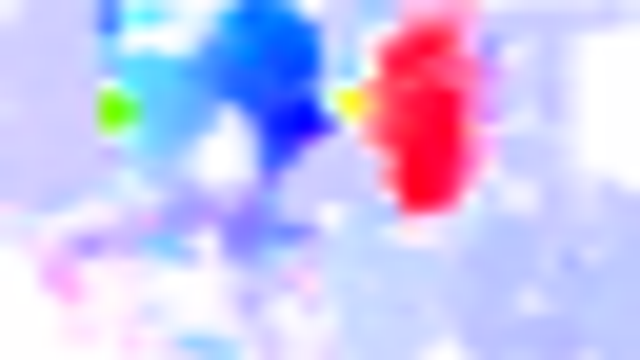}};
  \draw[arr] (3.78,5.1) -- (tflow.west);}
{\draw[draw=black!60, fill=red!18, line width=0.45pt, rounded corners=1pt]
    (2.62,4.35-0.31) -- (3.78,4.35-0.2) -- (3.78,4.35+0.2) -- (2.62,4.35+0.31) -- cycle;
  \node[font=\ovsmall] at (3.18,4.35) {UNISAL};
  \node[font=\ovsmall, inner sep=0] at (3.76,4.35+0.26) {\frozen};
  \draw[arr] (f2.east) -- (2.62,4.35);
  \node[img] (tsal) at (4.38,4.35) {\includegraphics[width=0.85cm]{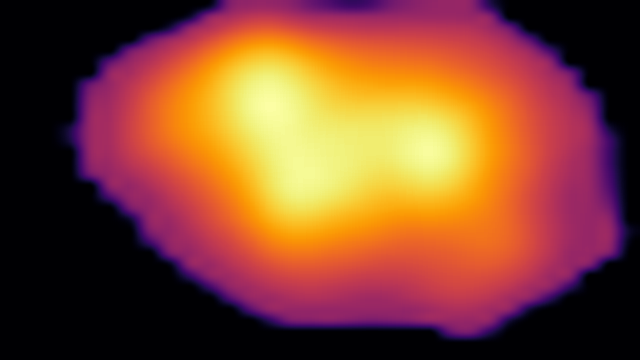}};
  \draw[arr] (3.78,4.35) -- (tsal.west);}
\foreach \n/\y in {dino/5.25, flow/5.1, sal/4.95}
  \draw[arr] (t\n.east) -- (5.5,\y);
\draw[draw=orange!75!black, fill=orange!16, line width=0.45pt, rounded corners=1pt]
  (5.5,4.79) -- (6.45,4.9) -- (6.45,5.3) -- (5.5,5.41) -- cycle;
\node[font=\ovsmall, align=center] at (5.97,5.1) {conv\\[-1pt]head};
\node[font=\ovsmall, inner sep=0] at (6.38,5.42) {\trained};
\node[img] (field) at (7.7,5.1) {\includegraphics[width=1.85cm]{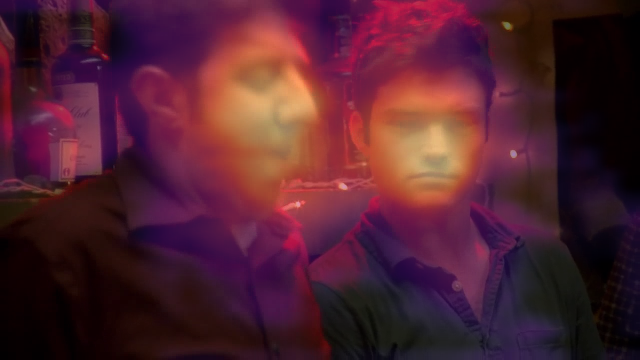}};
\draw[arr] (6.45,5.1) -- (field.west);
\node[capt, anchor=south] at (7.7,5.65) {field $m(\tau,{\cdot})$};
\node[capt, text=red!65!black, text width=1.9cm] at (7.93,4.27) {edits of $V$ change\\only this field};

\draw[group, fill=orange!3] (9.15,3.95) rectangle (17.35,6.55);
\node[anchor=north west] at (9.22,6.5) {\textbf{Field memory}\enspace{\scriptsize\color{black!75}new path, read by cross-attention}};
{\node[img, anchor=south west] (m00) at (9.45+0, 4.3+0) {\includegraphics[width=1.85cm]{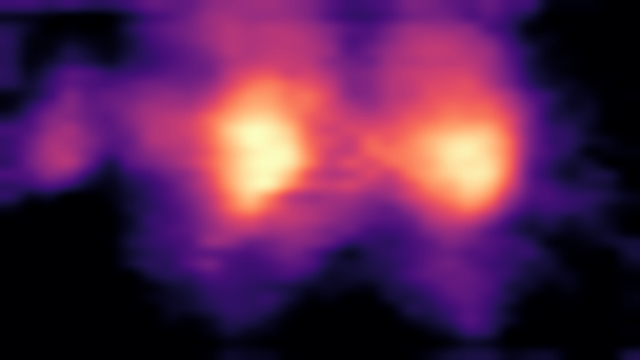}};}
{\node[img, anchor=south west] (m04) at (9.45+0.13, 4.3+0.13) {\includegraphics[width=1.85cm]{fig/overview/field04.png}};}
{\node[img, anchor=south west] (m08) at (9.45+0.26, 4.3+0.26) {\includegraphics[width=1.85cm]{fig/overview/field08.png}};}
{\node[img, anchor=south west] (m12) at (9.45+0.39, 4.3+0.39) {\includegraphics[width=1.85cm]{fig/overview/field12.png}};}
\node[capt, anchor=west] at (9.3,4.1) {maps from $\tau{-}1$\,s to $\tau{+}2$\,s};
\draw[arr] (field.east) -- (9.45,5.1);
\node[draw=orange!75!black, fill=orange!16, rounded corners=2pt, line width=0.45pt, align=center, font=\ovsmall,
      minimum height=0.85cm, text width=1.3cm] (patch) at (12.72,5.1) {patch\\embedding};
\node[font=\ovsmall, inner sep=0] at (13.45,5.62) {\trained};
\draw[arr] (11.93,5.1) -- (patch.west);
\foreach \k in {0,...,8}
  \node[mem] (k\k) at (13.95+0.3*\k,5.1) {};
\node[tok, fill=black!20, font=\ovsmall] (null) at (13.95+0.3*9,5.1) {$\varnothing$};
\draw[arr] (patch.east) -- (k0.west);
\node[capt, anchor=south] at (15.3,5.3) {memory tokens};

\node[img, anchor=south west] (obs) at (0.25,2.12) {\includegraphics[width=1.95cm]{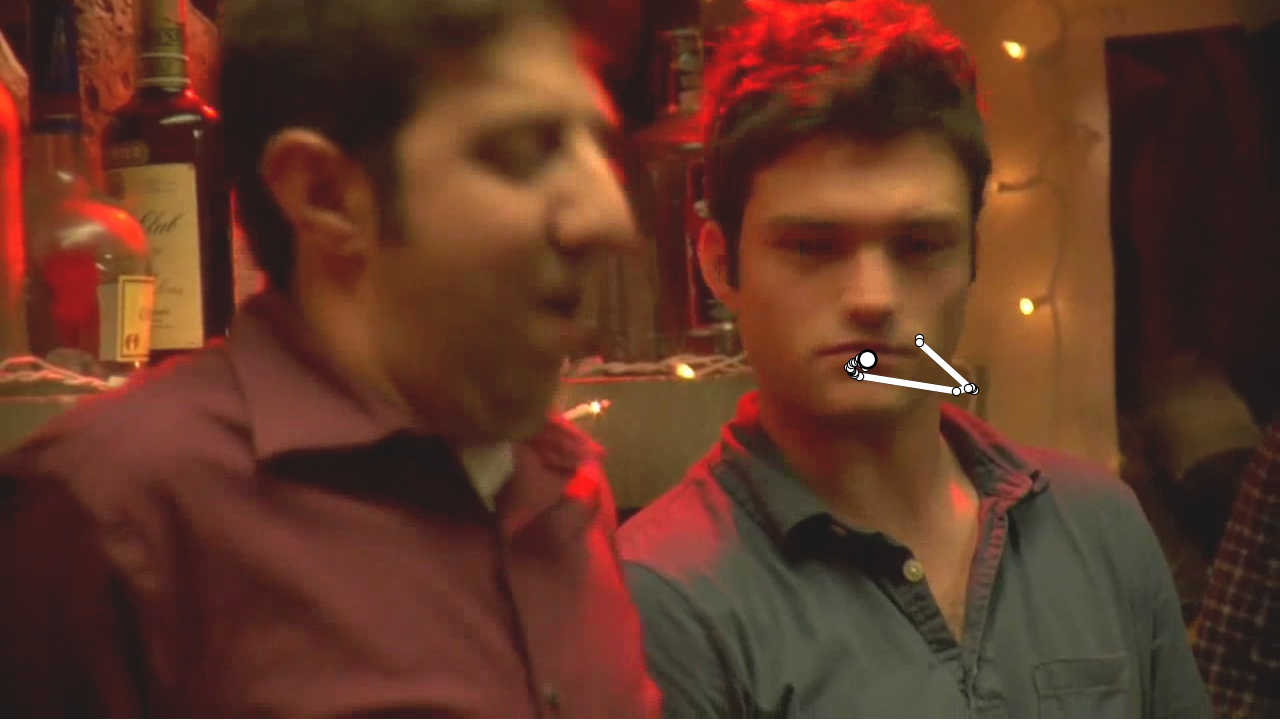}};
\node[capt, anchor=west, inner sep=0] at (0.08,1.95) {observed gaze $H$ (1\,s)};
\begin{scope}[shift={(0.82,0.42)}]
  \foreach \i/\j/\g in {0/0/80,1/0/20,2/0/55,3/0/5,0/1/35,1/1/90,2/1/10,3/1/65,0/2/15,1/2/60,2/2/85,3/2/30,0/3/70,1/3/5,2/3/45,3/3/95}
    \fill[black!\g] (0.2*\i,0.2*\j) rectangle +(0.2,0.2);
  \draw[black!60, line width=0.4pt] (0,0) rectangle (0.8,0.8);
\end{scope}
\node[capt] at (1.22,1.45) {noisy future $x_\sigma$ (2\,s)};
\foreach \y [count=\k] in {3.13,2.81,2.49,2.17} \node[hist] (h\k) at (2.72,\y) {};
\node[font=\ovsmall] at (2.72,1.9) {$\vdots$};
\foreach \y [count=\k] in {1.53,1.21,0.89,0.57} \node[fut] (x\k) at (2.72,\y) {};
\draw[arr] (obs.east |- h2) -- (h2.west);
\draw[arr] (1.62,0 |- x3.west) -- (x3.west);
\node[plus] (add) at (3.55,1.85) {\tiny$+$};
\draw[arr] (2.86,1.85) -- (add);
\node[img, draw=orange!75!black, line width=0.6pt] (look) at (3.55,3.03) {\includegraphics[width=0.7cm]{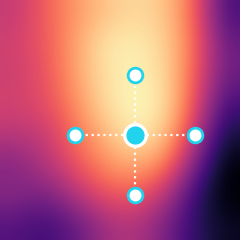}};
\node[font=\ovsmall, inner sep=0] at (3.85,3.35) {\trained};
\node[capt, inner sep=1pt] (lookcap) at (3.6,2.4) {lookups\\[-1pt]at $p_k{+}\delta$};
\draw[arr] (lookcap) -- (add);
\node[circle, draw=black!60, fill=white, inner sep=0.5pt, font=\ovsmall] (sig) at (3.55,1.15) {$\sigma$};
\draw[arr] (sig) -- (add);
\node[capt, text width=1.3cm] at (3.55,0.6) {noise level};

\draw[draw=black!55, fill=black!3, rounded corners=4pt, line width=0.5pt] (4.38,0.12) rectangle (10.3,3.32);
\node[anchor=south east, font=\small\bfseries, text=black!70] at (10.25,2.85) {$\times 8$};
\node[anchor=south west, font=\scriptsize\bfseries] at (4.45,0.17) {Denoiser $D_\theta$};
\node[norm] (n1) at (4.82,1.85) {}; \node[rotate=90, font=\ovsmall, align=center] at (n1) {Norm};
\node[blk, minimum width=0.62cm] (sa) at (5.4,1.85) {}; \node[rotate=90, font=\ovsmall, align=center] at (sa) {Self-attention\\[-1.5pt](prior)};
\node[plus] (p1) at (6.02,1.85) {\tiny$+$};
\node[norm] (n2) at (6.42,1.85) {}; \node[rotate=90, font=\ovsmall, align=center] at (n2) {Norm};
\node[newblk, minimum width=0.62cm] (ca) at (7.2,1.85) {}; \node[rotate=90, font=\ovsmall, align=center] at (ca) {Cross-attention\\[-1.5pt](new)};
\node[plus] (p2) at (7.85,1.85) {\tiny$+$};
\node[norm] (n3) at (8.25,1.85) {}; \node[rotate=90, font=\ovsmall, align=center] at (n3) {Norm};
\node[blk, minimum width=0.62cm] (ff) at (8.83,1.85) {}; \node[rotate=90, font=\ovsmall, align=center] at (ff) {Feed-forward\\[-1.5pt](prior)};
\node[plus] (p3) at (9.45,1.85) {\tiny$+$};
\draw[arr] (add) -- (n1);
\draw[arr] (n1) -- (sa); \draw[arr] (sa) -- (p1); \draw[arr] (p1) -- (n2); \draw[arr] (n2) -- (6.89,1.85);
\draw[arr] (ca) -- (p2); \draw[arr] (p2) -- (n3); \draw[arr] (n3) -- (ff); \draw[arr] (ff) -- (p3);
\foreach \a/\b in {4.55/p1, 6.22/p2, 8.05/p3}
  \draw[arr] (\a,1.85) -- (\a,0.55) -| (\b.south);
\node[font=\ovsmall, inner sep=0] at (7.42,3.09) {\trained};
\draw[arr, draw=orange!75!black, line width=0.6pt] (15.3,4.97) -- (15.3,3.72) -- (7.2,3.72) -- (7.2,3.0);
\node[capt, anchor=north, text=orange!60!black] at (11.5,3.7) {keys, values: memory tokens};
\draw[arr, dashed, draw=orange!75!black] (6.95,4.57) -- (6.95,3.55) -- (3.55,3.55) -- (look.north);
\node[capt, anchor=south, text=orange!60!black] at (5.15,3.55) {field $\ell(t,p)$ at each token's position};

\foreach \y [count=\k] in {2.43,2.11,1.59,1.27} \node[outtok] (o\k) at (10.72,\y) {};
\node[font=\ovsmall] at (10.72,1.88) {$\vdots$};
\draw[arr] (p3) -- (10.3,1.85);
\node[capt] at (10.75,0.95) {estimate};
\node[draw=black!60, fill=white, rounded corners=2pt, line width=0.45pt, align=center, font=\ovsmall, text width=1.3cm,
      minimum height=1.0cm] (heun) at (11.85,1.85) {EDM\\sampler};
\draw[arr] (10.86,1.85) -- (heun.west);
\draw[arr, dashed, draw=black!55] (heun.south) -- (11.85,-0.08) -- (1.22,-0.08) -- (1.22,0.42);
\node[capt, anchor=north] at (6.5,-0.08) {repeated over decreasing noise levels};
\node[img] (samples) at (15.1,1.85) {\includegraphics[width=4.2cm]{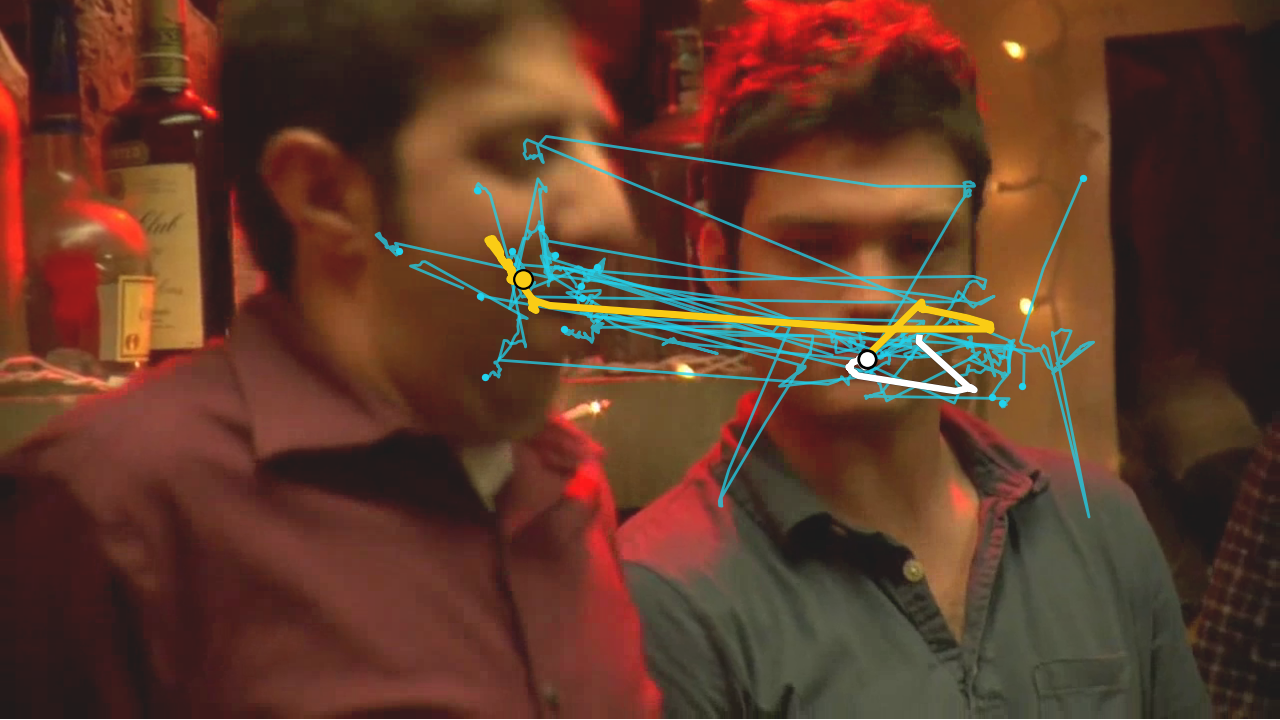}};
\draw[arr] (heun.east) -- (samples.west);
\node[capt, anchor=north, text width=4.6cm, inner sep=0] at (15.0,0.62) {16 samples (cyan) after the observed second\\(white); what the viewer did (yellow)};
\begin{scope}[shift={(0.3,-0.68)}]
  \node[anchor=west, font=\ovsmall] at (0,0) {\frozen\ frozen};
  \node[anchor=west, font=\ovsmall] at (1.3,0) {\trained\ trained};
  \fill[blue!9, draw=blue!50!black, line width=0.4pt] (2.6,-0.09) rectangle +(0.28,0.18);
  \node[anchor=west, font=\ovsmall] at (2.91,0) {from the content-free prior};
  \fill[orange!16, draw=orange!75!black, line width=0.4pt] (6.1,-0.09) rectangle +(0.28,0.18);
  \node[anchor=west, font=\ovsmall] at (6.41,0) {new path, zero-initialized ($=$ prior at step 0)};
  \node[hist, minimum size=0.18cm] at (11.6,0) {};
  \node[anchor=west, font=\ovsmall] at (11.7,0) {observed};
  \node[fut, minimum size=0.18cm] at (13.1,0) {};
  \node[anchor=west, font=\ovsmall] at (13.2,0) {noisy future};
\end{scope}
\end{tikzpicture}
\caption{\textbf{CondGaze keeps three parts apart.} A where-field $m(t,\cdot)$ predicts, from video alone, where viewers
look at each instant (top left). A content-free diffusion prior of eye movements, trained on gaze recordings alone,
provides the denoiser's layers (blue). New paths with zero-initialized outputs let the denoiser read the field (orange):
every trajectory token cross-attends to a memory of field patches from 1\,s before to 2\,s after the last observation,
and is told the log-density of the field at its own position and time, for future tokens at the current noisy estimate.
No dataset label is given. The example is a DIEM test window.}
\label{fig:overview}
\end{figure*}

\section{Method}
\label{sec:method}

\subsection{Problem setup}
\label{sec:setup}

A viewer watches a video $V$ while an eye tracker records their gaze. At time $\tau$ we have observed the last second of
this viewer's gaze, $H=(p_{\tau-29},\dots,p_\tau)$ at 30\,Hz, and we want the distribution of where the same viewer will
look over the next two seconds, $Y=(p_{\tau+1},\dots,p_{\tau+60})$, the horizon over which the observed gaze matters
most (\cref{fig:horizon}). Positions are expressed in video-height units,
$p=(a\,u, v)$ for normalized frame coordinates $(u,v)\in[0,1]^2$ and width-to-height ratio $a$, so that distances are
isotropic. The forecast is a sampler for $p(Y\mid H,V)$: different viewers, and the same viewer on different occasions,
look at different places, so a single trajectory cannot be correct and the output is judged as a distribution
(\cref{sec:metric}). The same sampler generates gaze for a whole video with none observed: from a point drawn from the field
at the first frame, 2-s forecasts are chained to the end, each reading only the last point of its own sample.

We separate two factors: how gaze moves and where it goes. A \emph{where-field} (\cref{sec:field}) predicts from video alone
which locations attract gaze at each instant. A \emph{content-free eye-movement prior} (\cref{sec:prior}) learns how
gaze moves from gaze recordings alone, without any video. \emph{CondGaze} (\cref{sec:condgaze}) is the prior turned into a
conditional generator that reads the field. Throughout, the model works with displacements from the last observed point,
$h_k=p_{\tau-k}-p_\tau$ and $x_k=p_{\tau+k}-p_\tau$, and the anchor $p_\tau$ is added back at the end.

\subsection{Where-field}
\label{sec:field}

The field is a probability map $m(t,\cdot)$ over a $32{\times}32$ grid of the frame, sampled at 4\,Hz. For each sampled
frame we concatenate frozen DINOv2-S~\cite{oquab2024dinov2} patch features (short side 448\,px, resampled to the grid),
dense Farneb\"ack optical flow~\cite{farneback2003two} in video heights per second together with its log speed, and the
log saliency of UNISAL~\cite{droste2020unified}, 388 channels in total, standardized per channel. A small head
(a $3{\times}3$ convolution to 64 channels, GELU, a $1{\times}1$ convolution and a softmax over cells) maps them to
$m(t,\cdot)$, mixed with $10^{-6}$ of the uniform map. It is trained on the 48 training clips of DIEM by the negative
log-likelihood of the recorded gaze points, averaged per observer and then over observers, with AdamW for a fixed 44
epochs. We read the field as a
continuous log-density $\ell(t,p)$, bilinear in space between cell centres and linear in time; outside the frame
$\ell$ decreases quadratically with the distance to the border.

\paragraph{Maps for training and evaluation.}
One field provides every map: the maps of the evaluation videos, which it computes from the video alone and whose gaze it
never sees, and the maps on which the generator is trained. For the DIEM training clips these maps are in-sample. We
also tried cross-fitted training maps, produced for each of six folds by a field trained on the other five in the spirit
of cross-fitting~\cite{chernozhukov2018double}, as imperfect as the maps of new videos; they were
not better (\cref{tab:ablation_main}), plausibly because in-sample maps come from the same field as the evaluation maps.
DHF1K training clips, unseen by the field, get out-of-sample maps.

\subsection{Content-free eye-movement prior}
\label{sec:prior}

The prior is a diffusion model over the 60 future displacements given the history, trained in the EDM
parameterization~\cite{karras2022elucidating}. The denoiser $D_\theta(x_\sigma;\sigma,h)$ is a transformer over 90
tokens, one per frame (30 history and 60 future). A token is the linear embedding of its displacement (history
displacements divided by $\sigma_{\text{data}}$, future ones by the EDM input scaling), plus a learned position embedding and a
type embedding (observed history, missing history, or future). The embedding of the noise level is added to every token; no dataset
label is given, so one model serves every dataset. Eight pre-norm layers of width 256 with 8 heads produce the future outputs through
the EDM preconditioning, with $\sigma_{\text{data}}=0.22$, the standard deviation of 2-s gaze displacements in video
heights. The model has 6.5\,M parameters.

Training windows are 90 frames (3\,s) in which every frame has a valid gaze sample. To make the prior usable with
partial histories, we keep only the last $L$ history frames with $L$ uniform in $\{1,\dots,30\}$, and none at all for
10\% of the windows. The prior is trained for
100k steps (batch 512, AdamW, learning rate $2\cdot10^{-4}$, EMA 0.9995) on 180{,}201 DIEM windows from the 48
training clips and 25{,}247 DHF1K windows from its 540 training clips. Since it sees only displacements, it is invariant to where
in the frame the gaze is and blind to the video; what it can learn is the temporal structure of 30-Hz gaze, such as
dwell times and jump amplitudes (\cref{sec:analysis}).

\subsection{CondGaze: the prior conditioned on the where-field}
\label{sec:condgaze}

CondGaze (\cref{fig:overview}) keeps the prior's tokens and layers and adds two paths through which the denoiser reads
the field. Both locate a token in absolute frame coordinates, obtained from the anchor $p_\tau$ and the token's displacement,
and in time relative to the last observation.

\paragraph{Field memory.}
We take the field at 13 times, $\tau+j/4$\,s for $j=-4,\dots,8$, \ie from one second before the last observation to the
end of the forecast. Each map is converted to a normalized log-density $(\log m+\log 1024)$, clipped to $[-10,10]$ and
divided by 3, and cut into $4{\times}4$ patches of $8{\times}8$ cells. A linear embedding of each patch plus an MLP
embedding of Fourier features of the patch centre and the map time gives 208 memory tokens, to which we add one learned
null token. After each of the eight prior layers, a cross-attention block lets every trajectory token
attend to this memory; its query is offset by the same positional MLP applied to the token's own absolute position and
time. A future token's position is its noisy estimate $p_\tau+x_{\sigma,k}$, so attention follows the
hypothesis being denoised.

\paragraph{Trajectory-aligned lookups.}
Attention to $8{\times}8$-cell patches may locate a token's exact position only coarsely. We therefore also give every token
the normalized log-density $\ell(t_k,p_k+\delta)$ at its own time $t_k$ and position $p_k$ and at four neighbours
$\delta$ two cells away, together with Fourier features of $(u_k,v_k,t_k-\tau)$; a linear layer adds them to the token
before the first layer. For future tokens, $p_k$ is again the noisy estimate. At every noise level the denoiser thus sees
how the field scores its current guess, which is the information a sampling-time guidance term would inject
(\cref{sec:baselines}); here the network learns how much weight to give it. This path is a refinement: removing it
costs less than removing the field memory, and not clearly (\cref{tab:ablation_main}).

\paragraph{Warm start.}
The output projections of all cross-attention blocks and of the lookup layer are initialized to zero, so before training
CondGaze computes exactly the prior. Training then only has to learn how to use the field; the eye-movement dynamics are
inherited and continue to be trained. The warm start is not what makes CondGaze accurate: trained from random
initialization, it reaches the same validation score (\cref{sec:analysis}). Its role is to start CondGaze from the very
model that the sampling-time composition steers, so that their comparison isolates how the field is used.

\paragraph{Training.}
DIEM and DHF1K training windows are conditioned on the maps of \cref{sec:field}. With probability 0.15 the condition is
dropped: the memory is masked down to the null token and the lookups are zeroed, which also makes classifier-free
guidance~\cite{ho2022classifier} available. As in the prior, no dataset label is given: how far a viewer moves must be read
from their observed second and the video. Each window is mirrored horizontally, together
with its maps, with probability 1/2. We minimize the EDM denoising loss with AdamW (learning rate $10^{-4}$ after 1k warm-up steps,
weight decay 0.01, batch 512, EMA 0.999, mixed precision) on the 48 DIEM and 540 DHF1K training clips; the new paths add
2.2\,M parameters. We sample with the deterministic EDM Heun sampler with 32 noise levels and
$D=D_{\varnothing}+w\,(D_{m}-D_{\varnothing})$. The training length (30k of 40k steps), the guidance scale ($w=1$, \ie no
guidance, against $w\in\{1.5,2\}$) and the training choices above were selected on validation among declared candidates (\cref{sec:protocol}).

\paragraph{Why not compose at sampling time?}
A simpler combination tilts the prior by the field,
$p(x\mid h,V)\propto p_\theta(x\mid h)\exp\bigl(\beta\sum_k \ell(\tau+k/30,\,p_\tau+x_k)/30\bigr)$, approximated
with posterior-sampling guidance~\cite{chung2023diffusion}: the field is trusted equally everywhere, and the prior is
blind to the video between guidance steps. It is our main baseline (\cref{sec:baselines}).

\paragraph{Field mediation.}
\label{sec:mediation}
CondGaze reads the video only through the field's maps $M=f(V)$ and samples $p_\theta(Y\mid H,M)$. This makes
forecasting under an intervention on the video a matter for the field alone: if, as the model assumes, gaze depends on the
video only through what the field captures, $p(Y\mid H,V)=p(Y\mid H,f(V))$, then for an edited video $V'$ the forecast
under the edit is $p_\theta(Y\mid H,f'(V'))$, where $f'$ is a field trained on edited video and $p_\theta$ is unchanged,
provided the edited maps resemble maps it has read. Gaze recorded under the edit is needed only to train $f'$, never the
trajectory model. For a forecaster that reads the video directly, $p_\psi(Y\mid H,V)$, an edit absent from its training
data is an extrapolation. \Cref{sec:application} tests both. Other viewers' recorded gaze, too, can update the maps
without retraining $p_\theta$, and live, where the video ahead is not yet seen, a forecast of the maps can stand in for
them, as a frame's map uses only that frame and the previous one (\cref{sec:analysis}).

\section{Experiments}
\label{sec:experiments}

\begin{table*}[t]
\centering
\small
\setlength{\tabcolsep}{4pt}
\begin{tabular}{@{}lcc@{\hspace{1em}}cc@{\hspace{1em}}cc@{\hspace{1em}}cc@{}}
\toprule
 & \multicolumn{2}{c}{DIEM} & \multicolumn{2}{c}{DHF1K} & \multicolumn{2}{c}{GazeCom$^\S$} & \multicolumn{2}{c}{LEDOV$^\S$} \\
\cmidrule(lr){2-3}\cmidrule(lr){4-5}\cmidrule(lr){6-7}\cmidrule(lr){8-9}
Method & ES$\downarrow$ & $\Delta$ & ES$\downarrow$ & $\Delta$ & ES$\downarrow$ & $\Delta$ & ES$\downarrow$ & $\Delta$ \\
\midrule
Stay at last point & 2.075 &  & 1.801 &  & 3.152 &  & 2.071 &  \\
\midrule
Content-free prior & 1.395 & +15.6\%$^{\ast}$ & 1.235 & +9.5\%$^{\ast}$ & 2.253 & +12.5\%$^{\ast}$ & 1.440 & +13.1\%$^{\ast}$ \\
Infinite Gaze~\cite{kang2026infinite}$^\dagger$ & 1.416 & +16.8\%$^{\ast}$ & 1.719 & +35.0\%$^{\ast}$ & 2.654 & +25.7\%$^{\ast}$ & 1.745 & +28.3\%$^{\ast}$ \\
DGaze-style regression~\cite{hu2020dgaze} & 1.222 & +3.6\%$^{\ast}$ & 1.160 & +3.7\%$^{\ast}$ & 2.041 & +3.4\%$^{\ast}$ & 1.296 & +3.5\%$^{\ast}$ \\
Tilted Markov kernel & 1.355 & +13.1\%$^{\ast}$ & 1.166 & +4.2\%$^{\ast}$ & 2.068 & +4.6\%$^{\ast}$ & 1.338 & +6.5\%$^{\ast}$ \\
Sampling-time composition & 1.322 & +10.9\%$^{\ast}$ & 1.132 & +1.4\% & 2.135 & +7.6\%$^{\ast}$ & 1.350 & +7.3\%$^{\ast}$ \\
CondGMM (no diffusion) & 1.247 & +5.5\%$^{\ast}$ & 1.173 & +4.8\%$^{\ast}$ & 1.989 & +0.8\% & 1.293 & +3.2\%$^{\ast}$ \\
\textbf{CondGaze (ours)} & \textbf{1.178} &  & \textbf{1.117} &  & \textbf{1.972} &  & \textbf{1.251} &  \\
\quad last observed frame only & 1.203 & +2.1\%$^{\ast}$ & 1.152 & +3.1\%$^{\ast}$ & 1.985 & +0.6\% & 1.270 & +1.5\% \\
\midrule
\textit{Other observers (reference)}$^\ddagger$ & \textit{1.069} &  & \textit{1.039} &  & \textit{1.968} &  & \textit{1.259} & \\
\bottomrule
\end{tabular}
\caption{\textbf{2-s gaze forecasting on four test sets.} ES: energy score of 16 samples against the observer's next
2\,s (\textbf{lower is better}; mean over windows, clips and three seeds). $\Delta$: how much higher the method's score is than
CondGaze's, relative to the method's score; $^{\ast}$: CondGaze clearly better under the declared rule (all seeds,
$\geq2\%$, clip-bootstrap interval above zero; intervals and clip counts in \cref{tab:deltas}), $^{\circ}$: the
method clearly better. Last observed frame only: CondGaze given no other history (\cref{tab:onepoint}). Test partitions; DIEM: 15 clips, 2,022 windows; DHF1K: 91 clips, 577 windows; GazeCom: 18 clips, 3,301 windows; LEDOV: 210 clips, 11,381 windows. $^\S$Not used for any training, tuning or selection. $^\dagger$Given its
native 3\,s of history; trained on DIEM, including 11 of the 15 DIEM test clips. $^\ddagger$Other observers of the same clip and 2\,s used as samples (not a
forecaster), on the windows with at least two of them, where CondGaze scores 1.178 (DIEM), 1.174 (DHF1K), 1.996 (GazeCom), 1.242 (LEDOV).}
\label{tab:results}
\end{table*}

\subsection{Data}
\label{sec:data}

\paragraph{DIEM.}
DIEM~\cite{mital2011clustering} provides binocular gaze for each video frame (30\,Hz); we use the midpoint of the two
eyes. Excluding six clips whose gaze-to-video timing could not be verified, a split fixed before any model was run
assigns 48 clips to training, 15 to validation and 15 to test, with observers disjoint across partitions (44 test
observers).

\paragraph{DHF1K.}
DHF1K~\cite{wang2018revisiting} provides 250-Hz left-eye gaze; per frame we take the nearest sample labelled
fixation or saccade. The official validation videos (601--700, 4 observers each) form our test set, 60 held-out
official training clips our validation set, and the other 540 train the prior and CondGaze; observers
are disjoint. The field is not trained on DHF1K gaze (UNISAL, one of its inputs, was).

\paragraph{GazeCom.}
GazeCom~\cite{dorr2010variability} provides 250-Hz gaze of 54 observers (37 to 52 per clip) on 18 unedited, mostly
static-camera movies of outdoor scenes, 20\,s each at $1280{\times}720$; it is a test set only. Per frame we take the nearest sample labelled as fixation, saccade or smooth pursuit.

\paragraph{LEDOV.}
LEDOV~\cite{jiang2018deepvs} records 32 observers free-viewing 538 videos; its 213 videos at 30\,fps are a
fourth test set. Gaze is released as fixations: a frame takes the fixation covering it, and gaps up to 100\,ms
are interpolated (\cref{sec:supp_ledov}).

\paragraph{Forecasting windows.}
For every observer, a window has 30 observed and 60 target frames and starts every 2\,s from 2\,s into the clip. All
90 frames must be valid on DIEM; on DHF1K, whose gaze has many isolated invalid frames, up to 10\% may be invalid, in runs
of at most 3 frames (100\,ms) away from the boundaries, filled by linear interpolation. We also require 80\% valid gaze in
the 2\,s before the window, so that Infinite Gaze can be given its native 3-s history, and keep at most 200 windows per
clip (fixed seed). All methods are scored on the same windows: 2{,}022 in the 15 DIEM test clips, 577 in the 91 DHF1K
test clips with at least one, 3{,}301 in the 18 GazeCom and 11{,}381 in 210 LEDOV clips.

\subsection{Metric and decision rule}
\label{sec:metric}

Each method draws $K=16$ trajectories $\{\hat Y_i\}$ per window. We score them against the observer's actual trajectory
$Y$ with the energy score~\cite{gneiting2007strictly}
\begin{equation}
\mathrm{ES}=\frac1K\sum_{i}\lVert \hat Y_i-Y\rVert-\frac{1}{2K(K-1)}\sum_{i\neq j}\lVert \hat Y_i-\hat Y_j\rVert ,
\end{equation}
where $\lVert\cdot\rVert$ is the Euclidean norm of the whole $60\times2$ trajectory in video heights. The energy score is
strictly proper, so it is minimized in expectation only by the true predictive distribution; it penalizes both
misplaced and over- or under-dispersed samples, and, unlike scores computed frame by frame, it depends on the joint
structure of each trajectory, though weakly~\cite{pinson2013discrimination}, so we also compare movement statistics
and trajectory distances (\cref{tab:motion,tab:seq}). We average it over the windows of a clip, then over clips, and also report it on the first
0.5\,s and the last 1\,s of the target.

Every method is run with three sampling seeds. A comparison between CondGaze and a baseline uses the per-clip difference
of their scores, $\Delta$ (baseline minus CondGaze), and a bootstrap over clips (20{,}000 draws). CondGaze is declared
\emph{clearly better} when $\Delta$ is positive for each seed, the mean $\Delta$ is at least 2\% of the baseline's score,
and the lower bound of the 95\% interval is above zero.

\subsection{Baselines}
\label{sec:baselines}

Baselines receive the same observed second of gaze; field-based ones read CondGaze's maps;
none has a dataset label.
\begin{itemize}
\item \textbf{Stay}: all samples remain at the last observed point.
\item \textbf{Content-free prior} (\cref{sec:prior}), \ie CondGaze's initialization: the eye-movement model without video.
\item \textbf{Tilted Markov kernel}: a 30-Hz random walk with Gaussian-mixture steps fitted on training clips,
reweighted by $m^{\beta}$: ``saliency plus eye-movement statistics''.
\item \textbf{Sampling-time composition}: the content-free prior tilted by the field with posterior-sampling
guidance (\cref{sec:condgaze})~\cite{chung2023diffusion}: the same prior and field as CondGaze, so the comparison
isolates how the two are combined.
\item \textbf{DGaze-style regression}: the deterministic gaze forecasters of virtual reality~\cite{hu2020dgaze,hu2021fixationnet}
without head motion. A 2-D CNN reads CondGaze's field maps and a map of the last observed point, a 1-D CNN the observed
second, and fully connected layers regress the next 2\,s by squared error; samples add validation residuals to the mean.
\item \textbf{CondGMM}: CondGaze without diffusion. The same tokens, prior layers, field memory and lookups, trained on
the same data from the same initialization, output a mixture of Gaussian trajectories (mean plus random-walk
deviations) trained by likelihood; the number of components and the checkpoint were selected on validation.
\item \textbf{Infinite Gaze}~\cite{kang2026infinite}: an autoregressive diffusion model of raw gaze conditioned on
per-frame UNISAL latents, the most recent published generator of continuous gaze in video. We use the authors'
corrected release with the observer's own 3\,s of history, its native length; on its own DIEM benchmark it scores as
published (\cref{sec:supp_ig}).
\end{itemize}
The kernel's $\beta$ and composition's configuration were tuned on validation (\cref{tab:baseline_tuning}). We also report, as a reference rather than a forecaster, the trajectories of up to 16 \textbf{other observers} of the same
clip over the same 2\,s. This reference ignores the observer's history but knows where people looked.

\subsection{Protocol}
\label{sec:protocol}

Every design decision was made on training and validation data, and every evaluation was declared in
writing before it was scored. CondGaze, CondGMM and the field-based baselines were selected or tuned on
validation with one criterion (\cref{sec:supp_selection}). Everything was fixed before testing (\cref{sec:supp_protocol}).

\subsection{Results}
\label{sec:results}

\paragraph{Forecasting.} CondGaze has the lowest energy score on all four test sets and is clearly better than the
baselines in 22 of the 24 comparisons of \cref{tab:results} (intervals in \cref{tab:deltas}, examples in \cref{fig:qualitative}). On DHF1K it is level with composition: DHF1K's maps carry little timing information, even from a field trained
on its own gaze (\cref{sec:supp_transfer}). On GazeCom it is level with CondGMM, whose broad samples suit viewers who
move far (\cref{sec:supp_diagnose}), although they do not move like eyes (\cref{fig:diffusion}). Infinite Gaze trails
even the content-free prior.
Given only the last frame, CondGaze is clearly better than
the baselines given history in 17 of 24 comparisons (\cref{tab:onepoint}); with no gaze it scores
1.389 and 1.358 on DIEM and DHF1K (\cref{tab:h0}): the last point holds most of the history.

\begin{table}[t]
\centering
\footnotesize
\setlength{\tabcolsep}{4pt}
\begin{tabular}{@{}lcccc@{}}
\toprule
Whole clip, no gaze observed & DIEM & DHF1K & GazeCom & LEDOV \\
\midrule
CondGaze & \textbf{1.427} & 1.385 & \textbf{2.221} & \textbf{1.368} \\
\quad from the viewer's gaze & 1.430 & \textbf{1.381} & 2.225 & 1.382 \\
Field alone & 1.445 & 1.415$^{\ast}$ & 2.224 & 1.399$^{\ast}$ \\
Infinite Gaze & 1.604$^{\ast}$ & 1.979$^{\ast}$ & 2.693$^{\ast}$ & 1.817$^{\ast}$ \\
\bottomrule
\end{tabular}
\caption{\textbf{Gaze for whole videos, none observed} (test ES over each clip; \textbf{lower is better}). From one point drawn
from the field at the first frame, 2-s forecasts are chained to the end of the clip, each reading the last point of its
own sample; Infinite Gaze starts without history. Bold: lowest; $^{\ast}$: CondGaze clearly better. Every 2-s band in
\cref{tab:wholevideo_full}.}
\label{tab:wholevideo}
\end{table}

\begin{figure}[t]
\centering
\includegraphics[width=\linewidth]{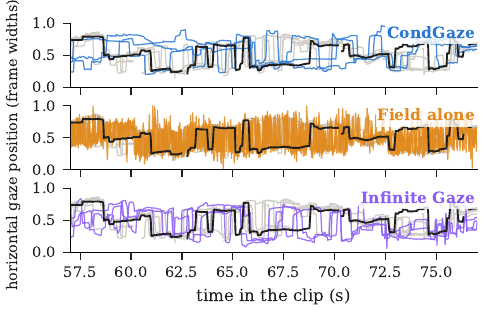}
\caption{\textbf{Gaze for a whole video, none observed.} Middle 20\,s of the 134-s clip of \cref{fig:mediation_teaser},
generated from its first frame: horizontal gaze of one viewer (black), the other viewers (grey) and three samples per
method made without that viewer's gaze (seed 0, as scored in \cref{tab:wholevideo}). CondGaze's and Infinite Gaze's
samples hold and jump like gaze; the field alone draws a new point every frame.}
\label{fig:wholevideo}
\end{figure}

\paragraph{Gaze for whole videos.} With no gaze observed, CondGaze started from field points and chained to the end of
each test clip is clearly better than Infinite Gaze, started without history, on all four test sets (\cref{tab:wholevideo})
and in each of their 15 time bands (\cref{tab:wholevideo_full}). Infinite Gaze drifts: on LEDOV its score rises by 0.45
from the first 2\,s to 10--30\,s, against 0.17 for CondGaze and 0.22 for the other viewers. CondGaze is clearly better
than the field alone on DHF1K and LEDOV and level on DIEM and GazeCom, but the field alone, drawn frame by frame, does
not move like eyes (\cref{fig:wholevideo}; more in \cref{fig:wholevideo_progression}). Starting from the viewer's own first gaze makes no difference over the clip,
and CondGaze also leads Infinite Gaze on that model's own benchmark (\cref{sec:supp_wholeclip}).

\subsection{Analysis}
\label{sec:analysis}

\begin{table}[t]
\centering
\footnotesize
\setlength{\tabcolsep}{4pt}
\begin{tabular}{@{}lcc@{\hspace{0.8em}}cc@{}}
\toprule
 & \multicolumn{2}{c}{DIEM val} & \multicolumn{2}{c}{DHF1K val} \\
\cmidrule(lr){2-3}\cmidrule(l){4-5}
Variant & ES$\downarrow$ & $\Delta$ & ES$\downarrow$ & $\Delta$ \\
\midrule
CondGaze & 1.221 &  & 1.151 &  \\
\midrule
$-$ field memory & 1.265 & \textbf{+0.043} & 1.167 & +0.016 \\
$-$ lookups & 1.236 & +0.014 & 1.173 & +0.022 \\
cross-fitted training maps & 1.244 & +0.023 & 1.158 & +0.007 \\
DHF1K windows without maps & 1.223 & +0.002 & 1.171 & +0.021 \\
no prior (random init.) & 1.226 & +0.005 & 1.154 & +0.004 \\
no prior, 130k steps & 1.259 & \textbf{+0.038} & 1.161 & +0.010 \\
memory reads video$^{\dagger}$ & 1.299 & \textbf{+0.078} & 1.218 & \textbf{+0.067} \\
\midrule
field $-$ UNISAL & 1.227 & +0.005 & 1.169 & +0.018 \\
field $-$ optical flow & 1.222 & +0.001 & 1.153 & +0.002 \\
field $-$ DINOv2 & 1.274 & \textbf{+0.053} & 1.193 & \textbf{+0.042} \\
field: UNISAL only & 1.282 & \textbf{+0.061} & 1.190 & \textbf{+0.039} \\
\bottomrule
\end{tabular}
\caption{\textbf{Ablations} (validation, three seeds). Each variant changes one component and is retrained with the
reported recipe; the field variants retrain the where-field without those inputs. $\Delta$: variant minus CondGaze (positive:
the component helps); bold: clear under the rule of \cref{sec:metric}. $^\dagger$: the memory reads features of the video
instead of the field, without lookups (CondGaze-V, \cref{sec:supp_mediation}). Intervals in \cref{tab:ablation}, map quality in \cref{tab:field}.}
\label{tab:ablation_main}
\end{table}

\begin{figure}[t]
\centering
\includegraphics[width=\linewidth]{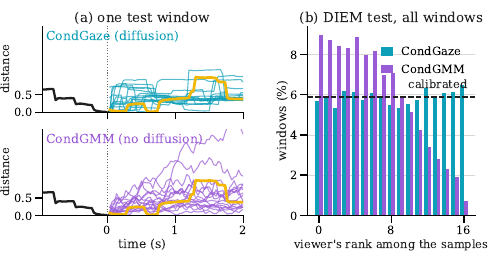}
\caption{\textbf{Why diffusion.} (a) Distance of gaze from the last observed point (video heights) in a DIEM test window:
the observed second (black), the viewer's next 2\,s (yellow) and 16 samples. CondGaze's samples hold and jump like real
gaze; those of CondGMM, the same model without diffusion, drift as random walks. (b) Over all DIEM test windows, the
rank of the viewer's net 2-s displacement among the 16 samples': flat when the spread is right, falling when the samples
move too far.}
\label{fig:diffusion}
\end{figure}

\paragraph{Why diffusion.}
CondGMM, CondGaze without diffusion, samples random walks around a few mean paths: the Wasserstein distances of its
steps, dwell times, jumps and net displacements to the observers' are 21 to 44 times CondGaze's, whose samples
keep the fixations and saccades of real gaze (\cref{fig:diffusion}a, \cref{tab:motion}). Its spread is off: on DIEM
test the observer moves less far than all samples in 9.0\% of windows (CondGaze 5.7\%, calibrated 5.9\%;
\cref{fig:diffusion}b, \cref{tab:calibration}).

\paragraph{Ablations.}
Each variant of \cref{tab:ablation_main} changes one component. The
field memory carries the gain on DIEM (+0.043, clear); the other choices point the same way, not clearly. Without the
prior, CondGaze is level at the same steps and clearly worse on DIEM at 130k (+0.038). A
memory reading fixed video features, not the field (CondGaze-V, \cref{sec:supp_mediation}) is clearly worse on both
datasets (+0.078, +0.067), worse than none.

\paragraph{What the field needs.}
Content features carry the forecast: with the field retrained without DINOv2, or with UNISAL alone, the score rises
clearly on both datasets (\cref{tab:ablation_main}). Without UNISAL, the maps clearly worsen (\cref{tab:field}) but not the
forecasts: a better population map is not automatically a better input for forecasting an individual. Unretrained, CondGaze also reads the maps of
the published UNISAL model, 6 to 12\% worse but still clearly ahead of composition given them on three test sets
(\cref{sec:supp_unisal}).

\paragraph{Other viewers of the same video.}
Where $K$ other viewers of a video were recorded, CondGaze can read
$(1-\lambda)M+\lambda C$, $C$ their blurred gaze histogram, $\lambda=K/(K+\kappa)$ (\cref{sec:supp_crowd}, \cref{tab:crowd_full}). Unretrained, it improves on every test set as $K$ grows, clearly on DIEM and
EndoGaze (8.1 and 6.0\% at $K=5$) and GazeCom ($K=5$), and reads the maps better than the kernel on all four test sets and composition on three.

\paragraph{Live forecasting.}
CondGaze reads the maps up to 2\,s ahead. Live, an anticipatory field trained without gaze supplies them, and CondGaze is fine-tuned on
them (\cref{sec:supp_live}). It then loses 0.6 to 9.2\% against the recorded video, yet stays clearly better than
composition and the kernel given the same maps on DIEM, GazeCom and LEDOV. Sixteen samples take 0.95\,s on a V100 (0.23\,s with 8 noise levels; \cref{sec:supp_live}).

\subsection{Application: how a detector's box moves gaze}
\label{sec:application}

A computer-aided detection (CADe) system for colonoscopy that forecast where the reader will look, with and without its
prompt, could prompt only when needed; we test forecasting under the prompt. EndoGaze~\cite{zhu2025eyetracking} records 15 readers at 30\,Hz watching 60
colonoscopy clips without CADe. We split the clips 36/12/12, train the where-field on the
training readers' gaze, and fine-tune every learned model, Infinite Gaze included, and select on validation
(\cref{sec:supp_endogaze}). On the test clips, the fine-tuned CondGaze has the lowest energy score (1.025), clearly better
than CondGMM, Infinite Gaze (1.322 fine-tuned) and the field alone, and ahead of the prior, composition and
the kernel without a clear difference (\cref{tab:endogaze}).

\paragraph{Counterfactual forecasts.} By field mediation (\cref{sec:mediation}), a forecast from an edited video is a
forecast under that edit. EndoGaze's video also exists with the detector's boxes drawn in, watched by 22 readers (11 also saw the plain one); we train a field on both versions, each reader against the video they saw
(\cref{sec:supp_counterfactual}). At 14 test box onsets, CondGaze reading the boxed video's field
forecasts the boxed sessions far better than the plain video's (0.950 against 1.211, all 8 clips) and clearly
better than composition and the field alone (\cref{tab:counterfactual}). It predicts the box's pull at 0.5 and 1\,s: 0.16 and 0.17 against 0.15 and 0.19 measured
(composition 0.05, 0.09).

\begin{table}[t]
\centering
\footnotesize
\setlength{\tabcolsep}{4pt}
\begin{tabular}{@{}llcccc@{}}
\toprule
 & & \multicolumn{2}{c}{ES, boxed sessions} & \multicolumn{2}{c}{Pull} \\
\cmidrule(lr){3-4}\cmidrule(l){5-6}
Reads & Fine-tuned on & ES$\downarrow$ & $\Delta$ & 0.5\,s & 1\,s \\
\midrule
CondGaze & both & 0.950 &  & 0.16 & 0.17 \\
 & plain only & 0.948 & $-$0.002 & 0.15 & 0.17 \\
\midrule
CondGaze-V & both & 1.067 &  & 0.12 & 0.14 \\
 & plain only & 1.269 & +0.202$^{\ast}$ & 0.01 & 0.04 \\
\midrule
\textit{Measured} &  &  &  & 0.15 & 0.19 \\
\bottomrule
\end{tabular}
\caption{\textbf{Only the field must see the intervention} (EndoGaze test). ES of the CADe readers' windows
from the boxed video; $\Delta$: plain only minus both, $^{\ast}$: clear. Pull: share of samples in the box, boxed minus
plain input (\cref{tab:counterfactual}).}
\label{tab:mediation}
\end{table}

\paragraph{Only the field must see the intervention.} As field mediation predicts, CondGaze fine-tuned on the plain
video alone, which never saw a box, does as well with the new field (0.948 against 0.950) and predicts the same pull
(\cref{tab:mediation}). As a control, CondGaze-V, trained alike, reads fixed video features (\cref{sec:supp_mediation}): fine-tuned on both versions it scores
1.067, on the plain video only clearly worse (1.269, all 8 clips), predicting almost no pull (0.01 and 0.04).

\paragraph{An intervention as a layer of the field.} A detection system knows where and when it draws its box, so the
boxed field can be the plain one with a gain on the box region depending on the time $s$ since onset,
$\log M'=\log M(V)+\gamma(s)\,w_{\mathrm{box}}-\log Z$, six values fitted on boxed training sessions. Fitted
on one reader, it lets the plain-only CondGaze forecast boxed test sessions at 0.979,
level with the retrained field (0.948), far from the plain one (1.243), with a pull of 0.13 and 0.24 at 0.5 and 1\,s
(\cref{sec:supp_zeroshot}). With no gaze under the box, a ratio of
DIEM fields recovers 46\% of the gap.

\subsection{Limitations}
\label{sec:limitations}

\paragraph{Movement scale and size.}
GazeCom viewers move 60\% farther than DIEM viewers and escape all 16 samples in 22\% of the windows (5.9\% if
calibrated), as for every forecaster but CondGMM (\cref{sec:supp_diagnose}). Personal style enters only through the observed gaze; with none, CondGaze generates a plausible viewer, not a
particular one; DIEM test has 15 clips, GazeCom 18. Data use and misuse: \cref{sec:supp_ethics}.

\section{Conclusion}
\label{sec:conclusion}
A content-free diffusion prior of eye movements becomes a strong forecaster of an individual's gaze when it learns to
read a predicted where-field instead of being steered by it: under a strictly proper score,
it outperformed Infinite Gaze on four datasets, also over whole videos with no gaze observed, and composition of the
same parts on three. As the video enters only
through the field, an intervention needs only a field that has seen it, or a six-parameter layer of the field fitted on a
single reader, as the pull of a detector's prompt on endoscopists' gaze showed; other viewers' gaze improves the field, and a
forecast of it makes CondGaze live.

\section*{LLM Usage Statement}
We used Claude (Anthropic), through the Claude Code assistant, throughout this work. It wrote most of the code for data
processing, training, evaluation and figures, launched and monitored experiments under our direction, helped analyze
results and proposed analyses, and drafted and edited text of the paper and the supplementary material, including the
related work. The authors set the research questions, chose and checked the method, protocol and results, and take full
responsibility for all content.

{
    \small
    \bibliographystyle{ieeenat_fullname}
    \bibliography{main}

\begin{thebibliography}{47}
\providecommand{\natexlab}[1]{#1}
\providecommand{\url}[1]{\texttt{#1}}
\expandafter\ifx\csname urlstyle\endcsname\relax
  \providecommand{\doi}[1]{doi: #1}\else
  \providecommand{\doi}{doi: \begingroup \urlstyle{rm}\Url}\fi

\bibitem[Boccignone and Ferraro(2004)]{boccignone2004modelling}
Giuseppe Boccignone and Mario Ferraro.
\newblock Modelling gaze shift as a constrained random walk.
\newblock \emph{Physica A: Statistical Mechanics and its Applications}, 331\penalty0 (1--2):\penalty0 207--218, 2004.

\bibitem[Cartella et~al.(2025)Cartella, Cuculo, D'Amelio, Cornia, Boccignone, and Cucchiara]{cartella2025modeling}
Giuseppe Cartella, Vittorio Cuculo, Alessandro D'Amelio, Marcella Cornia, Giuseppe Boccignone, and Rita Cucchiara.
\newblock Modeling human gaze behavior with diffusion models for unified scanpath prediction.
\newblock In \emph{2025 IEEE/CVF International Conference on Computer Vision (ICCV)}, pages 16206--16216, 2025.

\bibitem[Chernozhukov et~al.(2018)Chernozhukov, Chetverikov, Demirer, Duflo, Hansen, Newey, and Robins]{chernozhukov2018double}
Victor Chernozhukov, Denis Chetverikov, Mert Demirer, Esther Duflo, Christian Hansen, Whitney Newey, and James Robins.
\newblock Double/debiased machine learning for treatment and structural parameters.
\newblock \emph{The Econometrics Journal}, 21\penalty0 (1):\penalty0 C1--C68, 2018.

\bibitem[Chung et~al.(2023)Chung, Kim, McCann, Klasky, and Ye]{chung2023diffusion}
Hyungjin Chung, Jeongsol Kim, Michael~Thompson McCann, Marc~Louis Klasky, and Jong~Chul Ye.
\newblock Diffusion posterior sampling for general noisy inverse problems.
\newblock In \emph{The Eleventh International Conference on Learning Representations}, 2023.

\bibitem[D'Amelio et~al.(2025)D'Amelio, Cartella, Cuculo, Lucchi, Cornia, Cucchiara, and Boccignone]{damelio2025tpp}
Alessandro D'Amelio, Giuseppe Cartella, Vittorio Cuculo, Manuele Lucchi, Marcella Cornia, Rita Cucchiara, and Giuseppe Boccignone.
\newblock {TPP-Gaze}: Modelling gaze dynamics in space and time with neural temporal point processes.
\newblock In \emph{2025 IEEE/CVF Winter Conference on Applications of Computer Vision (WACV)}, pages 8786--8795, 2025.

\bibitem[Dhariwal and Nichol(2021)]{dhariwal2021diffusion}
Prafulla Dhariwal and Alexander Nichol.
\newblock Diffusion models beat {GANs} on image synthesis.
\newblock In \emph{Advances in Neural Information Processing Systems}, pages 8780--8794, 2021.

\bibitem[Dorr et~al.(2010)Dorr, Martinetz, Gegenfurtner, and Barth]{dorr2010variability}
M. Dorr, T. Martinetz, K.~R. Gegenfurtner, and E. Barth.
\newblock Variability of eye movements when viewing dynamic natural scenes.
\newblock \emph{Journal of Vision}, 10\penalty0 (10):\penalty0 28, 2010.

\bibitem[Droste et~al.(2020)Droste, Jiao, and Noble]{droste2020unified}
Richard Droste, Jianbo Jiao, and J.~Alison Noble.
\newblock Unified image and video saliency modeling.
\newblock In \emph{Computer Vision -- ECCV 2020}, pages 419--435, 2020.

\bibitem[Du et~al.(2023)Du, Durkan, Strudel, Tenenbaum, Dieleman, Fergus, Sohl-Dickstein, Doucet, and Grathwohl]{du2023reduce}
Yilun Du, Conor Durkan, Robin Strudel, Joshua~B. Tenenbaum, Sander Dieleman, Rob Fergus, Jascha Sohl-Dickstein, Arnaud Doucet, and Will~Sussman Grathwohl.
\newblock Reduce, reuse, recycle: Compositional generation with energy-based diffusion models and {MCMC}.
\newblock In \emph{Proceedings of the 40th International Conference on Machine Learning}, pages 8489--8510, 2023.

\bibitem[Eiter and Mannila(1994)]{eiter1994computing}
Thomas Eiter and Heikki Mannila.
\newblock Computing discrete {F}r{\'e}chet distance.
\newblock Technical Report CD-TR 94/64, Christian Doppler Laboratory for Expert Systems, Technische Universit{\"a}t Wien, 1994.

\bibitem[Farneb{\"a}ck(2003)]{farneback2003two}
Gunnar Farneb{\"a}ck.
\newblock Two-frame motion estimation based on polynomial expansion.
\newblock In \emph{Scandinavian Conference on Image Analysis (SCIA)}, pages 363--370, 2003.

\bibitem[Gibbs and Cand{\`e}s(2021)]{gibbs2021adaptive}
Isaac Gibbs and Emmanuel Cand{\`e}s.
\newblock Adaptive conformal inference under distribution shift.
\newblock In \emph{Advances in Neural Information Processing Systems}, pages 1660--1672, 2021.

\bibitem[Gneiting and Raftery(2007)]{gneiting2007strictly}
Tilmann Gneiting and Adrian~E Raftery.
\newblock Strictly proper scoring rules, prediction, and estimation.
\newblock \emph{Journal of the American Statistical Association}, 102\penalty0 (477):\penalty0 359--378, 2007.

\bibitem[Gneiting et~al.(2008)Gneiting, Stanberry, Grimit, Held, and Johnson]{gneiting2008assessing}
Tilmann Gneiting, Larissa~I. Stanberry, Eric~P. Grimit, Leonhard Held, and Nicholas~A. Johnson.
\newblock Assessing probabilistic forecasts of multivariate quantities, with an application to ensemble predictions of surface winds.
\newblock \emph{TEST}, 17\penalty0 (2):\penalty0 211--235, 2008.

\bibitem[Gu et~al.(2022)Gu, Chen, Li, Lin, Rao, Zhou, and Lu]{gu2022stochastic}
Tianpei Gu, Guangyi Chen, Junlong Li, Chunze Lin, Yongming Rao, Jie Zhou, and Jiwen Lu.
\newblock Stochastic trajectory prediction via motion indeterminacy diffusion.
\newblock In \emph{2022 IEEE/CVF Conference on Computer Vision and Pattern Recognition (CVPR)}, pages 17092--17101, 2022.

\bibitem[Ho and Salimans(2022)]{ho2022classifier}
Jonathan Ho and Tim Salimans.
\newblock Classifier-free diffusion guidance.
\newblock \emph{arXiv preprint arXiv:2207.12598}, 2022.

\bibitem[Hu et~al.(2019)Hu, Zhang, Li, Wang, and Manocha]{hu2019sgaze}
Zhiming Hu, Congyi Zhang, Sheng Li, Guoping Wang, and Dinesh Manocha.
\newblock {SGaze}: A data-driven eye-head coordination model for realtime gaze prediction.
\newblock \emph{IEEE Transactions on Visualization and Computer Graphics}, 25\penalty0 (5):\penalty0 2002--2010, 2019.

\bibitem[Hu et~al.(2020)Hu, Li, Zhang, Yi, Wang, and Manocha]{hu2020dgaze}
Zhiming Hu, Sheng Li, Congyi Zhang, Kangrui Yi, Guoping Wang, and Dinesh Manocha.
\newblock {DGaze}: {CNN}-based gaze prediction in dynamic scenes.
\newblock \emph{IEEE Transactions on Visualization and Computer Graphics}, 26\penalty0 (5):\penalty0 1902--1911, 2020.

\bibitem[Hu et~al.(2021)Hu, Bulling, Li, and Wang]{hu2021fixationnet}
Zhiming Hu, Andreas Bulling, Sheng Li, and Guoping Wang.
\newblock {FixationNet}: Forecasting eye fixations in task-oriented virtual environments.
\newblock \emph{IEEE Transactions on Visualization and Computer Graphics}, 27\penalty0 (5):\penalty0 2681--2690, 2021.

\bibitem[Itti et~al.(1998)Itti, Koch, and Niebur]{itti1998model}
L. Itti, C. Koch, and E. Niebur.
\newblock A model of saliency-based visual attention for rapid scene analysis.
\newblock \emph{IEEE Transactions on Pattern Analysis and Machine Intelligence}, 20\penalty0 (11):\penalty0 1254--1259, 1998.

\bibitem[Jain et~al.(2021)Jain, Yarlagadda, Jyoti, Karthik, Subramanian, and Gandhi]{jain2021vinet}
Samyak Jain, Pradeep Yarlagadda, Shreyank Jyoti, Shyamgopal Karthik, Ramanathan Subramanian, and Vineet Gandhi.
\newblock {ViNet}: Pushing the limits of visual modality for audio-visual saliency prediction.
\newblock In \emph{2021 IEEE/RSJ International Conference on Intelligent Robots and Systems (IROS)}, pages 3520--3527, 2021.

\bibitem[Jiang et~al.(2023)Jiang, Cornman, Park, Sapp, Zhou, and Anguelov]{jiang2023motiondiffuser}
Chiyu~Max Jiang, Andre Cornman, Cheolho Park, Benjamin Sapp, Yin Zhou, and Dragomir Anguelov.
\newblock {MotionDiffuser}: Controllable multi-agent motion prediction using diffusion.
\newblock In \emph{2023 IEEE/CVF Conference on Computer Vision and Pattern Recognition (CVPR)}, pages 9644--9653, 2023.

\bibitem[Jiang et~al.(2018)Jiang, Xu, Liu, Qiao, and Wang]{jiang2018deepvs}
Lai Jiang, Mai Xu, Tie Liu, Minglang Qiao, and Zulin Wang.
\newblock {DeepVS}: A deep learning based video saliency prediction approach.
\newblock In \emph{Computer Vision -- ECCV 2018}, pages 625--642, 2018.

\bibitem[Kang et~al.(2026)Kang, Groth, Wu, Torrens, Sangkloy, Wetzstein, and Sun]{kang2026infinite}
Jenna Kang, Colin Groth, Tong Wu, Finley Torrens, Patsorn Sangkloy, Gordon Wetzstein, and Qi Sun.
\newblock Infinite gaze generation for videos with autoregressive diffusion.
\newblock In \emph{Computer Vision -- ECCV 2026}, pages 75--92, 2026.

\bibitem[Kara et~al.(2025)Kara, Nisar, and Rehg]{kara2025diffeye}
Ozgur Kara, Harris Nisar, and James Rehg.
\newblock {DiffEye}: Diffusion-based continuous eye-tracking data generation conditioned on natural images.
\newblock In \emph{Advances in Neural Information Processing Systems}, pages 154345--154368, 2025.

\bibitem[Karras et~al.(2022)Karras, Aittala, Aila, and Laine]{karras2022elucidating}
Tero Karras, Miika Aittala, Timo Aila, and Samuli Laine.
\newblock Elucidating the design space of diffusion-based generative models.
\newblock In \emph{Advances in Neural Information Processing Systems}, pages 26565--26577, 2022.

\bibitem[K{\"u}mmerer and Bethge(2021)]{kummerer2021state}
Matthias K{\"u}mmerer and Matthias Bethge.
\newblock State-of-the-art in human scanpath prediction.
\newblock \emph{arXiv preprint arXiv:2102.12239}, 2021.

\bibitem[K{\"u}mmerer et~al.(2022)K{\"u}mmerer, Bethge, and Wallis]{kummerer2022deepgaze}
Matthias K{\"u}mmerer, Matthias Bethge, and Thomas S.~A. Wallis.
\newblock {DeepGaze III}: Modeling free-viewing human scanpaths with deep learning.
\newblock \emph{Journal of Vision}, 22\penalty0 (5):\penalty0 7, 2022.

\bibitem[Le~Meur and Liu(2015)]{lemeur2015saccadic}
Olivier Le~Meur and Zhi Liu.
\newblock Saccadic model of eye movements for free-viewing condition.
\newblock \emph{Vision Research}, 116:\penalty0 152--164, 2015.

\bibitem[Liu et~al.(2022)Liu, Li, Du, Torralba, and Tenenbaum]{liu2022compositional}
Nan Liu, Shuang Li, Yilun Du, Antonio Torralba, and Joshua~B. Tenenbaum.
\newblock Compositional visual generation with composable diffusion models.
\newblock In \emph{Computer Vision -- ECCV 2022}, pages 423--439, 2022.

\bibitem[Mangalam et~al.(2021)Mangalam, An, Girase, and Malik]{mangalam2021goals}
Karttikeya Mangalam, Yang An, Harshayu Girase, and Jitendra Malik.
\newblock From goals, waypoints \& paths to long term human trajectory forecasting.
\newblock In \emph{2021 IEEE/CVF International Conference on Computer Vision (ICCV)}, pages 15213--15222, 2021.

\bibitem[Min and Corso(2019)]{min2019tased}
Kyle Min and Jason Corso.
\newblock {TASED-Net}: Temporally-aggregating spatial encoder-decoder network for video saliency detection.
\newblock In \emph{2019 IEEE/CVF International Conference on Computer Vision (ICCV)}, pages 2394--2403, 2019.

\bibitem[Mital et~al.(2011)Mital, Smith, Hill, and Henderson]{mital2011clustering}
Parag~K. Mital, Tim~J. Smith, Robin~L. Hill, and John~M. Henderson.
\newblock Clustering of gaze during dynamic scene viewing is predicted by motion.
\newblock \emph{Cognitive Computation}, 3\penalty0 (1):\penalty0 5--24, 2011.

\bibitem[Oquab et~al.(2024)Oquab, Darcet, Moutakanni, Vo, Szafraniec, Khalidov, Fernandez, Haziza, Massa, El-Nouby, et~al.]{oquab2024dinov2}
Maxime Oquab, Timoth{\'e}e Darcet, Th{\'e}o Moutakanni, Huy~V. Vo, Marc Szafraniec, Vasil Khalidov, Pierre Fernandez, Daniel Haziza, Francisco Massa, Alaaeldin El-Nouby, et~al.
\newblock {DINOv2}: Learning robust visual features without supervision.
\newblock \emph{Transactions on Machine Learning Research}, 2024.

\bibitem[Palmer et~al.(2026)Palmer, Palasek, and Abdelkawy]{palmer2026beyond}
Luke Palmer, Petar Palasek, and Hazem Abdelkawy.
\newblock Beyond scanpaths: Graph-based gaze simulation in dynamic scenes.
\newblock In \emph{Proceedings of the IEEE/CVF Conference on Computer Vision and Pattern Recognition (CVPR)}, pages 15199--15211, 2026.

\bibitem[Pinson and Tastu(2013)]{pinson2013discrimination}
Pierre Pinson and Julija Tastu.
\newblock Discrimination ability of the energy score.
\newblock Technical report, Technical University of Denmark, 2013.

\bibitem[Rempe et~al.(2023)Rempe, Luo, Peng, Yuan, Kitani, Kreis, Fidler, and Litany]{rempe2023trace}
Davis Rempe, Zhengyi Luo, Xue~Bin Peng, Ye Yuan, Kris Kitani, Karsten Kreis, Sanja Fidler, and Or Litany.
\newblock {Trace and Pace}: Controllable pedestrian animation via guided trajectory diffusion.
\newblock In \emph{2023 IEEE/CVF Conference on Computer Vision and Pattern Recognition (CVPR)}, pages 13756--13766, 2023.

\bibitem[Roth et~al.(2023)Roth, Rolfs, Hellwich, and Obermayer]{roth2023objects}
Nicolas Roth, Martin Rolfs, Olaf Hellwich, and Klaus Obermayer.
\newblock Objects guide human gaze behavior in dynamic real-world scenes.
\newblock \emph{PLOS Computational Biology}, 19\penalty0 (10):\penalty0 e1011512, 2023.

\bibitem[Ryan et~al.(2026)Ryan, Ananthabhotla, Qian, Hoffman, Rehg, Ithapu, and Murdock]{ryan2026forecasting}
Fiona Ryan, Ishwarya Ananthabhotla, Yijun Qian, Judy Hoffman, James~M. Rehg, Vamsi~Krishna Ithapu, and Calvin Murdock.
\newblock Forecasting {3D} scanpaths in egocentric video.
\newblock In \emph{Proceedings of the IEEE/CVF Conference on Computer Vision and Pattern Recognition (CVPR)}, pages 42824--42835, 2026.

\bibitem[Sakoe and Chiba(1978)]{sakoe1978dynamic}
H. Sakoe and S. Chiba.
\newblock Dynamic programming algorithm optimization for spoken word recognition.
\newblock \emph{IEEE Transactions on Acoustics, Speech, and Signal Processing}, 26\penalty0 (1):\penalty0 43--49, 1978.

\bibitem[Wang et~al.(2018)Wang, Shen, Guo, Cheng, and Borji]{wang2018revisiting}
Wenguan Wang, Jianbing Shen, Fang Guo, Ming-Ming Cheng, and Ali Borji.
\newblock Revisiting video saliency: A large-scale benchmark and a new model.
\newblock In \emph{2018 IEEE/CVF Conference on Computer Vision and Pattern Recognition}, pages 4894--4903, 2018.

\bibitem[Xu et~al.(2018)Xu, Dong, Wu, Sun, Shi, Yu, and Gao]{xu2018gaze}
Yanyu Xu, Yanbing Dong, Junru Wu, Zhengzhong Sun, Zhiru Shi, Jingyi Yu, and Shenghua Gao.
\newblock Gaze prediction in dynamic {360$^\circ$} immersive videos.
\newblock In \emph{2018 IEEE/CVF Conference on Computer Vision and Pattern Recognition}, pages 5333--5342, 2018.

\bibitem[Yang et~al.(2024)Yang, Mondal, Ahn, Xue, Zelinsky, Hoai, and Samaras]{yang2024unifying}
Zhibo Yang, Sounak Mondal, Seoyoung Ahn, Ruoyu Xue, Gregory Zelinsky, Minh Hoai, and Dimitris Samaras.
\newblock Unifying top-down and bottom-up scanpath prediction using transformers.
\newblock In \emph{2024 IEEE/CVF Conference on Computer Vision and Pattern Recognition (CVPR)}, pages 1683--1693, 2024.

\bibitem[Zhang et~al.(2023)Zhang, Rao, and Agrawala]{zhang2023adding}
Lvmin Zhang, Anyi Rao, and Maneesh Agrawala.
\newblock Adding conditional control to text-to-image diffusion models.
\newblock In \emph{2023 IEEE/CVF International Conference on Computer Vision (ICCV)}, pages 3813--3824, 2023.

\bibitem[Zhang et~al.(2017)Zhang, Ma, Lim, Zhao, and Feng]{zhang2017deep}
Mengmi Zhang, Keng~Teck Ma, Joo~Hwee Lim, Qi Zhao, and Jiashi Feng.
\newblock {Deep Future Gaze}: Gaze anticipation on egocentric videos using adversarial networks.
\newblock In \emph{2017 IEEE Conference on Computer Vision and Pattern Recognition (CVPR)}, pages 3539--3548, 2017.

\bibitem[Zhao et~al.(2026)Zhao, Kara, Kim, and Rehg]{zhao2026stdiffeye}
Brian~Nlong Zhao, Ozgur Kara, Junho Kim, and James~M. Rehg.
\newblock {ST-DiffEye}: Diffusion-based continuous gaze generation via joint scanpath-trajectory modeling.
\newblock \emph{arXiv preprint arXiv:2606.15486}, 2026.

\bibitem[Zhu et~al.(2025)Zhu, Yang, Fu, Zhang, Zhang, Li, Wang, and Zhou]{zhu2025eyetracking}
Yan Zhu, Rui-Jie Yang, Pei-Yao Fu, Zhen Zhang, Yi-Zhe Zhang, Quan-Lin Li, Shuo Wang, and Ping-Hong Zhou.
\newblock Eye-tracking dataset of endoscopist-{AI} teaming during colonoscopy: Retrospective and real-time acquisition.
\newblock \emph{Scientific Data}, 12\penalty0 (1):\penalty0 212, 2025.

\end{thebibliography}
}

\clearpage
\setcounter{section}{0}\setcounter{table}{0}\setcounter{figure}{0}
\renewcommand{\thesection}{S\arabic{section}}
\renewcommand{\thetable}{S\arabic{table}}
\renewcommand{\thefigure}{S\arabic{figure}}
\maketitlesupplementary
\makeatletter
\setlength{\@fptop}{0pt}\setlength{\@fpsep}{12pt plus 2pt}\setlength{\@fpbot}{0pt plus 1fil}
\setlength{\@dblfptop}{0pt}\setlength{\@dblfpsep}{12pt plus 2pt}\setlength{\@dblfpbot}{0pt plus 1fil}
\makeatother
\setcounter{topnumber}{4}\setcounter{dbltopnumber}{4}\setcounter{totalnumber}{8}
\renewcommand{\topfraction}{0.95}\renewcommand{\dbltopfraction}{0.95}\renewcommand{\textfraction}{0.05}
\renewcommand{\floatpagefraction}{0.5}\renewcommand{\dblfloatpagefraction}{0.5}

\begin{table*}[t]
\centering
\small
\begin{tabular}{@{}lccc@{\hspace{1.2em}}ccc@{}}
\toprule
 & \multicolumn{3}{c}{DIEM test} & \multicolumn{3}{c}{DHF1K test} \\
\cmidrule(lr){2-4}\cmidrule(l){5-7}
Method & 0--2\,s & 0--0.5\,s & 1--2\,s & 0--2\,s & 0--0.5\,s & 1--2\,s \\
\midrule
Stay at last point & 2.075 & 0.578 & 1.630 & 1.801 & 0.575 & 1.361 \\
\midrule
Content-free prior & 1.395 & 0.435 & 1.077 & 1.235 & 0.435 & 0.913 \\
Infinite Gaze~\cite{kang2026infinite}$^\dagger$ & 1.416 & 0.516 & 1.059 & 1.719 & 0.645 & 1.278 \\
Tilted Markov kernel & 1.355 & 0.449 & 1.015 & 1.166 & 0.428 & 0.846 \\
Sampling-time composition & 1.322 & 0.436 & 0.996 & 1.132 & 0.413 & 0.824 \\
\textbf{CondGaze (ours)} & \textbf{1.178} & \textbf{0.398} & \textbf{0.883} & \textbf{1.117} & \textbf{0.405} & \textbf{0.821} \\
\midrule
\textit{Other observers (reference)}$^\ddagger$ & \textit{1.069} & -- & -- & \textit{1.039} & -- & -- \\
\bottomrule
\end{tabular}
\caption{\textbf{2-s gaze forecasting on the test partitions.} Energy score (lower is better) of 16 samples against
the observer's next 2\,s, in video heights; mean over windows, clips and three seeds (DIEM: 15 clips,
2,022 windows; DHF1K: 91 clips, 577 windows); 0--0.5\,s and
1--2\,s: the first 15 and last 30 target frames. $^\dagger$Given its native 3\,s of history; trained on gaze of 11 of the 15
DIEM test clips. $^\ddagger$Other observers of the same clip and 2\,s used as samples (not a forecaster), on the windows
with at least two of them, where CondGaze scores 1.178 (DIEM) and 1.174 (DHF1K).}
\label{tab:main}
\end{table*}

\begin{table*}[t]
\centering
\scriptsize
\setlength{\tabcolsep}{2pt}
\begin{tabular}{@{}lcc@{\hspace{0.5em}}cc@{\hspace{0.5em}}cc@{\hspace{0.5em}}cc@{}}
\toprule
 & \multicolumn{2}{c}{DIEM test} & \multicolumn{2}{c}{DHF1K test} & \multicolumn{2}{c}{GazeCom test} & \multicolumn{2}{c}{LEDOV test} \\
\cmidrule(lr){2-3}\cmidrule(lr){4-5}\cmidrule(lr){6-7}\cmidrule(lr){8-9}
CondGaze vs. & $\Delta$ [95\% CI] & clips & $\Delta$ [95\% CI] & clips & $\Delta$ [95\% CI] & clips & $\Delta$ [95\% CI] & clips \\
\midrule
Infinite Gaze & +0.238 [+0.150, +0.319]$^{\ast}$ & 13/15 & +0.602 [+0.469, +0.753]$^{\ast}$ & 84/91 & +0.681 [+0.481, +0.944]$^{\ast}$ & 18/18 & +0.494 [+0.443, +0.547]$^{\ast}$ & 202/210 \\
Tilted Markov kernel & +0.178 [+0.108, +0.267]$^{\ast}$ & 14/15 & +0.049 [+0.018, +0.081]$^{\ast}$ & 60/91 & +0.095 [+0.057, +0.139]$^{\ast}$ & 16/18 & +0.087 [+0.068, +0.108]$^{\ast}$ & 156/210 \\
Sampling-time composition & +0.144 [+0.088, +0.203]$^{\ast}$ & 14/15 & +0.015 [$-$0.014, +0.045] & 47/91 & +0.162 [+0.112, +0.220]$^{\ast}$ & 17/18 & +0.098 [+0.078, +0.120]$^{\ast}$ & 159/210 \\
Content-free prior & +0.217 [+0.156, +0.273]$^{\ast}$ & 13/15 & +0.118 [+0.081, +0.156]$^{\ast}$ & 72/91 & +0.281 [+0.215, +0.345]$^{\ast}$ & 17/18 & +0.189 [+0.167, +0.210]$^{\ast}$ & 198/210 \\
CondGMM & +0.069 [+0.035, +0.097]$^{\ast}$ & 13/15 & +0.056 [+0.032, +0.082]$^{\ast}$ & 64/91 & +0.016 [$-$0.008, +0.036] & 14/18 & +0.042 [+0.032, +0.051]$^{\ast}$ & 157/210 \\
DGaze-style & +0.044 [+0.024, +0.065]$^{\ast}$ & 12/15 & +0.043 [+0.016, +0.072]$^{\ast}$ & 59/91 & +0.069 [+0.020, +0.121]$^{\ast}$ & 13/18 & +0.045 [+0.033, +0.057]$^{\ast}$ & 151/210 \\
\bottomrule
\end{tabular}
\caption{\textbf{Declared comparisons.} $\Delta$: the method's energy score minus CondGaze's (positive favours
CondGaze), with a clip-bootstrap 95\% interval (20{,}000 draws), and the clips where CondGaze is better. $^{\ast}$Clear:
$\Delta>0$ for each of the three seeds, mean $\Delta$ at least 2\% of the method's score, interval above zero; $^{\circ}$the same in the method's favour. Declared,
and the models frozen, before these scores were computed.}
\label{tab:deltas}
\end{table*}

\begin{table*}[t]
\centering
\small
\begin{tabular}{@{}lccc@{\hspace{1.5em}}ccc@{}}
\toprule
 & \multicolumn{3}{c}{DIEM val} & \multicolumn{3}{c}{DHF1K val} \\
\cmidrule(lr){2-4}\cmidrule(l){5-7}
Variant & ES$\downarrow$ & $\Delta$ & 95\% CI & ES$\downarrow$ & $\Delta$ & 95\% CI \\
\midrule
CondGaze & 1.221 & &  & 1.151 & &  \\
\midrule
$-$ field memory (cross-attention) & 1.265 & \textbf{+0.043} & [+0.020, +0.069] & 1.167 & +0.016 & [$-$0.006, +0.038] \\
$-$ trajectory-aligned lookups & 1.236 & +0.014 & [+0.003, +0.025] & 1.173 & +0.022 & [+0.005, +0.040] \\
cross-fitted instead of in-sample training maps & 1.244 & +0.023 & [+0.014, +0.033] & 1.158 & +0.007 & [$-$0.011, +0.026] \\
DHF1K training windows without maps & 1.223 & +0.002 & [$-$0.008, +0.011] & 1.171 & +0.021 & [$-$0.011, +0.048] \\
random initialization instead of the prior & 1.226 & +0.005 & [$-$0.003, +0.012] & 1.154 & +0.004 & [$-$0.016, +0.024] \\
random initialization, 130k steps & 1.259 & \textbf{+0.038} & [+0.022, +0.056] & 1.161 & +0.010 & [$-$0.016, +0.036] \\
memory reads the video, not the field; no lookups & 1.299 & \textbf{+0.078} & [+0.060, +0.098] & 1.218 & \textbf{+0.067} & [+0.032, +0.101] \\
\bottomrule
\end{tabular}
\caption{\textbf{Ablations on the validation partitions.} Each variant changes one component of the reported recipe and
is trained for the same number of steps, except the last row, trained for 130k steps, as many as the prior and CondGaze together
(three sampling seeds). $\Delta$ is the variant's energy score minus that of
CondGaze (positive: the changed component helps), with a clip-bootstrap 95\% interval; bold marks a clear difference
under the rule of \cref{tab:deltas}.}
\label{tab:ablation}
\end{table*}

\begin{table*}[t]
\centering
\footnotesize
\begin{tabular}{@{}lllcccc@{}}
\toprule
lookups & training maps & DHF1K maps & 10k steps & 20k & 30k & 40k \\
\midrule
yes & in-sample & yes & 1.233/1.165 & 1.224/1.155 & \underline{1.221/1.145} & 1.222/1.144 \\
yes & in-sample & no & 1.237/1.156 & 1.229/1.156 & 1.227/1.162 & 1.228/1.162 \\
yes & cross-fitted & yes & 1.250/1.170 & 1.246/1.161 & 1.245/1.153 & 1.246/1.148 \\
yes & cross-fitted & no & 1.255/1.168 & 1.251/1.188 & 1.250/1.197 & 1.250/1.194 \\
no & in-sample & yes & 1.245/1.176 & 1.238/1.164 & 1.239/1.146 & 1.242/1.145 \\
no & in-sample & no & 1.246/1.166 & 1.243/1.168 & 1.245/1.166 & 1.251/1.164 \\
no & cross-fitted & yes & 1.261/1.180 & 1.260/1.166 & 1.259/1.153 & 1.264/1.160 \\
no & cross-fitted & no & 1.267/1.162 & 1.265/1.177 & 1.265/1.193 & 1.269/1.202 \\
\midrule
\multicolumn{3}{@{}l}{selected recipe, no dataset label (reported)} & 1.237/1.162 & 1.225/1.160 & \textbf{1.221/1.151} & 1.228/1.159 \\
\bottomrule
\end{tabular}
\caption{\textbf{Selection of the reported model on the validation partitions.} Energy score on DIEM val / DHF1K val
(three seeds) at four checkpoints, guidance $w=1$. Top: the eight declared candidates of the recipe, which in this round
also received a dataset label; the selected recipe is underlined (at its checkpoint, $w=1.5$ and $w=2$ scored worse).
Bottom: the selected recipe trained and used without the label, from the label-free prior; the reported model is in bold.
The declared criterion is the mean of the two scores relative to an earlier model, weighted 2/3 (DIEM) and 1/3 (DHF1K).}
\label{tab:selection}
\end{table*}

\begin{table}[t]
\centering
\footnotesize
\begin{tabular}{@{}lcc@{}}
\toprule
Baseline configuration & DIEM val & DHF1K val \\
\midrule
composition, $\beta=1\,\mathrm{s}^{-1}$ & 1.337 & 1.208 \\
composition, $\beta=4\,\mathrm{s}^{-1}$, $\sigma\le0.5$ & 1.338 & 1.255 \\
tilted Markov kernel, $\beta=0.57$ & 1.383 & 1.179 \\
composition, $\beta=8\,\mathrm{s}^{-1}$, $\sigma\le0.5$ & 1.350 & 1.287 \\
composition, $\beta=2\,\mathrm{s}^{-1}$, $\sigma\le0.5$ & 1.365 & 1.265 \\
tilted Markov kernel, $\beta=1.0$ & 1.402 & 1.201 \\
composition, $\beta=2\,\mathrm{s}^{-1}$ & 1.399 & 1.264 \\
composition, $\beta=1\,\mathrm{s}^{-1}$, $\sigma\le0.5$ & 1.403 & 1.296 \\
composition, $\beta=16\,\mathrm{s}^{-1}$, $\sigma\le0.5$ & 1.398 & 1.335 \\
tilted Markov kernel, $\beta=0.25$ & 1.446 & 1.249 \\
tilted Markov kernel, $\beta=1.5$ & 1.449 & 1.257 \\
composition, $\beta=4\,\mathrm{s}^{-1}$ & 1.455 & 1.333 \\
composition, $\beta=32\,\mathrm{s}^{-1}$, $\sigma\le0.5$ & 1.451 & 1.363 \\
composition, $\beta=8\,\mathrm{s}^{-1}$ & 1.583 & 1.427 \\
composition, $\beta=32\,\mathrm{s}^{-1}$ & 1.787 & 1.686 \\
composition, $\beta=16\,\mathrm{s}^{-1}$ & 2.095 & 2.016 \\
\bottomrule
\end{tabular}
\caption{\textbf{Tuning of the field-based baselines} on the validation partitions with the criterion used for
CondGaze (energy score, three seeds), sorted by that criterion; the first row of each family is the evaluated setting.}
\label{tab:baseline_tuning}
\end{table}

\begin{table}[t]
\centering
\footnotesize
\begin{tabular}{@{}llccc@{}}
\toprule
 & & 1 frame & 0.5\,s & 1\,s \\
\midrule
DIEM & CondGaze & 1.240 & 1.226 & 1.221 \\
DIEM & prior & 1.659 & 1.537 & 1.474 \\
\midrule
DHF1K & CondGaze & 1.153 & 1.156 & 1.151 \\
DHF1K & prior & 1.421 & 1.375 & 1.356 \\
\bottomrule
\end{tabular}
\caption{\textbf{How much observed gaze?} Energy score of the 2-s forecast on the validation windows when only the last
frames of the observed second are given (three seeds); both models were trained with 1 to 30 history frames.}
\label{tab:history}
\end{table}

\begin{table*}[t]
\centering
\scriptsize
\setlength{\tabcolsep}{2pt}
\begin{tabular}{@{}lcc@{\hspace{0.5em}}cc@{\hspace{0.5em}}cc@{\hspace{0.5em}}cc@{}}
\toprule
 & \multicolumn{2}{c}{DIEM test} & \multicolumn{2}{c}{DHF1K test} & \multicolumn{2}{c}{GazeCom test} & \multicolumn{2}{c}{LEDOV test} \\
\cmidrule(lr){2-3}\cmidrule(lr){4-5}\cmidrule(lr){6-7}\cmidrule(lr){8-9}
CondGaze, last frame only, vs. & $\Delta$ [95\% CI] & clips & $\Delta$ [95\% CI] & clips & $\Delta$ [95\% CI] & clips & $\Delta$ [95\% CI] & clips \\
\midrule
\multicolumn{9}{@{}l}{\textit{baselines given their own history (1\,s; Infinite Gaze 3\,s)}} \\
\quad Infinite Gaze (3\,s) & +0.213 [+0.113, +0.303]$^{\ast}$ & 13/15 & +0.566 [+0.443, +0.706]$^{\ast}$ & 84/91 & +0.669 [+0.469, +0.929]$^{\ast}$ & 18/18 & +0.475 [+0.425, +0.528]$^{\ast}$ & 203/210 \\
\quad Tilted Markov kernel & +0.152 [+0.077, +0.246]$^{\ast}$ & 14/15 & +0.013 [$-$0.021, +0.046] & 50/91 & +0.082 [+0.046, +0.125]$^{\ast}$ & 16/18 & +0.069 [+0.050, +0.088]$^{\ast}$ & 137/210 \\
\quad Sampling-time composition & +0.118 [+0.055, +0.183]$^{\ast}$ & 14/15 & $-$0.020 [$-$0.064, +0.021] & 36/91 & +0.150 [+0.101, +0.205]$^{\ast}$ & 17/18 & +0.080 [+0.059, +0.102]$^{\ast}$ & 145/210 \\
\quad Content-free prior & +0.191 [+0.118, +0.256]$^{\ast}$ & 13/15 & +0.082 [+0.032, +0.133]$^{\ast}$ & 63/91 & +0.268 [+0.200, +0.335]$^{\ast}$ & 16/18 & +0.170 [+0.149, +0.191]$^{\ast}$ & 192/210 \\
\quad CondGMM & +0.043 [+0.004, +0.076]$^{\ast}$ & 12/15 & +0.021 [$-$0.010, +0.050] & 52/91 & +0.004 [$-$0.021, +0.023] & 11/18 & +0.023 [+0.014, +0.033] & 134/210 \\
\quad DGaze-style & +0.019 [$-$0.011, +0.046] & 9/15 & +0.008 [$-$0.018, +0.033] & 52/91 & +0.056 [+0.009, +0.105]$^{\ast}$ & 11/18 & +0.026 [+0.014, +0.039]$^{\ast}$ & 135/210 \\
\midrule
\multicolumn{9}{@{}l}{\textit{baselines also given only the last frame}} \\
\quad Sampling-time composition & +0.216 [+0.131, +0.316]$^{\ast}$ & 15/15 & +0.020 [$-$0.022, +0.060] & 49/91 & +0.177 [+0.132, +0.229]$^{\ast}$ & 18/18 & +0.137 [+0.111, +0.165]$^{\ast}$ & 162/210 \\
\quad Content-free prior & +0.361 [+0.272, +0.453]$^{\ast}$ & 15/15 & +0.221 [+0.163, +0.279]$^{\ast}$ & 78/91 & +0.430 [+0.362, +0.499]$^{\ast}$ & 18/18 & +0.311 [+0.286, +0.337]$^{\ast}$ & 204/210 \\
\quad CondGMM & +0.060 [+0.018, +0.098]$^{\ast}$ & 13/15 & +0.035 [+0.010, +0.059]$^{\ast}$ & 66/91 & +0.015 [$-$0.006, +0.032] & 12/18 & +0.035 [+0.026, +0.044]$^{\ast}$ & 152/210 \\
\quad DGaze-style & +0.034 [+0.007, +0.059]$^{\ast}$ & 11/15 & +0.033 [+0.008, +0.059]$^{\ast}$ & 58/91 & +0.073 [+0.026, +0.125]$^{\ast}$ & 12/18 & +0.037 [+0.025, +0.050]$^{\ast}$ & 146/210 \\
\midrule
\multicolumn{9}{@{}l}{\textit{energy score, observed second $\to$ last frame only}} \\
\quad CondGaze & 1.178 $\to$ 1.203 & +2.2\% & 1.117 $\to$ 1.152 & +3.2\% & 1.972 $\to$ 1.985 & +0.7\% & 1.251 $\to$ 1.270 & +1.5\% \\
\quad Sampling-time composition & 1.322 $\to$ 1.419 & +7.4\% & 1.132 $\to$ 1.172 & +3.5\% & 2.135 $\to$ 2.162 & +1.3\% & 1.350 $\to$ 1.406 & +4.2\% \\
\quad Content-free prior & 1.395 $\to$ 1.564 & +12.1\% & 1.235 $\to$ 1.374 & +11.2\% & 2.253 $\to$ 2.415 & +7.2\% & 1.440 $\to$ 1.581 & +9.8\% \\
\quad CondGMM & 1.247 $\to$ 1.264 & +1.4\% & 1.173 $\to$ 1.187 & +1.2\% & 1.989 $\to$ 2.000 & +0.5\% & 1.293 $\to$ 1.305 & +0.9\% \\
\quad DGaze-style & 1.222 $\to$ 1.237 & +1.2\% & 1.160 $\to$ 1.185 & +2.2\% & 2.041 $\to$ 2.058 & +0.8\% & 1.296 $\to$ 1.307 & +0.8\% \\
\bottomrule
\end{tabular}
\caption{\textbf{Forecasting from the last observed frame.} CondGaze given only the last of the 30 observed frames,
against the baselines of \cref{tab:results}, as in \cref{tab:deltas}: $\Delta$, the baseline's energy score minus
CondGaze's (positive favours CondGaze), clip-bootstrap 95\% interval, clips where CondGaze is better; $^{\ast}$/$^{\circ}$:
clear under the rule of \cref{tab:deltas}. The tilted Markov kernel reads only the current position; Infinite Gaze
takes a fixed 3-s history. Bottom: each model's score with the observed second and with its last frame only, and the
relative change. The models given only the last frame were trained with histories of 1 to 30 frames, as
CondGaze (\cref{sec:supp_history}); declared before it was computed.}
\label{tab:onepoint}
\end{table*}

\begin{table}[t]
\centering
\footnotesize
\setlength{\tabcolsep}{3pt}
\begin{tabular}{@{}lccc@{}}
\toprule
 & DIEM val & DHF1K val & GazeCom test \\
\midrule
Observer's net displacement & 0.301 & 0.256 & 0.483 \\
\midrule
\multicolumn{4}{@{}l}{\textit{Samples' median net displacement / observer's}} \\
\quad CondGaze & 0.89 & 0.82 & 0.67 \\
\quad CondGMM & 1.29 & 1.22 & 0.82 \\
\quad Content-free prior & 0.81 & 0.79 & 0.57 \\
\multicolumn{4}{@{}l}{\textit{Windows with the observer beyond all 16 samples (\%)}} \\
\quad CondGaze & 7.6 & 9.5 & 22.4 \\
\quad CondGMM & 0.9 & 0.5 & 5.5 \\
\multicolumn{4}{@{}l}{\textit{Dilation factor with the lowest energy score}} \\
\quad CondGaze & 1.1 & 1.1 & 1.25 \\
\quad CondGMM & 0.8 & 0.9 & 1.1 \\
\midrule
\multicolumn{4}{@{}l}{\textit{CondGMM minus CondGaze, by tercile of displacement}} \\
\quad lowest third & +0.086$^{\ast}$ & +0.054$^{\ast}$ & +0.015 \\
\quad middle third & +0.088$^{\ast}$ & +0.065$^{\ast}$ & +0.005 \\
\quad highest third & +0.067$^{\ast}$ & +0.017 & +0.022 \\
\bottomrule
\end{tabular}
\caption{\textbf{Movement scale of the forecasts} (descriptive diagnostic, declared before it was computed). Net
displacement: distance between the last observed point and the point 2\,s later, in video heights. A calibrated forecast
leaves the observer beyond all 16 samples in 5.9\% of the windows. Dilation: the samples' displacements multiplied by a
factor in $\{0.8,0.9,1,1.1,1.25,1.5\}$ (a probe, not a method). Last rows: mean window energy score of CondGMM minus
CondGaze (positive favours CondGaze); $^{\ast}$/$^{\circ}$: clip-bootstrap 95\% interval above/below zero. GazeCom:
the forecasts of \cref{tab:results}, regenerated exactly.}
\label{tab:diagnose}
\end{table}

\begin{table}[t]
\centering
\footnotesize
\setlength{\tabcolsep}{2.5pt}
\begin{tabular}{@{}lcc@{\hspace{0.6em}}ccc@{}}
\toprule
 & \multicolumn{2}{c}{energy score} & \multicolumn{3}{c}{polyp AUC, gaze in box at} \\
\cmidrule(lr){2-3}\cmidrule(l){4-6}
EndoGaze test & ES$\downarrow$ & $\Delta$ & 0.5\,s & 1\,s & 2\,s \\
\midrule
Stay at last point & 1.627 &  & 0.762 & 0.647$^{\ast}$ & 0.621$^{\ast}$ \\
\midrule
Prior, fine-tuned & 1.067 & +0.043 & \textbf{0.825} & 0.743 & 0.774 \\
Infinite Gaze, fine-tuned & 1.322 & +0.297$^{\ast}$ & 0.711$^{\ast}$ & 0.701$^{\ast}$ & 0.717 \\
Field alone & 1.234 & +0.210$^{\ast}$ & 0.688$^{\ast}$ & 0.720$^{\ast}$ & 0.782 \\
Tilted Markov, refitted & 1.040 & +0.016 & 0.817 & \textbf{0.755} & 0.765$^{\ast}$ \\
Composition & 1.033 & +0.008 & 0.816 & 0.746 & 0.766$^{\ast}$ \\
CondGMM, fine-tuned & 1.102 & +0.078$^{\ast}$ & 0.794 & 0.724$^{\ast}$ & 0.764 \\
\textbf{CondGaze, fine-tuned} & \textbf{1.025} &  & 0.808 & 0.750 & \textbf{0.801} \\
\midrule
\textit{Other readers (reference)} & \textit{0.952} & & \textit{0.679} & \textit{0.745} & \textit{0.773} \\
\bottomrule
\end{tabular}
\caption{\textbf{Colonoscopy reading} (EndoGaze test, 12 clips, three seeds). $\Delta$: method minus CondGaze;
$^{\ast}$/$^{\circ}$: CondGaze clearly better/worse under the rule of \cref{tab:deltas} (energy score) or with a
clip-bootstrap interval of the AUC difference above/below zero (2{,}000 draws). Polyp AUC: whether the reader's gaze is inside
the detector's box, enlarged by 0.05 video heights, 0.5, 1 or 2\,s after the last observation (windows/positives:
326/173, 348/204, 342/212), scored by the fraction of
samples inside (staying: the last point).}
\label{tab:endogaze}
\end{table}

\begin{table*}[t]
\centering
\footnotesize
\setlength{\tabcolsep}{3.5pt}
\begin{tabular}{@{}lcccc@{\hspace{1em}}ccc@{}}
\toprule
 & \multicolumn{4}{c}{Energy score of the CADe sessions' next 2\,s} & \multicolumn{3}{c}{Pull of gaze into the box} \\
\cmidrule(lr){2-5}\cmidrule(l){6-8}
Forecaster & plain maps & boxed maps & $\Delta$ & vs.\ CondGaze & 0.5\,s & 1\,s & 2\,s \\
\midrule
CondGaze (fine-tuned on both) & 1.211 & \textbf{0.950} & +0.261$^{\ast}$ &  & 0.164 & 0.167 & 0.170 \\
CondGaze (on plain video only) & 1.212 & 0.948 & +0.264$^{\ast}$ & $-$0.002 & 0.148 & 0.173 & 0.175 \\
Composition & 1.410 & 1.319 & +0.091$^{\ast}$ & +0.368$^{\ast}$ & 0.048 & 0.092 & 0.045 \\
Field alone & 1.405 & 1.225 & +0.180$^{\ast}$ & +0.275$^{\ast}$ & 0.124 & 0.147 & 0.122 \\
Content-free prior & 1.393 & 1.393 & +0.000 & +0.443$^{\ast}$ & 0.000 & 0.000 & 0.000 \\
\midrule
CondGaze-V (fine-tuned on both) & 1.407 & 1.067 & +0.340$^{\ast}$ &  & 0.120 & 0.140 & 0.182 \\
CondGaze-V (on plain video only) & 1.426 & 1.269 & +0.157$^{\ast}$ &  & 0.015 & 0.036 & 0.087 \\
\midrule
\textit{Measured} &  &  &  &  & 0.147 {\scriptsize[+0.04, +0.28]} & 0.192 {\scriptsize[+0.01, +0.40]} & 0.099 {\scriptsize[$-$0.03, +0.24]} \\
\textit{Measured, minus pre-onset} &  &  &  &  & 0.191 {\scriptsize[+0.10, +0.29]} & 0.232 {\scriptsize[+0.09, +0.39]} & 0.137 {\scriptsize[+0.01, +0.26]} \\
\bottomrule
\end{tabular}
\caption{\textbf{Counterfactual forecasts on EndoGaze} (test; declared before the CADe sessions' gaze was used). Windows
end their observed second at the onset of a detector's box (14 onsets in 8
clips; 70 windows of CADe readers, 78 of plain readers). Energy score
(three seeds) of the CADe readers' windows with maps of the plain or the boxed video, all from the field trained on both
arms; $\Delta$: plain minus boxed; vs.\ CondGaze: the forecaster minus CondGaze, both with boxed-video maps;
$^{\ast}$: clear under the rule of \cref{tab:deltas}. Pull: share of samples inside the detector's box, enlarged by
0.05 video heights, with boxed-video maps minus with plain-video maps, mean over the windows of both arms, at each horizon
after onset; measured: share of the CADe readers' gaze inside the box minus that of the plain readers (every reader with a
valid sample), with a clip-bootstrap 95\% interval; minus pre-onset: minus the same difference at the last observed
frame. CondGaze on plain video only: the model of \cref{tab:endogaze}, never trained on boxed video. CondGaze-V:
the control of \cref{sec:supp_mediation}, whose memory reads features of the video instead of the field (plain and
boxed maps: features of the plain and the boxed video).}
\label{tab:counterfactual}
\end{table*}

\begin{table}[t]
\centering
\footnotesize
\setlength{\tabcolsep}{3.5pt}
\begin{tabular}{@{}lccccc@{}}
\toprule
 & Readers & \multicolumn{2}{c}{ES, boxed sessions} & \multicolumn{2}{c}{Pull (test)} \\
\cmidrule(lr){3-4}\cmidrule(l){5-6}
Field of the boxed video & under it & val & test & 0.5\,s & 1\,s \\
\midrule
Plain field & 0 & 1.271 & 1.243 & -- & -- \\
Ratio, UNISAL & 0 & 1.565 & -- &  &  \\
Ratio, DIEM field & 0 & 1.165 & 1.108$^{\ast}$ & 0.05 & 0.09 \\
Box layer$^{\dagger}$ & 1 & 1.054 & 0.979$^{\ast}$ & 0.13 & 0.24 \\
Box layer$^{\dagger}$ & 3 & 1.042 & 0.964$^{\ast}$ & 0.15 & 0.25 \\
Box layer & 22 & 1.046 & 0.971$^{\ast}$ & 0.15 & 0.24 \\
Field retrained & 22 & 1.098 & 0.948$^{\ast}$ & 0.15 & 0.17 \\
\midrule
\textit{Measured} &  &  &  & 0.15 & 0.19 \\
\bottomrule
\end{tabular}
\caption{\textbf{Interventions with little or no gaze recorded under them} (EndoGaze, CADe readers' onset
windows; CondGaze fine-tuned on the plain video only). Ratio: the plain field times $G(V')/G(V)$ of a general attention
model $G$; box layer: the plain field with the gain $\gamma$ of \cref{sec:supp_zeroshot} on the box, fitted on the training
clips' sessions of that many readers ($^{\dagger}$mean of five random draws); field retrained: the EndoGaze field
trained on both versions. $^{\ast}$: clearly better than the plain field (every draw). Pull: share of samples in the box
reading that field minus reading the plain video's, over both versions' readers' windows, as in \cref{tab:counterfactual}.
The UNISAL ratio was dropped on validation.}
\label{tab:zeroshot}
\end{table}

\begin{table*}[t]
\centering
\footnotesize
\setlength{\tabcolsep}{4pt}
\begin{tabular}{@{}llccccccccc@{}}
\toprule
 & & & \multicolumn{4}{c}{Difference to (clips favouring CondGaze + $K$)} & \multicolumn{3}{c}{Windows with others} \\
\cmidrule(lr){4-7}\cmidrule(l){8-10}
 & $K$ & ES & field alone & composition & kernel & their gaze & +$K$ & alone & others \\
\midrule
DIEM & 1 & 1.135 & +0.043$^{\ast}$ (13/15) & +0.118$^{\ast}$ (13/15) & +0.178$^{\ast}$ (13/15) & +0.892$^{\ast}$ (15/15) & 1.137 & 1.178 & 1.069 \\
 & 2 & 1.113 & +0.065$^{\ast}$ (14/15) & +0.109$^{\ast}$ (13/15) & +0.179$^{\ast}$ (14/15) & +0.789$^{\ast}$ (15/15) & 1.117 & 1.178 & 1.069 \\
 & 5 & 1.082 & +0.095$^{\ast}$ (14/15) & +0.099$^{\ast}$ (12/15) & +0.190$^{\ast}$ (13/15) & +0.393$^{\ast}$ (15/15) & 1.091 & 1.178 & 1.069 \\
\midrule
DHF1K & 1 & 1.108 & +0.009 (51/91) & +0.010 (47/91) & +0.038$^{\ast}$ (51/91) & +0.742$^{\ast}$ (90/91) & 1.147 & 1.174 & 1.039 \\
 & 2 & 1.102 & +0.015 (52/91) & +0.001 (46/91) & +0.036$^{\ast}$ (54/91) & +0.752$^{\ast}$ (90/91) & 1.117 & 1.174 & 1.039 \\
 & 3 & 1.095 & +0.022 (54/91) & $-$0.005 (43/91) & +0.039$^{\ast}$ (54/91) & +0.807$^{\ast}$ (90/91) & 1.089 & 1.174 & 1.039 \\
\midrule
GazeCom & 1 & 1.949 & +0.023 (11/18) & +0.182$^{\ast}$ (18/18) & +0.122$^{\ast}$ (16/18) & +1.692$^{\ast}$ (18/18) & 1.971 & 1.996 & 1.968 \\
 & 2 & 1.934 & +0.038 (12/18) & +0.189$^{\ast}$ (18/18) & +0.136$^{\ast}$ (16/18) & +1.433$^{\ast}$ (18/18) & 1.957 & 1.996 & 1.968 \\
 & 5 & 1.894 & +0.079$^{\ast}$ (16/18) & +0.215$^{\ast}$ (18/18) & +0.178$^{\ast}$ (17/18) & +0.666$^{\ast}$ (18/18) & 1.915 & 1.996 & 1.968 \\
\midrule
LEDOV & 1 & 1.246 & +0.005 (107/210) & +0.091$^{\ast}$ (158/210) & +0.086$^{\ast}$ (161/210) & +1.056$^{\ast}$ (210/210) & 1.237 & 1.242 & 1.259 \\
 & 2 & 1.238 & +0.013 (115/210) & +0.086$^{\ast}$ (150/210) & +0.090$^{\ast}$ (162/210) & +0.986$^{\ast}$ (210/210) & 1.230 & 1.242 & 1.259 \\
 & 5 & 1.228 & +0.023 (120/210) & +0.086$^{\ast}$ (147/210) & +0.098$^{\ast}$ (162/210) & +0.577$^{\ast}$ (210/210) & 1.220 & 1.242 & 1.259 \\
\midrule
EndoGaze & 1 & 0.999 & +0.025$^{\ast}$ (8/12) & $-$0.014 (6/12) & +0.019 (9/12) & +0.776$^{\ast}$ (12/12) & 0.993 & 1.014 & 0.948 \\
 & 2 & 0.979 & +0.046$^{\ast}$ (9/12) & $-$0.005 (6/12) & +0.029 (9/12) & +0.789$^{\ast}$ (12/12) & 0.971 & 1.014 & 0.948 \\
 & 5 & 0.964 & +0.061$^{\ast}$ (9/12) & $-$0.017 (5/12) & +0.028 (8/12) & +0.493$^{\ast}$ (12/12) & 0.955 & 1.014 & 0.948 \\
\bottomrule
\end{tabular}
\caption{\textbf{CondGaze with fields updated by other viewers} (test, three seeds).
ES: CondGaze reading the field updated with $K$ other viewers ($K$: effective number). Differences: the other method's
score minus CondGaze + $K$'s, against CondGaze with the field alone, composition and the tilted kernel steered by the same
updated maps, and the $K$ viewers' own next 2\,s as samples; $^{\ast}$: clear under the rule of \cref{tab:deltas}.
Windows with others: on the windows with at least two other viewers, CondGaze + $K$, CondGaze with the field alone, and
up to 16 other viewers' next 2\,s as samples (the reference of \cref{sec:supp_more}). EndoGaze: the fine-tuned models
on the EndoGaze field.}
\label{tab:crowd_full}
\end{table*}

\begin{figure}[t]
\centering
\includegraphics[width=\linewidth]{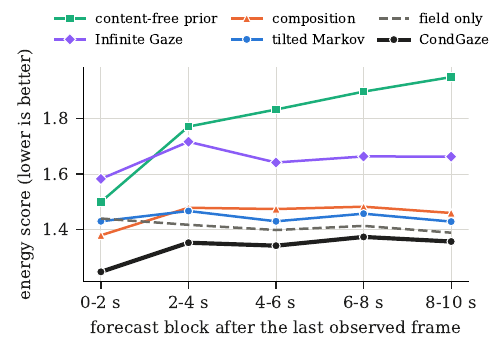}
\caption{\textbf{Longer horizons} (DIEM val, declared before it was computed). After one observed second, every sample
is continued from its own last second in 2-s blocks; energy score per block, mean of three seeds.}
\label{fig:horizon}
\end{figure}
\begin{table}[t]
\centering
\footnotesize
\setlength{\tabcolsep}{3pt}
\begin{tabular}{@{}lcccc@{}}
\toprule
Generated gaze, no gaze observed & 0--2\,s & 2--10\,s & 10--30\,s & 30\,s--end \\
\midrule
\multicolumn{5}{@{}l}{\textbf{DIEM test}} \\
CondGaze & 1.186 & 1.544 & \textbf{1.538} & \textbf{1.416} \\
\quad from the viewer's gaze & \textbf{1.183} & \textbf{1.537} & 1.540 & 1.418 \\
\quad from the frame centre & 1.192 & 1.539 & 1.540 & 1.418 \\
Field alone & 1.238$^{\ast}$ & 1.585 & 1.548 & 1.442 \\
Infinite Gaze & 1.508$^{\ast}$ & 1.761$^{\ast}$ & 1.752$^{\ast}$ & 1.615$^{\ast}$ \\
\textit{Other viewers} & \textit{0.999$^{\circ}$} & \textit{1.265$^{\circ}$} & \textit{1.185$^{\circ}$} & \textit{1.025$^{\circ}$} \\
\quad clips & 12 & 14 & 15 & 13 \\
\midrule
\multicolumn{5}{@{}l}{\textbf{DHF1K test}} \\
CondGaze & \textbf{1.281} & 1.382 & 1.297 & 1.315 \\
\quad from the viewer's gaze & 1.355$^{\ast}$ & \textbf{1.374} & \textbf{1.279} & \textbf{1.290} \\
\quad from the frame centre & 1.332$^{\ast}$ & 1.378 & 1.279 & 1.290 \\
Field alone & 1.312$^{\ast}$ & 1.420$^{\ast}$ & 1.330$^{\ast}$ & 1.372 \\
Infinite Gaze & 1.691$^{\ast}$ & 2.000$^{\ast}$ & 1.919$^{\ast}$ & 1.876$^{\ast}$ \\
\quad clips & 68 & 90 & 69 & 5 \\
\midrule
\multicolumn{5}{@{}l}{\textbf{GazeCom test}} \\
CondGaze & \textbf{1.752} & 2.274 & 2.262 & -- \\
\quad from the viewer's gaze & 1.804 & 2.284 & 2.255 & -- \\
\quad from the frame centre & 1.836$^{\ast}$ & 2.290 & \textbf{2.254} & -- \\
Field alone & 1.753 & \textbf{2.267} & 2.275 & -- \\
Infinite Gaze & 2.149$^{\ast}$ & 2.754$^{\ast}$ & 2.740$^{\ast}$ & -- \\
\textit{Other viewers} & \textit{1.473$^{\circ}$} & \textit{1.948$^{\circ}$} & \textit{1.968$^{\circ}$} & -- \\
\quad clips & 18 & 18 & 18 & -- \\
\midrule
\multicolumn{5}{@{}l}{\textbf{LEDOV test}} \\
CondGaze & \textbf{1.239} & \textbf{1.420} & 1.406 & 1.450 \\
\quad from the viewer's gaze & 1.284$^{\ast}$ & 1.423 & \textbf{1.396} & 1.441 \\
\quad from the frame centre & 1.293$^{\ast}$ & 1.425 & 1.397 & \textbf{1.441} \\
Field alone & 1.269$^{\ast}$ & 1.451$^{\ast}$ & 1.445$^{\ast}$ & 1.492 \\
Infinite Gaze & 1.586$^{\ast}$ & 1.903$^{\ast}$ & 2.034$^{\ast}$ & 2.239$^{\ast}$ \\
\textit{Other viewers} & \textit{1.045$^{\circ}$} & \textit{1.258$^{\circ}$} & \textit{1.263$^{\circ}$} & \textit{1.328$^{\circ}$} \\
\quad clips & 213 & 213 & 74 & 4 \\
\bottomrule
\end{tabular}
\caption{\textbf{Gaze for whole videos, none observed} (declared before it was computed). Each sample starts from its
own point drawn from the field at the first frame (CondGaze), the viewer's gaze at that frame or the frame centre; 2-s
forecasts are chained to the end of the clip, each reading only the last point of its own sample. Infinite Gaze runs
without history, the field alone draws every frame independently. Energy score per band of generated time, mean of three
seeds; bold: lowest among the models; $^{\ast}$/$^{\circ}$: CondGaze from the field clearly better/worse under the rule of \cref{tab:deltas}. Other
viewers: blocks with at least three of them (on DHF1K, two clips; not reported).}
\label{tab:wholevideo_full}
\end{table}

\begin{figure*}[t]
\centering
\includegraphics[width=\textwidth]{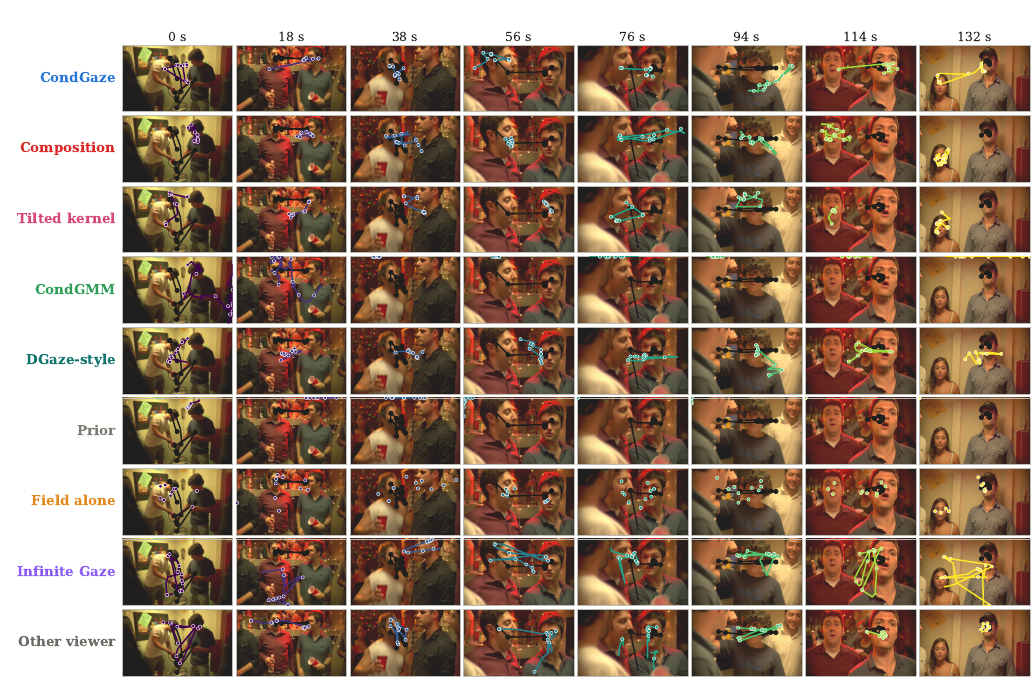}
\caption{\textbf{Gaze generated for whole videos, none observed}, drawn as in Fig.~3 of Infinite
Gaze~\cite{kang2026infinite}: DIEM test, the 134-s clip of \cref{fig:mediation_teaser}. Eight 2-s segments spread over the
clip (start above), each on the frame at its middle: the first sample of each method generated for the clip's first
viewer, coloured by time in the clip, and that viewer's gaze (black). CondGaze, the field alone (a new point at every
frame, shown as dots every sixth frame) and Infinite Gaze: seed 0, the samples scored in \cref{tab:wholevideo}. The 2-s
baselines of \cref{tab:results} are chained like CondGaze for this figure only, not scored: from a point drawn from the
field at the first frame, each 2-s round reads the last observed second of its own sample. Last row: the recorded gaze of
another viewer of the clip. The other test sets: \cref{fig:wholevideo_progression_dhf1k,fig:wholevideo_progression_gazecom,fig:wholevideo_progression_ledov}.}
\label{fig:wholevideo_progression}
\end{figure*}
\begin{figure*}[t]
\centering
\includegraphics[width=\textwidth]{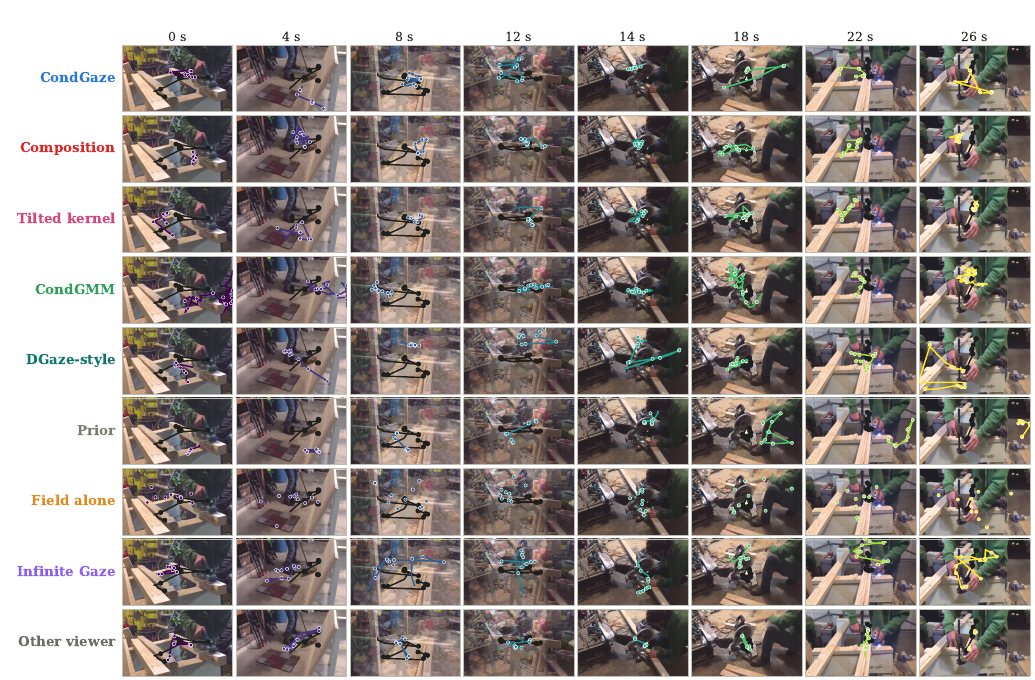}
\caption{\textbf{Gaze generated for whole videos, none observed}, as \cref{fig:wholevideo_progression}, on a DHF1K test clip
(28\,s), drawn with a fixed seed among the clips with at least 16\,s.}
\label{fig:wholevideo_progression_dhf1k}
\end{figure*}
\begin{figure*}[t]
\centering
\includegraphics[width=\textwidth]{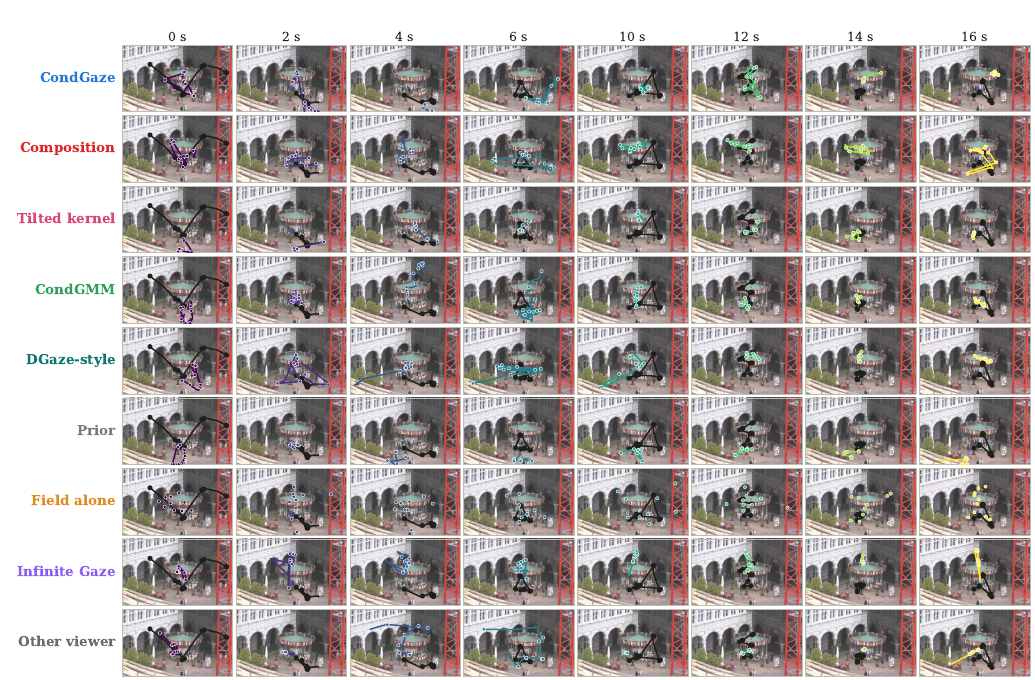}
\caption{\textbf{Gaze generated for whole videos, none observed}, as \cref{fig:wholevideo_progression}, on a GazeCom test clip
(18\,s), drawn with a fixed seed among the clips with at least 16\,s.}
\label{fig:wholevideo_progression_gazecom}
\end{figure*}
\begin{figure*}[t]
\centering
\includegraphics[width=\textwidth]{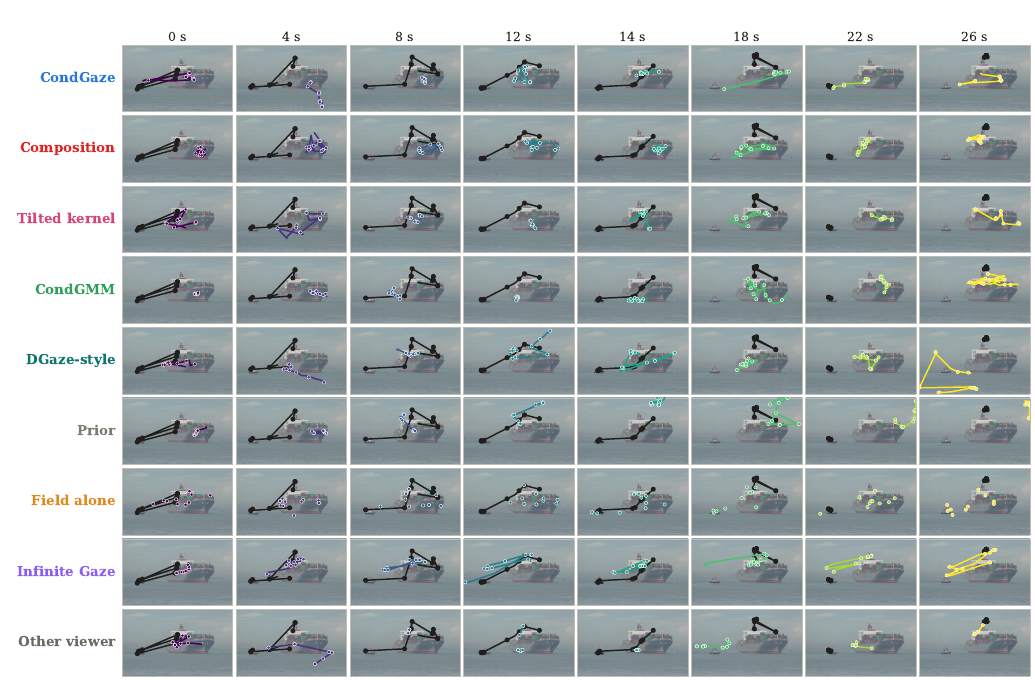}
\caption{\textbf{Gaze generated for whole videos, none observed}, as \cref{fig:wholevideo_progression}, on a LEDOV test clip
(28\,s), drawn with a fixed seed among the clips with at least 16\,s.}
\label{fig:wholevideo_progression_ledov}
\end{figure*}
\begin{table}[t]
\centering
\footnotesize
\setlength{\tabcolsep}{3pt}
\begin{tabular}{@{}lcccc@{}}
\toprule
Generated gaze, DIEM test & 0--2\,s & 2--10\,s & 10--30\,s & 30\,s--end \\
\midrule
CondGaze, last frame & \textbf{1.215} & \textbf{1.542} & 1.597 & 1.390 \\
CondGaze, last second & \textbf{1.215} & 1.550 & 1.613 & 1.403 \\
CondGaze, cold start & 1.353 & 1.545 & 1.605 & \textbf{1.385} \\
Field alone & 1.456 & 1.566 & \textbf{1.590} & 1.442 \\
Content-free prior, last second & 1.349 & 1.949 & 2.378 & 3.080 \\
Infinite Gaze & 1.462 & 1.920 & 1.745 & 1.625 \\
\midrule
Other observers & 0.978 & 1.280 & 1.145 & 1.073 \\
Clips & 10 & 12 & 13 & 11 \\
\bottomrule
\end{tabular}
\caption{\textbf{Gaze for whole videos} (declared before it was computed). From the observed second, 2-s forecasts are
chained to the end of each DIEM test clip (26 to 142\,s), each sample continuing its own trajectory and reading its own
last frame or last second; a cold start begins from the field with no history. Energy score per band of generated time,
mean of three seeds; bold: lowest among the models.}
\label{tab:wholeclip}
\end{table}
\begin{table}[t]
\centering
\footnotesize
\setlength{\tabcolsep}{3pt}
\begin{tabular}{@{}lcccccc@{}}
\toprule
 & \multicolumn{2}{c}{DTW $\downarrow$} & \multicolumn{2}{c}{Max.\ corr.\ $\uparrow$} & \multicolumn{2}{c}{Fr\'echet $\downarrow$} \\
\cmidrule(lr){2-3}\cmidrule(lr){4-5}\cmidrule(l){6-7}
 & mean & best & mean & best & mean & best \\
\midrule
Infinite Gaze & 13.76 & 12.07 & 0.174 & 0.256 & 3.95 & 3.22 \\
CondGaze, last second & 12.02 & 9.97 & 0.192 & 0.326 & 3.64 & 2.90 \\
CondGaze, last frame & \textbf{11.91} & \textbf{9.96} & \textbf{0.195} & \textbf{0.329} & \textbf{3.63} & \textbf{2.89} \\
\bottomrule
\end{tabular}
\caption{\textbf{On Infinite Gaze's own benchmark}: its 7 held-out DIEM videos that CondGaze was not trained on, the
authors' evaluation code, mean and best of the 10 scanpaths per video, averaged over the videos; DTW and discrete
Fr\'echet distance in $10^4$ and $10^2$ pixels. CondGaze: mean of three seeds; Infinite Gaze: the run of
\cref{sec:supp_ig}.}
\label{tab:wholeclip_ig}
\end{table}

\begin{figure}[t]
\centering
\includegraphics[width=\linewidth]{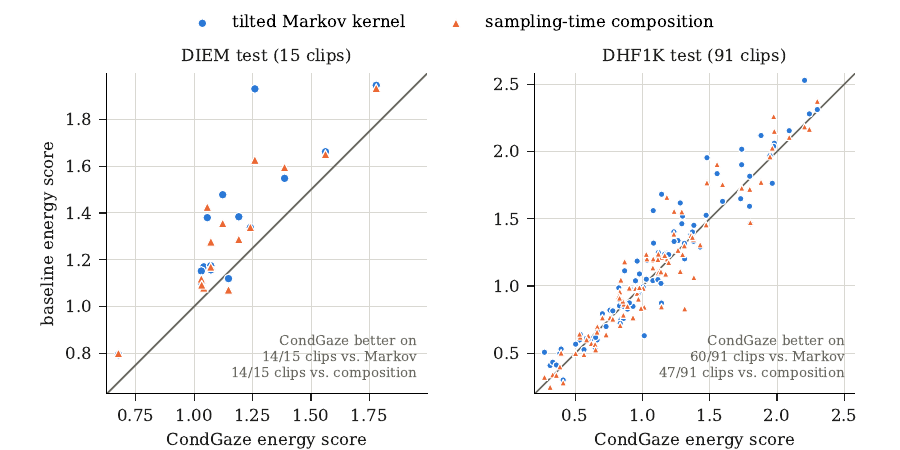}
\caption{\textbf{Per-clip energy scores} (mean of three seeds) of CondGaze against the two field-based baselines. Points
above the diagonal are clips where CondGaze is better.}
\label{fig:per_clip}
\end{figure}
\begin{table}[t]
\centering
\footnotesize
\setlength{\tabcolsep}{2.5pt}
\begin{tabular}{@{}lcc@{\hspace{0.6em}}cc@{\hspace{0.6em}}cc@{}}
\toprule
 & \multicolumn{2}{c}{map NLL} & \multicolumn{2}{c}{DIEM val} & \multicolumn{2}{c}{DHF1K val} \\
\cmidrule(lr){2-3}\cmidrule(lr){4-5}\cmidrule(l){6-7}
Field input & NLL & $\Delta$ & ES$\downarrow$ & $\Delta$ & ES$\downarrow$ & $\Delta$ \\
\midrule
all inputs & 5.261 & & 1.221 & & 1.151 & \\
\midrule
$-$ UNISAL & 5.292 & +0.031 & 1.227 & +0.005 & 1.169 & +0.018 \\
$-$ optical flow & 5.269 & +0.008 & 1.222 & +0.001 & 1.153 & +0.002 \\
$-$ DINOv2 & 5.646 & +0.385 & 1.274 & \textbf{+0.053} & 1.193 & \textbf{+0.042} \\
UNISAL only & 5.573 & +0.312 & 1.282 & \textbf{+0.061} & 1.190 & \textbf{+0.039} \\
\bottomrule
\end{tabular}
\caption{\textbf{What the where-field needs.} All inputs: the 388 channels of \cref{sec:field}; $-$DINOv2 keeps
flow and UNISAL. Map NLL: population negative log-likelihood of the maps at the validation viewers' gaze (DIEM val). ES: CondGaze retrained with the reported recipe on each variant's maps and evaluated with
them. $\Delta$: variant minus all inputs; bold: CondGaze with all inputs is clearly better under the rule of
\cref{tab:deltas}.}
\label{tab:field}
\end{table}

\begin{table}[t]
\centering
\footnotesize
\setlength{\tabcolsep}{3pt}
\begin{tabular}{@{}lcc@{\hspace{0.8em}}cc@{}}
\toprule
 & \multicolumn{2}{c}{DIEM test} & \multicolumn{2}{c}{DHF1K test} \\
\cmidrule(lr){2-3}\cmidrule(l){4-5}
Without observed gaze & ES$\downarrow$ & $\Delta$ & ES$\downarrow$ & $\Delta$ \\
\midrule
Map point, held & 1.573 & \textbf{+0.184} & 1.418 & \textbf{+0.060} \\
Content-free prior & 1.561 & \textbf{+0.172} & 1.456 & \textbf{+0.099} \\
Infinite Gaze (cold) & 1.594 & \textbf{+0.205} & 1.841 & \textbf{+0.483} \\
Field alone & 1.436 & \textbf{+0.047} & 1.392 & \textbf{+0.034} \\
Tilted Markov kernel & 1.447 & \textbf{+0.058} & 1.351 & $-$0.007 \\
Sampling-time composition & 1.446 & \textbf{+0.058} & 1.351 & $-$0.007 \\
\textbf{CondGaze} & 1.389 &  & 1.358 &  \\
\bottomrule
\end{tabular}
\caption{\textbf{Forecasting without any observed gaze} (declared before it was scored). Every sample starts at its own
point drawn from the where-field (field alone: every frame drawn independently from the field; map point, held: the start
point kept for 2\,s); the score compares the samples with the observer's actual 2\,s. $\Delta$: method
minus CondGaze, bold where CondGaze is clearly better under the rule of \cref{tab:deltas}. With one observed second,
CondGaze scores 1.178 and 1.117
(\cref{tab:main}).}
\label{tab:h0}
\end{table}

\begin{table*}[t]
\centering
\small
\begin{tabular}{@{}lcccc@{\hspace{1.2em}}cccc@{}}
\toprule
 & \multicolumn{4}{c}{DIEM test} & \multicolumn{4}{c}{DHF1K test} \\
\cmidrule(lr){2-5}\cmidrule(l){6-9}
 & \multicolumn{2}{c}{DTW} & \multicolumn{2}{c}{Fr\'echet} & \multicolumn{2}{c}{DTW} & \multicolumn{2}{c}{Fr\'echet} \\
\cmidrule(lr){2-3}\cmidrule(lr){4-5}\cmidrule(lr){6-7}\cmidrule(l){8-9}
Method & mean & best & mean & best & mean & best & mean & best \\
\midrule
Stay at last point & 13.69 & 13.69$^{+}$ & 0.441 & 0.441$^{+}$ & 11.93$^{-}$ & 11.93$^{+}$ & 0.398 & 0.398$^{+}$ \\
\midrule
Content-free prior & 17.11$^{+}$ & 8.40$^{+}$ & 0.489$^{+}$ & 0.245$^{+}$ & 15.35$^{+}$ & 7.47$^{+}$ & 0.447$^{+}$ & 0.221$^{+}$ \\
Infinite Gaze~\cite{kang2026infinite}$^\dagger$ & 13.83 & 8.71$^{+}$ & 0.439$^{+}$ & 0.262$^{+}$ & 16.71$^{+}$ & 11.12$^{+}$ & 0.483$^{+}$ & 0.305$^{+}$ \\
Tilted Markov kernel & 14.48$^{+}$ & 7.67$^{+}$ & 0.425 & 0.232$^{+}$ & 13.13$^{+}$ & 6.98$^{+}$ & 0.394 & 0.215$^{+}$ \\
Sampling-time composition & 13.50 & 7.82$^{+}$ & 0.421 & 0.237$^{+}$ & \textbf{11.63}$^{-}$ & 6.82$^{+}$ & \textbf{0.373}$^{-}$ & 0.207$^{+}$ \\
\textbf{CondGaze (ours)} & \textbf{13.05} & \textbf{6.57} & \textbf{0.412} & \textbf{0.209} & 12.67 & \textbf{6.42} & 0.393 & \textbf{0.197} \\
\midrule
\textit{Other observers (reference)}$^\ddagger$ & 12.50 & 7.85 & 0.401 & 0.253 & 12.89 & 10.26 & 0.429 & 0.322 \\
\textit{CondGaze, same windows} & 12.79 & 6.70 & 0.405 & 0.212 & 13.17 & 6.55 & 0.400 & 0.201 \\
\bottomrule
\end{tabular}
\caption{\textbf{Trajectory distances on the test partitions} (secondary analysis, declared before it was computed). Between each of the 16 samples and the observer's next 2\,s: dynamic time warping (DTW, the sum of matched point distances along the best monotone alignment) and the discrete Fr\'echet distance (the largest matched distance), in video heights, summarized by their mean or their minimum (best) over the samples and averaged as in \cref{tab:main}; lower is better. $^{+}$/$^{-}$: CondGaze is clearly better/worse than that method under the rule of \cref{tab:deltas}; no mark: no clear difference (all comparisons in \cref{tab:seq_comparisons}). The forecasts are those of \cref{tab:main}, regenerated with the same seeds. $^\dagger$Infinite Gaze receives 3\,s of history. $^\ddagger$As in \cref{tab:main}, on the windows with at least two other observers, next to CondGaze on the same windows; their best-of distances are not comparable, since there are fewer other observers than samples.}
\label{tab:seq}
\end{table*}

\begin{table*}[t]
\centering
\small
\begin{tabular}{@{}lcccc@{\hspace{1.2em}}cccc@{}}
\toprule
 & \multicolumn{4}{c}{DIEM val} & \multicolumn{4}{c}{DHF1K val} \\
\cmidrule(lr){2-5}\cmidrule(l){6-9}
 & \multicolumn{2}{c}{DTW} & \multicolumn{2}{c}{Fr\'echet} & \multicolumn{2}{c}{DTW} & \multicolumn{2}{c}{Fr\'echet} \\
\cmidrule(lr){2-3}\cmidrule(lr){4-5}\cmidrule(lr){6-7}\cmidrule(l){8-9}
Method & mean & best & mean & best & mean & best & mean & best \\
\midrule
Stay at last point & 14.70$^{+}$ & 14.70$^{+}$ & 0.467$^{+}$ & 0.467$^{+}$ & 12.72 & 12.72$^{+}$ & 0.428 & 0.428$^{+}$ \\
\midrule
Content-free prior & 17.74$^{+}$ & 9.02$^{+}$ & 0.502$^{+}$ & 0.256$^{+}$ & 16.16$^{+}$ & 8.13$^{+}$ & 0.472$^{+}$ & 0.245$^{+}$ \\
Infinite Gaze~\cite{kang2026infinite}$^\dagger$ & 14.35$^{+}$ & 9.18$^{+}$ & 0.459$^{+}$ & 0.267$^{+}$ & 15.78$^{+}$ & 10.42$^{+}$ & 0.470$^{+}$ & 0.284$^{+}$ \\
Tilted Markov kernel & 14.30$^{+}$ & 7.98$^{+}$ & 0.421$^{+}$ & 0.237$^{+}$ & 13.40$^{+}$ & 7.13$^{+}$ & 0.400 & 0.220$^{+}$ \\
Sampling-time composition & 13.46 & 8.01$^{+}$ & 0.420 & 0.237$^{+}$ & \textbf{12.23}$^{-}$ & 7.34$^{+}$ & \textbf{0.389}$^{-}$ & 0.224$^{+}$ \\
\textbf{CondGaze (ours)} & \textbf{13.07} & \textbf{6.92} & \textbf{0.411} & \textbf{0.212} & 12.96 & \textbf{6.79} & 0.403 & \textbf{0.210} \\
\midrule
\textit{Other observers (reference)}$^\ddagger$ & 12.56 & 7.92 & 0.406 & 0.254 & 12.53 & 9.55 & 0.383 & 0.308 \\
\textit{CondGaze, same windows} & 12.73 & 6.73 & 0.402 & 0.207 & 12.48 & 6.29 & 0.378 & 0.193 \\
\bottomrule
\end{tabular}
\caption{\textbf{Trajectory distances on the validation partitions}, as in \cref{tab:seq}.}
\label{tab:seq_val}
\end{table*}

\begin{table*}[t]
\centering
\small
\setlength{\tabcolsep}{3pt}
\begin{tabular}{@{}lcccccc@{}}
\toprule
$W_1$ to human values & CondGaze & compos. & prior & Markov & Inf.\ Gaze & CondGMM \\
\midrule
frame-to-frame step & 0.000853 & 0.00731 & \textbf{0.000765} & 0.00428 & 0.00735 & 0.0375 \\
dwell between jumps (frames) & 0.386 & 1.95 & \textbf{0.321} & 1.41 & 1.09 & 8.27 \\
jump amplitude & \textbf{0.00630} & 0.0590 & 0.00818 & 0.0695 & 0.0247 & 0.134 \\
net 2-s displacement & \textbf{0.00656} & 0.0307 & 0.0179 & 0.0326 & 0.0514 & 0.153 \\
\bottomrule
\end{tabular}
\caption{\textbf{Eye-movement statistics} of the forecasts on the DIEM test windows (three seeds): Wasserstein-1
distance between pooled sampled and human values; a jump is a frame-to-frame step above 0.05 video heights; lengths in
video heights.}
\label{tab:motion}
\end{table*}

\begin{table*}[t]
\centering
\footnotesize
\setlength{\tabcolsep}{3pt}
\begin{tabular}{@{}lccc@{\hspace{0.7em}}ccc@{\hspace{0.7em}}ccc@{}}
\toprule
 & \multicolumn{3}{c}{DIEM test} & \multicolumn{3}{c}{DHF1K test} & \multicolumn{3}{c}{GazeCom test} \\
\cmidrule(lr){2-4}\cmidrule(lr){5-7}\cmidrule(lr){8-10}
Method & $>$all & $<$all & TV & $>$all & $<$all & TV & $>$all & $<$all & TV \\
\midrule
Content-free prior & 6.4 & 4.8 & 0.048 & 6.9 & 7.0 & 0.052 & 21.5 & 4.4 & 0.217 \\
Infinite Gaze & 9.1 & 21.4 & 0.230 & 10.1 & 34.6 & 0.367 & 23.7 & 22.2 & 0.355 \\
Tilted Markov kernel & 8.2 & 8.9 & 0.091 & 7.7 & 12.9 & 0.129 & 24.4 & 8.7 & 0.271 \\
Composition & 8.4 & 6.2 & 0.058 & 8.9 & 7.4 & 0.076 & 24.7 & 6.5 & 0.247 \\
CondGMM & 0.7 & 9.0 & 0.207 & 1.2 & 14.7 & 0.179 & 5.5 & 6.6 & 0.070 \\
\textbf{CondGaze} & 6.5 & 5.7 & 0.024 & 8.3 & 6.8 & 0.064 & 22.4 & 5.1 & 0.225 \\
\bottomrule
\end{tabular}
\caption{\textbf{Calibration of the movement scale} (declared before it was computed). For every window, the rank of the
observer's net 2-s displacement among the 16 samples' (three seeds pooled): $>$all and $<$all, the share of windows (\%) in
which the observer moves farther or less far than every sample (5.9\% each for a calibrated forecast); TV, the total variation
distance of the 17-bin rank histogram from uniform (0 when calibrated). The forecasts are those of \cref{tab:results},
regenerated exactly.}
\label{tab:calibration}
\end{table*}

\begin{table}[t]
\centering
\footnotesize
\setlength{\tabcolsep}{3.5pt}
\begin{tabular}{@{}llcccccc@{}}
\toprule
 & $\eta$ & ES$\downarrow$ & $\Delta$ & above & below & TV & $\bar c$ \\
\midrule
DIEM & 0 & 1.178 &  & 6.5 & 5.7 & 0.032 & 1.00 \\
 & 0.01 & 1.181 & +0.003 & 5.8 & 6.2 & 0.029 & 1.02 \\
 & 0.05 & 1.188 & +0.010 & 6.2 & 6.3 & 0.035 & 1.03 \\
 & 0.1 & 1.197 & +0.019 & 6.7 & 6.7 & 0.053 & 1.05 \\
\midrule
DHF1K & 0 & 1.117 &  & 8.3 & 6.8 & 0.093 & 1.00 \\
 & 0.01 & 1.117 & +0.001 & 7.8 & 6.9 & 0.091 & 1.02 \\
 & 0.05 & 1.120 & +0.003 & 7.6 & 7.3 & 0.093 & 1.04 \\
 & 0.1 & 1.125 & +0.008 & 7.6 & 7.5 & 0.096 & 1.05 \\
\midrule
GazeCom & 0 & 1.972 &  & 22.4 & 5.1 & 0.225 & 1.00 \\
 & 0.01 & 1.961 & $-$0.011 & 8.7 & 8.0 & 0.084 & 1.32 \\
 & 0.05 & 1.986 & +0.014 & 8.5 & 8.3 & 0.080 & 1.38 \\
 & 0.1 & 2.041 & +0.069$^{-}$ & 9.5 & 8.7 & 0.086 & 1.43 \\
\midrule
LEDOV & 0 & 1.251 &  & 10.6 & 8.9 & 0.112 & 1.00 \\
 & 0.01 & 1.252 & +0.001 & 9.4 & 9.3 & 0.090 & 1.04 \\
 & 0.05 & 1.266 & +0.015 & 9.6 & 9.6 & 0.086 & 1.07 \\
 & 0.1 & 1.282 & +0.030$^{-}$ & 9.8 & 9.9 & 0.088 & 1.10 \\
\bottomrule
\end{tabular}
\caption{\textbf{Online calibration of the spread} (test, three seeds).
$\eta=0$ is CondGaze. $\Delta$: ES minus CondGaze's ($^{+}$/$^{-}$: clearly better/worse). Above/below: \% of
windows where the viewer's net 2-s displacement exceeds / falls short of all 16 samples' (5.9 each if calibrated); TV:
distance of the rank histogram from uniform; $\bar c$: mean scale.}
\label{tab:online_cal}
\end{table}

\begin{table*}[t]
\centering
\footnotesize
\setlength{\tabcolsep}{4pt}
\begin{tabular}{@{}lcccc@{}}
\toprule
CondGaze vs. & DIEM test & DHF1K test & DIEM val & DHF1K val \\
\midrule
\multicolumn{5}{@{}l}{\textit{DTW, mean of 16}} \\
\quad Infinite Gaze & +0.78 [$-$0.44, +1.94] & +4.05 [+2.98, +5.21]$^{+}$ & +1.28 [+0.68, +1.83]$^{+}$ & +2.83 [+1.90, +3.79]$^{+}$ \\
\quad Tilted Markov kernel & +1.43 [+0.57, +2.34]$^{+}$ & +0.46 [+0.09, +0.81]$^{+}$ & +1.23 [+0.93, +1.60]$^{+}$ & +0.44 [+0.11, +0.76]$^{+}$ \\
\quad Sampling-time composition & +0.45 [$-$0.51, +1.27] & $-$1.04 [$-$1.41, $-$0.69]$^{-}$ & +0.40 [$-$0.01, +0.87] & $-$0.73 [$-$1.14, $-$0.33]$^{-}$ \\
\quad Content-free prior & +4.06 [+3.18, +4.90]$^{+}$ & +2.68 [+2.21, +3.13]$^{+}$ & +4.67 [+4.02, +5.40]$^{+}$ & +3.21 [+2.59, +3.87]$^{+}$ \\
\quad Stay at last point & +0.64 [$-$0.66, +1.92] & $-$0.74 [$-$1.42, $-$0.07]$^{-}$ & +1.63 [+0.91, +2.44]$^{+}$ & $-$0.23 [$-$1.19, +0.80] \\
\multicolumn{5}{@{}l}{\textit{DTW, best of 16}} \\
\quad Infinite Gaze & +2.14 [+1.46, +2.88]$^{+}$ & +4.71 [+3.90, +5.60]$^{+}$ & +2.25 [+1.93, +2.57]$^{+}$ & +3.62 [+2.82, +4.47]$^{+}$ \\
\quad Tilted Markov kernel & +1.10 [+0.79, +1.45]$^{+}$ & +0.56 [+0.30, +0.82]$^{+}$ & +1.06 [+0.71, +1.46]$^{+}$ & +0.34 [+0.04, +0.64]$^{+}$ \\
\quad Sampling-time composition & +1.25 [+0.99, +1.53]$^{+}$ & +0.40 [+0.17, +0.63]$^{+}$ & +1.09 [+0.77, +1.45]$^{+}$ & +0.55 [+0.26, +0.87]$^{+}$ \\
\quad Content-free prior & +1.83 [+1.38, +2.25]$^{+}$ & +1.05 [+0.82, +1.29]$^{+}$ & +2.10 [+1.68, +2.55]$^{+}$ & +1.34 [+0.92, +1.82]$^{+}$ \\
\quad Stay at last point & +7.11 [+5.90, +8.28]$^{+}$ & +5.51 [+4.80, +6.26]$^{+}$ & +7.78 [+6.72, +9.04]$^{+}$ & +5.93 [+4.74, +7.26]$^{+}$ \\
\multicolumn{5}{@{}l}{\textit{Fr\'echet, mean of 16}} \\
\quad Infinite Gaze & +0.027 [+0.003, +0.050]$^{+}$ & +0.090 [+0.068, +0.113]$^{+}$ & +0.048 [+0.036, +0.059]$^{+}$ & +0.067 [+0.044, +0.089]$^{+}$ \\
\quad Tilted Markov kernel & +0.013 [$-$0.006, +0.030] & +0.001 [$-$0.009, +0.010] & +0.010 [+0.004, +0.017]$^{+}$ & $-$0.003 [$-$0.014, +0.007] \\
\quad Sampling-time composition & +0.009 [$-$0.014, +0.026] & $-$0.020 [$-$0.030, $-$0.010]$^{-}$ & +0.009 [$-$0.000, +0.019] & $-$0.014 [$-$0.026, $-$0.003]$^{-}$ \\
\quad Content-free prior & +0.078 [+0.059, +0.095]$^{+}$ & +0.054 [+0.041, +0.066]$^{+}$ & +0.090 [+0.075, +0.105]$^{+}$ & +0.069 [+0.053, +0.087]$^{+}$ \\
\quad Stay at last point & +0.029 [$-$0.005, +0.060] & +0.005 [$-$0.015, +0.025] & +0.055 [+0.038, +0.074]$^{+}$ & +0.025 [$-$0.000, +0.050] \\
\multicolumn{5}{@{}l}{\textit{Fr\'echet, best of 16}} \\
\quad Infinite Gaze & +0.053 [+0.036, +0.070]$^{+}$ & +0.108 [+0.088, +0.131]$^{+}$ & +0.055 [+0.047, +0.063]$^{+}$ & +0.075 [+0.056, +0.095]$^{+}$ \\
\quad Tilted Markov kernel & +0.023 [+0.017, +0.030]$^{+}$ & +0.018 [+0.011, +0.025]$^{+}$ & +0.025 [+0.016, +0.036]$^{+}$ & +0.010 [+0.003, +0.018]$^{+}$ \\
\quad Sampling-time composition & +0.028 [+0.021, +0.035]$^{+}$ & +0.010 [+0.005, +0.016]$^{+}$ & +0.024 [+0.016, +0.034]$^{+}$ & +0.014 [+0.006, +0.023]$^{+}$ \\
\quad Content-free prior & +0.036 [+0.027, +0.044]$^{+}$ & +0.024 [+0.018, +0.031]$^{+}$ & +0.043 [+0.035, +0.053]$^{+}$ & +0.035 [+0.023, +0.048]$^{+}$ \\
\quad Stay at last point & +0.232 [+0.193, +0.268]$^{+}$ & +0.202 [+0.178, +0.226]$^{+}$ & +0.254 [+0.221, +0.294]$^{+}$ & +0.218 [+0.187, +0.252]$^{+}$ \\
\bottomrule
\end{tabular}
\caption{\textbf{All comparisons of the trajectory-distance analysis.} $\Delta$ is the method's distance minus
CondGaze's (positive favours CondGaze), with a clip-bootstrap 95\% interval (20{,}000 draws), under the rule of
\cref{tab:deltas}: $^{+}$ CondGaze clearly better, $^{-}$ clearly worse, no mark: no clear difference. DTW in video
heights summed along the alignment, Fr\'echet in video heights.}
\label{tab:seq_comparisons}
\end{table*}

\begin{figure*}[t]
\centering
\includegraphics[width=\textwidth]{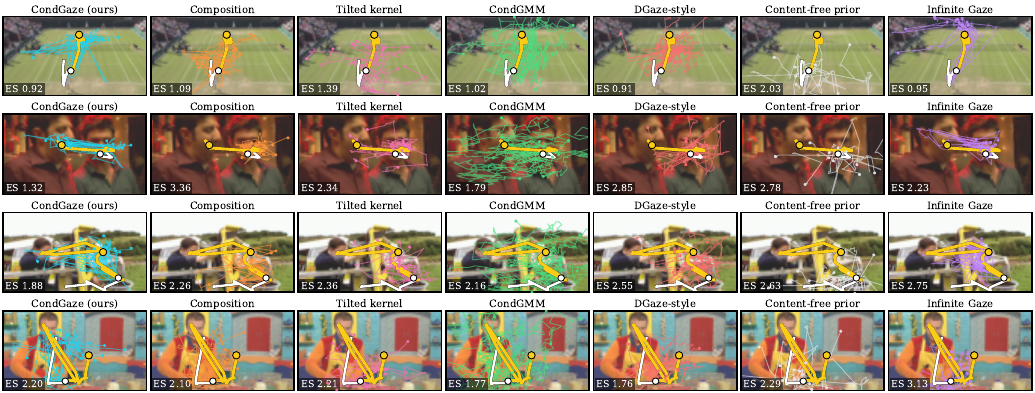}
\caption{\textbf{Qualitative examples} (DIEM test windows in which the viewer moves more than 0.2 video heights). Row 4: a
failure case from the worst decile of CondGaze's energy scores. Columns: the forecasters of \cref{tab:results} other than staying at the last point.
White: the observed second, ending at the anchor; yellow: the actual next 2\,s; thin lines: 16 samples of each method
(seed 0), with dots at their ends (DGaze-style: its mean plus validation residuals); ES: energy score of these samples.}
\label{fig:qualitative}
\end{figure*}

\section{Protocol details}
\label{sec:supp_protocol}

The validation partitions served to select CondGaze and to tune the field-based baselines, with one criterion and the
same windows (\cref{sec:supp_selection}). The models, windows, metric and comparisons were then frozen before the DIEM
and DHF1K test partitions were scored. One rule was amended
before any DHF1K score was computed: the gap-tolerant window rule of \cref{sec:data}, after the strict rule left half of
the DHF1K validation clips without any window. For the external baseline we use the authors' corrected release, and for
DHF1K videos the conditioning features of the shape the model was trained on (\cref{sec:supp_ig}).

The recipe of CondGaze and its guidance scale were selected in a round in
which the candidates also received a dataset label (\cref{sec:supp_selection}). The reported models take none: CondGaze
is that recipe trained without the label from a prior trained without it, and the prior, composition and CondGMM are the
label-free ones; their checkpoints and composition's configuration were selected on the validation partitions with the
same criterion before their test scores (\cref{tab:selection,tab:baseline_tuning}). The secondary analyses of
\cref{sec:analysis}, the forecasts from the last observed frame (\cref{sec:supp_history}) and the generation of gaze for
whole videos (\cref{sec:supp_wholeclip}) were declared before they were computed and change no decision.

\section{Selection on the validation partitions}
\label{sec:supp_selection}

The reported CondGaze was selected among eight declared candidates, which differ in whether the trajectory-aligned lookups
are used, whether the DIEM training maps are in-sample or cross-fitted, and whether the DHF1K training windows are
conditioned on maps. Each candidate was trained for 40k steps from the content-free prior on all training clips, and its
exponential moving average was scored at four checkpoints on the validation windows with three sampling seeds. The
declared criterion is the mean of the DIEM and DHF1K validation scores, each relative to an earlier model, weighted 2:1
in favour of DIEM, the primary dataset. \Cref{tab:selection} gives every candidate; in this round they also received a
dataset label. The guidance scale was then chosen among $w\in\{1,1.5,2\}$ at the selected checkpoint; $w=1$ scored best.
The reported CondGaze is the selected recipe trained without any label, from a prior trained without one, at the
checkpoint with the lowest criterion, 30k steps (0.9715; bottom of \cref{tab:selection}). The field-based baselines were
tuned on the same windows with the same criterion and the same label-free prior (\cref{tab:baseline_tuning}), and the
prior is trained on the same training clips as CondGaze, so that every method uses the same data and a comparable tuning
budget.

\section{Infinite Gaze: release and conditioning}
\label{sec:supp_ig}

We use the release of Infinite Gaze that its authors corrected after first publishing it: the checkpoint with 90 frames
of history and 45 predicted frames, its inference configuration (50 DDIM steps, $\eta=0.9$, classifier-free guidance scale
4) and its sampler. A 60-frame forecast is two predictions of 45 frames, the first appended to the history, clipped to
the frame, before the second; we score the first 60 frames. The noise of each sample is seeded as in the authors' code,
and we also seed the global random generator that its DDIM steps draw from, so that the samples are reproducible.

The model is conditioned on UNISAL latents of the predicted frames. The latents of the authors' published example clip,
which is one of our DIEM validation clips, are reproduced to within $0.011$ by UNISAL with its DHF1K source domain, the
default of the released code, and differ by up to $0.87$ with its DIEM source domain; we therefore use the DHF1K source
for DIEM videos. For the $640{\times}360$ DHF1K videos, the DHF1K source produces latents of $3{\times}6$ cells per patch
instead of the $4{\times}6$ on which the model was trained, and the released loader interpolates their flattened features
to the expected size, which scrambles their spatial layout. The DIEM source produces the trained shape, and we use it for
DHF1K videos. We made this choice after observing both on the validation partition (energy score 1.599 with the trained
shape and 2.728 with the interpolated features); it is the one more favourable to the baseline. An earlier, uncorrected
release scored 1.465 on DIEM test and 1.661 on DHF1K test, against 1.416 and 1.719 here.

Infinite Gaze was trained on DIEM clips that include 11 of our 15 test clips; on the other four, CondGaze scores 1.186
and Infinite Gaze 1.554.

\paragraph{Its own benchmark.} To check that we run the release as intended, we also ran it on its authors' DIEM
benchmark: the generation script of the release (27-s rollouts in 3-s chunks after 3\,s of a participant's gaze, 10 per
video, its seeds) on its 16 held-out DIEM videos, of which 15 have the released conditioning features, scored with its
evaluation code. Since the participants whose gaze starts each rollout are not released, we took the first ten of each
video. Averaged over the videos, the discrete Fr\'echet distance is $3.99\times10^2$ (mean over the 10 rollouts) and
$3.25\times10^2$ (best), against the published 4.14 and 3.35; DTW is $14.6\times10^4$ and $12.5\times10^4$ against 12.33
and 11.44, and the maximum temporal correlation 0.192 and 0.278 against 0.235 and 0.314. The release thus performs on its
own benchmark as published, within the variation of the rollout participants, and below our content-free prior on the
forecasting task.

\section{History length}
\label{sec:supp_history}

\Cref{tab:history} gives the validation scores of CondGaze and of the content-free prior when only the last frame or the
last 15 frames of the observed second are given (declared before it was computed). Both models were trained with
histories of 1 to 30 frames, so neither is evaluated outside its training conditions. Masking the observed second down to
its last frame raises CondGaze's score from 1.221 to 1.240 on DIEM and from 1.151 to 1.153 on DHF1K, changes below the
2\% margin, whereas the content-free prior degrades clearly, from 1.474 to 1.659 on DIEM. With the field, the current
position carries most of what the history provides; without it, the prior has to infer the direction of gaze from the
past.

On the test sets (\cref{tab:onepoint}), keeping only the last observed frame raises CondGaze's score by 0.7 to 3.2\%,
clearly on DIEM and DHF1K, and the content-free prior's by 7.2 to 12.1\%; CondGMM and the DGaze-style regression, which
read the same field, change by 0.5 to 2.2\%. With its last frame only, CondGaze remains clearly better than the baselines
given their own history in 17 of 24 comparisons, and in 21 of 24 when the baselines that accept a shorter history are
also given only the last frame. Infinite Gaze, which needs its 3\,s, is clearly worse on all four test sets in both
settings. The main task keeps the observed second for every model, the input the baselines were designed for.

\section{Additional results}
\label{sec:supp_more}

\Cref{fig:per_clip} shows the per-clip scores behind \cref{tab:deltas} and \cref{tab:field} the where-field ablation.
Where at least two other observers are available, they score 1.069, 1.039 and 1.968 on DIEM, DHF1K and GazeCom test,
against 1.178, 1.174 and 1.996 for CondGaze; on LEDOV, CondGaze scores below this reference (1.242 against 1.259).
Measured from the content-free prior, CondGaze covers 69\% of the distance to the other-observer reference on DIEM test,
against 26\% for composition and 16\% for the kernel; on DHF1K (66 windows) it covers 54\% and composition 63\%.

\paragraph{Without observed gaze.} With each sample's starting point drawn from the field and no history
(\cref{tab:h0}), CondGaze scores 1.389 on DIEM test, clearly better than every baseline, and on DHF1K it is level with
composition and the kernel. One observed second lowers its score by 15\% (DIEM) and 18\% (DHF1K), yet keeping only the
last observed frame of it costs at most 3.2\%, against 7 to 12\% for the prior (\cref{sec:supp_history}): with the field,
the current position carries most of the history.

\paragraph{Steering with hindsight.} Choosing, for each validation clip, the steering configuration (the 12 compositions
and 4 kernels of \cref{tab:baseline_tuning}) with the lowest score on two sampling seeds and scoring it on the third,
steering reaches 1.315 on DIEM val, still clearly worse than CondGaze (1.221, 14 of 15 clips), but 1.068 on DHF1K val,
clearly better than CondGaze (1.151): where the maps carry little timing information (\cref{sec:supp_transfer}), a
per-clip choice made with hindsight pays more than reading the field (declared before it was computed).

\paragraph{Longer horizons.} Continuing every sample from its own last second in 2-s blocks up to 10\,s on the DIEM
validation windows, CondGaze keeps the lowest score in every block (\cref{fig:horizon}); its lead is largest in the first
block and smaller afterwards, as the observed gaze loses its value.

\paragraph{Backbone size.} In an earlier version of the field, a head on the current frame's DINOv2 features alone,
trained on the DIEM training clips and compared on its validation clips (three seeds), the input resolution mattered and
the backbone size did not: ViT-S at 448\,px improved the log-likelihood of the gaze by 0.24 nats per point over ViT-S at
224\,px, and ViT-L at 448\,px added 0.011 [$-$0.016, +0.037] over ViT-S at 448\,px. We therefore use ViT-S, whose 384
channels are also cheaper to compute and to read, e.g.\ for live forecasting.

\section{Gaze for whole videos}
\label{sec:supp_wholeclip}

Chaining 2-s forecasts generates gaze for a video of any length, without retraining: CondGaze was trained with 1 to 30
history frames (\cref{sec:supp_history}), so a single point starts a round.

\paragraph{With no gaze observed.} On every clip of the four test sets we took up to ten observers whose gaze is valid
at the first frame and generated gaze from frame 1 to the end of the clip in 2-s rounds of 16 samples
(\cref{tab:wholevideo_full}; declared before any score). Each sample starts at its own point drawn from the field at the
first frame, a cell drawn from the map and a uniform position within it, and every later round reads only the last point
of the sample's own trajectory. Two other starts serve as references: the viewer's gaze at the first frame, and the frame
centre. Infinite Gaze runs without history in its 45-frame chunks, and the field alone draws every frame independently.
Each 2-s block of the observer's gaze that passes the DHF1K validity rule (\cref{sec:data}) is scored with the energy
score of the samples, in the bands of \cref{tab:wholeclip}. CondGaze is clearly better than Infinite Gaze in all 15
bands, by 0.20 to 0.79; in the first 2\,s on 12 of 12 DIEM, 61 of 68 DHF1K, 16 of 18 GazeCom and 182 of 213 LEDOV clips.
It is clearly better than the field alone in 7 of the 15 bands and never worse, and the field alone does not move like
eyes (below). Starting from a point of the field is as good as starting from the viewer's own first gaze, and clearly
better in the first 2\,s on DHF1K and LEDOV; it is clearly better than the frame centre in the first 2\,s on DHF1K,
GazeCom and LEDOV. The rounds leave no seam: 7.0 to 9.0\% of CondGaze's frame-to-frame steps in the first three frames of
a round are jumps, against 6.7 to 8.6\% in the rest of the round (examples in \cref{fig:wholevideo_progression}). Over the whole clip (\cref{tab:wholevideo}; each
observer's mean over its scored blocks, averaged over observers and then over 15 DIEM, 93 DHF1K, 18 GazeCom and 213
LEDOV clips), CondGaze is clearly better than Infinite
Gaze on all four test sets and than the field alone on DHF1K and LEDOV, and the three starts are level.

\paragraph{From the observed gaze.} On each DIEM test clip we took up to ten observers whose gaze is valid in the
second before frame 90 and 80\% valid in the two before (for Infinite Gaze's 3-s history), 73 observers in 13 clips (two
clips have none), and generated their gaze from frame 90 to the end of the clip, 26 to 142\,s, in 2-s rounds of 16
samples, each sample continuing its own trajectory. A round reads only the last frame of the sample's trajectory, or its
last second as in \cref{fig:horizon}; a cold start draws each sample's starting point from the field and gives the first
round no history (\cref{tab:h0}). The content-free prior is chained like CondGaze, Infinite Gaze continues its own
rollout in 45-frame chunks, and the field alone draws every frame independently. Each 2-s block of the observer's gaze
that passes the DHF1K validity rule (\cref{sec:data}) is scored with the energy score of the samples.

CondGaze does not drift (\cref{tab:wholeclip}). Its score after 30\,s (1.390) is below its score at 2--10\,s (1.542),
whereas the prior, which does not see the video, leaves the frame (73\% of its points after 30\,s) and reaches 3.080;
CondGaze's points stay inside it (99.7\%). Reading only the last frame is level with reading the last second in every
band (at most 1.0\% lower) and, after the first block, with a cold start: the observed gaze helps for the first 2\,s only
(by 0.138, 9 of 10 clips). CondGaze is clearly better than Infinite Gaze at 2--10\,s (by 0.377, 10 of 12 clips) and after
30\,s (0.235, 10 of 11), and better on average at 0--2\,s and 10--30\,s (7 of 10 and 8 of 13 clips; not clear). It is
clearly better than the field alone in the first block and after 30\,s (0.051, 8 of 11 clips) and level in between, but
the field alone does not move like eyes: after 30\,s, the Wasserstein-1 distance of its frame-to-frame steps to the human
ones is 0.30 video heights, against 0.0017 for CondGaze and 0.010 for Infinite Gaze (as in \cref{tab:motion}). The rounds
leave no seam: after 30\,s, 8.5\% of CondGaze's frame-to-frame steps in the first three frames of a block are jumps,
against 8.2\% in the rest of the block (humans 7.0\% and 8.0\%, Infinite Gaze 12.9\% and 11.1\%). Other observers remain
clearly better in every band, by 0.24 to 0.45.

\paragraph{On Infinite Gaze's benchmark.} Of the 15 videos of its benchmark (\cref{sec:supp_ig}), 8 are DIEM training
clips of CondGaze. On the other 7 (four from DIEM validation, three from DIEM test), we generated one scanpath per
participant with CondGaze from the gaze before frame 90 of the same ten participants as Infinite Gaze (the longest valid
run, at most 30 frames), chained as above to the length of Infinite Gaze's rollouts, and scored it with the authors'
evaluation code. CondGaze has the lower DTW and discrete Fr\'echet distances and the higher maximum temporal correlation,
both as the mean and as the best of the ten scanpaths (\cref{tab:wholeclip_ig}); per video, it has the lower DTW on 6 of
the 7, the higher correlation on 5 and the lower Fr\'echet distance on 5.

\section{Movement scale on GazeCom}
\label{sec:supp_diagnose}

CondGaze is clearly better than CondGMM on DIEM, DHF1K and LEDOV but level on GazeCom (1.972 against 1.989). To see why, we
declared a descriptive diagnostic before computing it: the net 2-s displacement of the observers and of the samples, the
share of windows in which the observer moves beyond all 16 samples, the energy score of the samples with their
displacements dilated by a fixed factor, and the difference to CondGMM by tercile of the observer's displacement
(\cref{tab:diagnose}). The validation partitions are the primary data; on GazeCom the forecasts of \cref{tab:results}
were regenerated exactly and nothing was chosen on them.

GazeCom viewers move farther: 0.48 video heights in 2\,s on average, against 0.30 on DIEM val and 0.26 on DHF1K val, and
the observed second already shows it (its net displacement is 47\% larger than on DIEM val). CondGaze's samples move 11
and 18\% less than the observers on the validation partitions, which costs little there (its best dilation factor is
1.1), but they cover only 67\% of the GazeCom observers' displacement, and the observer moves beyond all 16 samples in
22\% of the GazeCom windows, against 5.9\% for a calibrated forecast. CondGMM's samples are overdispersed on DIEM and
DHF1K (they move 29\% and 22\% more than the observers and rarely leave one beyond all of them), which is penalized there
(on DIEM val CondGaze is clearly better in every tercile of displacement) and pays off on GazeCom, where the two are level
in every tercile. Reading the movement scale from one observed second thus falls short where viewers move much farther
than in the training data; every forecaster trained on DIEM and DHF1K shares this, except the overdispersed CondGMM
(\cref{tab:calibration}).

\paragraph{Online calibration.} A deployed forecaster learns two seconds later where the viewer went. We declared an
adaptive conformal correction~\cite{gibbs2021adaptive} before computing it: the samples' displacements from the last
observed point are scaled by $c$, starting at 1; once a window's 2\,s have elapsed, $\log c$ grows by $\eta$ if the viewer's
net displacement exceeded all 16 samples', shrinks by $\eta$ if it fell short of all of them, and is clipped to
$[\log 0.5,\log 2]$. The windows are streamed in clip order and, within a clip, in time; $\eta=0.05$ was fixed in advance.
On GazeCom, $c$ rises to 1.38 on average and the share of viewers beyond all samples falls from 22.4 to 8.5\% (8.3\%
below all), and the rank histogram's distance from uniform from 0.225 to 0.080 (\cref{tab:online_cal}); the energy score,
however, does not improve (1.986 against 1.972, no meaningful difference), and with $\eta=0.1$ it is clearly worse on
GazeCom and LEDOV. In-domain (DIEM and DHF1K, validation and test), the correction changes little. Online
recalibration thus fixes the spread's calibration on new footage but not its accuracy.

\section{Field transfer to DHF1K}
\label{sec:supp_transfer}

CondGaze is level with composition on DHF1K test, and on DHF1K val removing the field memory costs little (0.016, not a
clear difference; on DIEM val it costs 0.043). We measured, on the validation viewers' gaze, the information of the maps over
the uniform map (nats per gaze point, from the population negative log-likelihood), and that of each clip's static map,
the field averaged over the clip, which keeps where people look but not when (declared before the second part was
computed). On DIEM val the field gains 1.67 nats and its static map 1.10, so 0.57 nats are timing; on DHF1K val the field
gains 1.36 and its static map 1.24, so only 0.13 nats are timing. A field trained with the same recipe on the 540 DHF1K
training clips gains no more on DHF1K val (1.34, timing 0.09), and less on DIEM val (1.48). The little timing information
that the maps carry on DHF1K is thus a property of its gaze, not a failure of the field to transfer, and a better field
would not close the gap; we did not change the method.

\section{EndoGaze: data and protocol}
\label{sec:supp_endogaze}

We use the retrospective sessions of EndoGaze~\cite{zhu2025eyetracking} without CADe: one 33-min stimulus of 60
colonoscopy clips separated by black gaps, read by 15 observers with an eye tracker at 30\,Hz. Gaze is the binocular
midpoint when both eyes are valid, and we keep the endoscopic viewport ($1270{\times}1080$ of the $1920{\times}1080$ screen;
the rest shows the recorder's interface). Without a correction, the saccade rate of the readers dips 130 to 200\,ms after
clip onsets, against about 100\,ms for saccadic inhibition after a display change; we therefore shift gaze by two frames
(0.067\,s), fixed before any window or model was built. The clips are split, stratified by polyp presence, into 36
training, 12 validation and 12 test clips (25, 8 and 8 with a polyp); every reader appears in every partition. Windows
follow the DHF1K rule (720 validation and 747 test windows). Every fine-tuned model starts from its frozen weights and
trains for 5k steps on batches of which half are EndoGaze training windows (4{,}526) and half are its own training
windows, with AdamW at $5\cdot10^{-5}$; the checkpoint (1k, 2k or 5k steps) is selected on validation. Infinite Gaze is
fine-tuned the same way with its own loss, batch size and window format (2{,}195 windows of 4.5\,s, the other half
from the DIEM training clips). Composition tilts the
fine-tuned prior by the EndoGaze field, and the kernel's mixture is refitted on the EndoGaze training windows, each with
$\beta$ selected on validation ($1\,\mathrm{s}^{-1}$ and 0.57); the field alone draws every target frame independently
from the EndoGaze field. On the validation windows, CondGaze scores 1.016 with maps of the DIEM field (zero-shot) and 0.981 with maps of the
EndoGaze field, and fine-tuned 0.945, 0.937 and 0.935 after 1k, 2k and 5k steps (selected). Infinite Gaze, trained on 16:9
video, is given the full screen that the readers saw and scored in the viewport; fine-tuning lowers its validation score
from 1.289 to 1.189 (1k steps, selected). The polyp metric uses the boxes of the dataset's detector inside annotated polyp
intervals. A first definition, whether the reader looks into the box at any time in the 2\,s, was positive in 92\% of the
validation windows and therefore uninformative; it was replaced, on validation data and before any test score, by the
gaze in the box at a fixed horizon. A CADe system would ask whether the reader's gaze will be on the detector's box,
enlarged by 0.05 video heights, one second later. Scored by the fraction of samples in the box over 348 test windows (59\%
positive), CondGaze reaches an AUC of 0.750, level with composition, the kernel and the prior (0.743 to 0.755) and clearly
above CondGMM (0.724), Infinite Gaze (0.701) and staying still (0.647); two seconds ahead it has the highest AUC, clearly
above composition and the kernel (0.801 against 0.766 and 0.765; \cref{tab:endogaze}).

\section{Counterfactual forecasts on EndoGaze}
\label{sec:supp_counterfactual}

The stimulus of EndoGaze exists twice: as the plain video and with the detector's boxes and confidence labels drawn in,
the two being pixel-identical elsewhere. 15 readers watched the plain video (\cref{sec:supp_endogaze}) and 22 the boxed
one, 11 of them both; the boxed sessions were recorded about two weeks later. The study was declared in two steps, the
second before any gaze of the boxed sessions was used.

\paragraph{Does a field see the boxes?} The boxed video was cut, cropped and passed through the feature extractors like
the plain one. On the 12 validation clips, the EndoGaze field of \cref{sec:supp_endogaze}, trained on the plain video,
gives the region of a box less mass when the box is drawn (0.387 against 0.475, lower in each of the 8 clips with a box):
it reads the drawn box as hiding the lesion. The DIEM field gives it more (0.365 against 0.312), short of the declared 20\%.
A field that never saw the intervention does not predict its effect, so the field and CondGaze were trained on both
versions.

\paragraph{Timing, training and selection.} The boxed sessions' gaze is processed as the plain ones'. A timing check
against the plain readers' consensus gave 15 of the 22 boxed sessions offsets of $-$20 to +16 frames, outside the plain
readers' spread ($\pm$6 frames); estimated on the training clips, they were removed before any window was built, after
which every boxed session agrees with the plain readers within $\pm$6 frames on the validation clips. The field recipe is
trained on the 36 training clips with both versions, each reader's gaze against the features of the video that reader
saw. CondGaze is fine-tuned from the reported model as in \cref{sec:supp_endogaze} on the training windows of both
versions, each with the maps of its video; composition tilts the fine-tuned prior by the same field. CondGaze's checkpoint
(5k steps) and composition's $\beta$ (1\,s$^{-1}$) were selected on 15 validation onsets (72 plain and 77 boxed windows).

\paragraph{Windows and measures.} A window ends its observed second at the onset of a box inside an annotated polyp
interval, after at least 1\,s without one, so that both groups of readers saw the same video before the forecast; readers
follow the gap-tolerant window rule. The predicted pull of a forecaster is the share of its samples in the enlarged box
with boxed-video maps minus that with plain-video maps; the measured pull is the share of the boxed-video readers' gaze in
the box minus that of the plain-video readers, over every reader with a valid sample (\cref{tab:counterfactual}).

\paragraph{Further results.} Single onsets are measured with about five readers per version and onset, so the predicted
and measured pulls of single onsets correlate only weakly (for CondGaze, $r$ from $-$0.42 to 0.47 across horizons). CondGaze
predicts a smaller pull when the reader's last observed point already lies in the box region (0.09 against 0.16 at 1\,s),
as measured ($-$0.22 against +0.17), but only 2 to 4 onsets have such readers and the field alone predicts a similar
difference.

\begin{figure*}[t]
\centering
\includegraphics[width=\textwidth]{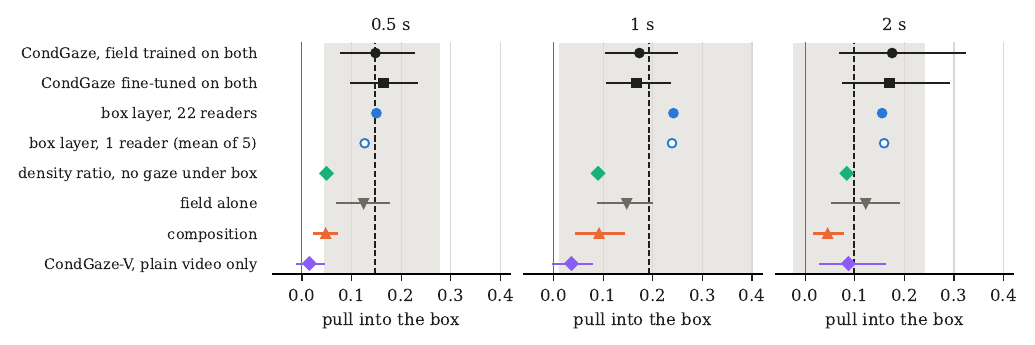}
\caption{\textbf{Predicted pull of the box against the measured one} (EndoGaze test, windows of both arms, mean over
clips). Grey band and dashed line: the measured pull and its clip-bootstrap 95\% interval; bars: the same interval of a
prediction where it was computed. Field trained on both, fine-tuned on both and CondGaze-V: \cref{tab:counterfactual};
box layer and density ratio: the plain-only CondGaze of \cref{tab:zeroshot} (open marker: mean over five single-reader
fits).}
\label{fig:pull}
\end{figure*}

\begin{figure*}[t]
\centering
\includegraphics[width=\textwidth]{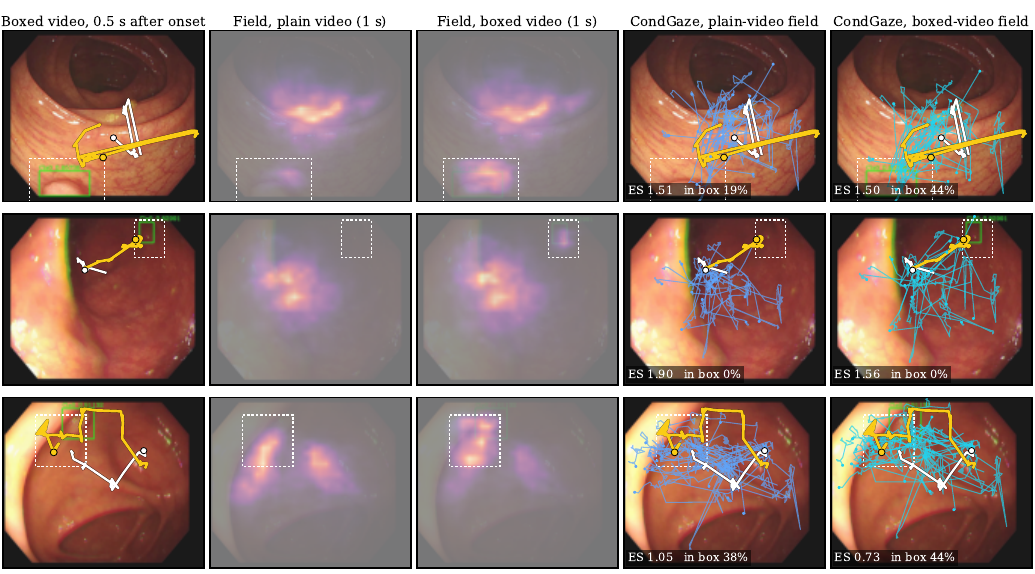}
\caption{\textbf{Counterfactual forecasts on EndoGaze, drawn.} Three CADe-session test windows of \cref{tab:counterfactual}
(distinct clips, drawn with a fixed seed among those whose box is on screen 0.5 and 1\,s after onset). The observed second
(white) ends at the onset of a detector's box (green, drawn in the video); yellow: the reader's actual next 2\,s; dashed:
the box 1\,s after onset, enlarged by 0.05 video heights. Middle: the field trained on both videos, read on the plain and
on the boxed video. Right: 16 samples (seed 0) of the fine-tuned CondGaze with each field; in box: the share of samples
inside the dashed box 1\,s after onset, whose difference, averaged over windows, is the pull of
\cref{tab:counterfactual}. In the middle row the boxed field marks the box, yet no sample reaches it within 1\,s.}
\label{fig:endogaze_examples}
\end{figure*}

\Cref{fig:endogaze_examples} draws three of the windows. \Cref{fig:pull} gathers the predicted pulls of every forecaster of \cref{tab:counterfactual,tab:zeroshot}. The measured
pull is known only to within a wide interval, so the evidence is the average pull and the contrasts between forecasters:
those reading a field that represents the box land on the measured pull at 0.5 and 1\,s, the box layer overshoots at
1\,s, and composition, the density ratio and the video-reading CondGaze-V fall short.

\section{CondGaze-V: a forecaster that reads the video}
\label{sec:supp_mediation}

CondGaze-V is a control for the transfer of \cref{sec:application}: it reads fixed video features instead of the field (\cref{sec:mediation}). It was
declared, with its comparisons, before it was trained.

\paragraph{Input.} For each cell of the $32{\times}32$ grid and each 4-Hz frame, CondGaze-V reads the 388 input channels of
the where-field (DINOv2-S, optical flow, UNISAL), standardized as for the field, projected onto the 32 leading principal
components of a PCA fitted on 128 random cells of every eighth frame of the 48 DIEM training clips and whitened. The 32
components keep 44\% of the variance; 8, first declared, kept 21\% and were replaced before any training. No component
that CondGaze-V reads was trained on gaze.

\paragraph{Model and training.} The memory is built as CondGaze's, at the same 13 times, from patches of $8{\times}8$ cells
and 32 channels; there are no lookups, which are values of the field. Everything else follows CondGaze: the label-free
prior as warm start, condition dropout, mirroring, the DIEM and DHF1K training windows and 40k steps. By the criterion of
\cref{sec:supp_selection}, the checkpoints at 10k, 20k, 30k and 40k steps score 1.050, 1.035, 1.032 and 1.040; the 30k
checkpoint was selected (CondGaze: 0.972; CondGaze with the field memory but no lookups: 0.985; without any memory:
0.999). On EndoGaze, it is fine-tuned from this checkpoint as CondGaze was (5k steps), on the plain video only or on both
versions, each window with the features of the video its reader saw.

\paragraph{Results.} On the CADe readers' windows (\cref{tab:counterfactual}), features of the boxed video improve both
models (from 1.407 to 1.067 when fine-tuned on both versions, from 1.426 to 1.269 on the plain video only): the
features change where a box is drawn, and the model trained on plain video uses part of that change. Fine-tuned on both
versions, CondGaze-V is not clearly better than the field alone (1.067 against 1.225, 5 of 8 clips) and predicts a pull of 0.12, 0.14 and
0.18 at 0.5, 1 and 2\,s; on the plain video only it predicts 0.01, 0.04 and 0.09, while CondGaze fine-tuned on the plain
video only predicts 0.15, 0.17 and 0.18.

\section{Interventions with little or no gaze recorded under them}
\label{sec:supp_zeroshot}

The counterfactual forecasts of \cref{sec:application} use a field trained on the gaze of all 22 readers of the boxed
video. A detection system knows where and when it draws its box, so the intervention can instead be written as an
explicit layer of the field, $\log M'(t)=\log M(V)(t)+\gamma(s)\,w(t)-\log Z$: the plain-video field (trained on plain
video only), plus a gain $\gamma$ on the box region $w(t)$ (the box enlarged by 0.05 heights, fractional cell overlap),
which depends on the time $s$ since the box appeared (an episode starts after at least 1\,s without a box; six bins of map
frames: 0, 1, 2, 3--4, 5--8, 9 and more). The six gains are fitted by maximum likelihood of the boxed sessions' gaze at the
4-Hz map frames of the training clips, from all readers or from the sessions of 1 or 3 readers (five random draws each).
Everything was declared before it was computed; the trajectory model is never retrained.

The fitted gain rises from 1.25 at the onset to 2.17 after 0.5\,s, when looking at a cell of the box is 8.8 times as
likely as without it, and falls to 0.53 after 2.25\,s; fits on a single reader have the same shape. On test
(\cref{tab:zeroshot}), the plain-only CondGaze reading the layered field forecasts the boxed sessions at 0.971, clearly
better than with the plain field (1.243, all 8 clips) and not clearly different from the retrained field (0.948, 4 of 8
clips); fitted on one reader, it scores 0.979 on average (0.928 to 1.022 over the draws), on three readers 0.964, every
draw clearly better than the plain field and none clearly worse than the retrained field. It predicts 0.15, 0.24 and 0.16
of the samples pulled into the box at 0.5, 1 and 2\,s (windows of both arms, as \cref{tab:counterfactual}), against 0.15,
0.19 and 0.10 measured. The layer also answers questions no recorded session can: on the boxed sessions' windows, drawn
0.5\,s later, the same box is predicted to pull 0.03 of the samples at 0.5\,s instead of 0.14; shifted by its own width away from the polyp, 0.04 to 0.10
at 1\,s instead of 0.21 (descriptive).

Without any gaze under the box, its effect may be carried from a general attention model $G$ that has seen other
videos, as a density ratio: the plain-video field becomes $M(V)\,G(V')/G(V)$. Of the two declared choices of $G$, UNISAL's
map alone and the DIEM field, both give the box region at least 20\% more mass on validation (1.51 and 1.21 times); the
UNISAL ratio forecasts the boxed sessions clearly worse than the plain field and was dropped, the DIEM-field ratio was
scored on test: 1.108, clearly better than the plain field (8 of 8 clips), 46\% of the way to the retrained field, with
about half the measured pull (0.05 and 0.09 at 0.5 and 1\,s).

\section{Other viewers of the same video}
\label{sec:supp_crowd}

By field mediation, the field is the only interface between the video and CondGaze, so a better estimate of where people
look can replace it without retraining. We test this with the gaze of $K$ other recorded viewers of the same video (earlier
readers of a recorded colonoscopy, earlier audiences of a clip), declared with its comparisons before any of it was
computed.

\paragraph{Updated maps.} For the windows of a viewer, $K$ other viewers of the clip are drawn once (the viewer excluded).
At each 4-Hz map time, each of them contributes their valid gaze samples within $\pm4$ frames, weighted to total 1 per
viewer, to a $32{\times}32$ histogram, which is blurred by a Gaussian of $b$ cells and normalized ($C$). With $K'$ the
number of these viewers with a valid sample there, CondGaze reads $(1-\lambda)M+\lambda C$, $\lambda=K'/(K'+\kappa)$, in
its memory and lookups; composition and the tilted kernel are steered by the same maps. Their gaze over the whole clip is
used, as earlier recordings would be. DHF1K has four viewers per video in the available gaze, so $K\le3$ there.

\paragraph{Selection.} On DIEM val and DHF1K val at $K=2$, by the criterion of \cref{sec:supp_selection}, over
$\kappa\in\{1,4,16\}$ and $b\in\{1,2\}$: CondGaze selects $\kappa=4$, $b=2$ (criterion 0.934, against 0.972 with the field
alone), composition and the kernel $\kappa=1$, $b=2$ (1.001 and 1.050). Every $K$ uses these values; EndoGaze uses them with
the fine-tuned models and the EndoGaze field. On validation at $K=2$, CondGaze improves from 1.221 to 1.174 on DIEM and
from 1.151 to 1.105 on DHF1K, both clear.

\paragraph{Results.} \Cref{tab:crowd_full} gives every declared comparison. The viewers' own trajectories are poor samples
for another viewer (their score is 1.3 to 1.9 times CondGaze's): the information helps through the field, not as
forecasts. On DHF1K, whose maps carry little timing information (\cref{sec:supp_transfer}), and on LEDOV, the gains are
small and not clear at any $K$.

\section{Live forecasting}
\label{sec:supp_live}

CondGaze's memory and lookups read the field up to 2\,s after the anchor, that is, the video of the forecast window. This
holds for recorded video, as in our experiments, but not during a live procedure. The field's map of a frame uses that
frame and the previous one only (DINOv2 per frame, flow from the previous frame), so a live forecaster can read the maps
up to the anchor and must anticipate the rest. This test was declared before any of it was computed.

\paragraph{Anticipatory field.} For $k=1,\dots,9$ map frames (2.25\,s ahead of the last map frame $a$ at or before the
anchor), $\log\hat M_{a+k}=\log\operatorname{softmax}(\log M_a+h_k)$, where $h$ is a $3{\times}3$ convolution (width 64)
over 32 PCA channels of the field's inputs and the log maps of the frames $a-3,\dots,a$ (1\,s of video), followed by a
$1{\times}1$ convolution to the nine horizons. It is zero-initialized, so it starts as persistence ($\hat M_{a+k}=M_a$),
and trained on the DIEM training clips to match the field's own later maps (KL; no gaze). At 2.25\,s its KL to the actual
map is 0.80 nats on DIEM val, against 1.12 for persistence (DHF1K val: 0.56 and 0.69). For EndoGaze, whose forecasters
read the EndoGaze field, it is fine-tuned in the same way on that field's maps of the training clips: 0.31 nats on
EndoGaze val at 2.25\,s, against 0.37 before fine-tuning and 0.42 for persistence.

\paragraph{Selection.} On validation (criterion of \cref{sec:supp_selection}), CondGaze scores 0.972 reading the actual
maps, 1.118 reading persistence maps and 1.091 reading the anticipated maps. Fine-tuned for 5k steps to read the
anticipated maps of its training windows, it scores 1.066; this is the live CondGaze. Composition and the tilted kernel
read the same anticipated maps. On EndoGaze, the live CondGaze is fine-tuned further with the recipe of the EndoGaze
CondGaze (\cref{sec:supp_endogaze}) on anticipated maps. On EndoGaze val it scores 0.980 at 2k steps (selected among 1k, 2k and 5k), against 0.986
for the EndoGaze CondGaze reading the anticipated maps unchanged and 0.935 reading the actual maps.

\paragraph{Results.} Live, CondGaze loses 0.6\% (GazeCom, no meaningful difference) to 9.2\% (DIEM) against reading the
recorded video (\cref{tab:live}). With the same maps it is clearly better than composition on DIEM, GazeCom and LEDOV and
than the tilted kernel on all four video test sets. On these three sets it also matches or beats both of them reading the
recorded video. On EndoGaze, live forecasting costs 0.6\% (1.031 against 1.025, no clear difference); the live
CondGaze is clearly better than the kernel given the same maps, and level with composition given them and with both
reading the recorded video.

\begin{table}[t]
\centering
\footnotesize
\setlength{\tabcolsep}{3.5pt}
\begin{tabular}{@{}lccccc@{}}
\toprule
 & DIEM & DHF1K & GazeCom & LEDOV & EndoGaze \\
\midrule
\multicolumn{6}{@{}l}{\textit{Recorded video: the field up to 2\,s ahead}} \\
\quad CondGaze & 1.178$^{\circ}$ & 1.117$^{\circ}$ & 1.972 & 1.251$^{\circ}$ & 1.025 \\
\quad Composition & 1.322 & 1.132$^{\circ}$ & 2.135$^{\ast}$ & 1.350$^{\ast}$ & 1.033 \\
\quad Tilted kernel & 1.355$^{\ast}$ & 1.166 & 2.068$^{\ast}$ & 1.338$^{\ast}$ & 1.040 \\
\multicolumn{6}{@{}l}{\textit{Live: the field up to the anchor, anticipated after it}} \\
\quad CondGaze$^{\dagger}$ & 1.286 & 1.174 & 1.985 & 1.301 & 1.031 \\
\quad Composition & 1.398$^{\ast}$ & 1.200 & 2.127$^{\ast}$ & 1.378$^{\ast}$ & 1.042 \\
\quad Tilted kernel & 1.437$^{\ast}$ & 1.235$^{\ast}$ & 2.075$^{\ast}$ & 1.380$^{\ast}$ & 1.061$^{\ast}$ \\
\bottomrule
\end{tabular}
\caption{\textbf{Live forecasting} (test, ES, three seeds). Live, the maps after the anchor are those the
anticipatory field predicts from the past second of video, for all three forecasters. $^{\dagger}$Fine-tuned to read them
(EndoGaze: on the EndoGaze field, as the forecasters of \cref{tab:endogaze}). $^{\ast}$/$^{\circ}$: clearly
worse/better than live CondGaze under the rule of \cref{tab:deltas}.}
\label{tab:live}
\end{table}

\paragraph{Latency.} One forecast of 16 samples for one window takes 0.95\,s on a V100 GPU with the 32 noise levels used
throughout and 0.23\,s with 8, at which the validation criterion is 0.971 instead of 0.972, though the movement differs (DIEM val, Wasserstein-1 to the observers: 10 times for steps, 2.5 times for dwell times and jump amplitudes, 0.45 times for net displacement); the anticipatory field adds
0.4\,ms per anchor (CUDA-synchronized, median of 30 runs), from cached features: their extraction (DINOv2, flow, UNISAL) is not timed.

\section{A published saliency model as the field}
\label{sec:supp_unisal}

By field mediation, any map of where people look can replace the field without retraining, provided it resembles the maps
the forecaster has read. UNISAL~\cite{droste2020unified}, one of the field's inputs, gives such maps: its released model
(trained on DHF1K videos 1--600, none of our DHF1K test videos) at the field's 4-Hz frames, normalized per frame and mixed
with $10^{-6}$ of the uniform map. Declared before it was computed, the unchanged CondGaze, composition and tilted kernel
read these maps on the four test sets (\cref{tab:unisal}). Every forecaster is worse than with the field, CondGaze by 5.5
to 11.9\%. Given the same UNISAL maps, CondGaze is clearly better than composition on DIEM, GazeCom and LEDOV and than the
kernel on DIEM, and level otherwise. The forecaster reads another model's maps as intended, but the field it was trained
with is the better input, mainly through its DINOv2 features (\cref{tab:ablation_main}).

\begin{table}[t]
\centering
\footnotesize
\setlength{\tabcolsep}{1.7pt}
\begin{tabular}{@{}lcccccccc@{}}
\toprule
 & \multicolumn{2}{c}{DIEM} & \multicolumn{2}{c}{DHF1K} & \multicolumn{2}{c}{GazeCom} & \multicolumn{2}{c}{LEDOV} \\
\cmidrule(lr){2-3}\cmidrule(lr){4-5}\cmidrule(lr){6-7}\cmidrule(l){8-9}
Maps & field & UNIS. & field & UNIS. & field & UNIS. & field & UNIS. \\
\midrule
CondGaze & 1.178 & 1.318 & 1.117 & 1.234 & 1.972 & 2.081 & 1.251 & 1.340 \\
Composition & 1.322 & 1.398$^{\ast}$ & 1.132 & 1.246 & 2.135 & 2.212$^{\ast}$ & 1.350 & 1.418$^{\ast}$ \\
Kernel & 1.355 & 1.402$^{\ast}$ & 1.166 & 1.234 & 2.068 & 2.114 & 1.338 & 1.366 \\
\bottomrule
\end{tabular}
\caption{\textbf{A published saliency model as the field} (test, ES, three seeds). The unchanged forecasters read
UNISAL's maps~\cite{droste2020unified} (UNIS.) instead of the field's. $^{\ast}$: clearly worse than CondGaze reading the same
UNISAL maps under the rule of \cref{tab:deltas}; CondGaze with UNISAL's maps is clearly worse than with the field on all
four sets.}
\label{tab:unisal}
\end{table}

\section{LEDOV: data}
\label{sec:supp_ledov}

LEDOV~\cite{jiang2018deepvs} provides, for each of 538 videos, the fixations of 32 observers who free-viewed them on a
Tobii TX300 (onset, duration and position in video pixels, time 0 at video onset). Our models run at 30\,Hz, so we use the
213 videos whose frame rate is exactly 30, chosen from the video metadata alone, with all observers. A frame takes the
position of the fixation that covers its centre. Between fixations, 17\% of the frames would be empty, mostly during
saccades (median gap 33\,ms; 89\% of the gaps last at most 100\,ms), and the window rule of \cref{sec:data} would then keep
mainly windows without saccades. Before any window was built, we therefore interpolated gaps of at most 100\,ms linearly
between the two fixations; longer gaps (blinks, track loss) stay invalid. The resulting paths are piecewise constant
during fixations, without the samples of saccades or smooth pursuit of raw gaze. We kept the released timing; as a check, the
saliency of the UNISAL map at the observers' gaze peaks when gaze is 8 frames (270\,ms) later than the map's frame, against
3 frames on DIEM, whose timing we verified, so LEDOV gaze may lag its video by about 0.17\,s, less than one step of the
4-Hz field.

\section{The DGaze-style baseline}
\label{sec:supp_dgaze}

DGaze~\cite{hu2020dgaze} and FixationNet~\cite{hu2021fixationnet} forecast gaze in virtual reality from past gaze, head
motion and a saliency map with convolutional encoders and fully connected layers. Our adaptation has no head motion. A
2-D CNN (three blocks of $3{\times}3$ convolutions and $2{\times}2$ pooling, 32 to 64 channels) reads the 13 field maps of
CondGaze's memory together with a map of the last observed point; a 1-D CNN reads the observed second; three fully
connected layers regress the 60 future displacements. It is trained on CondGaze's windows and maps by squared error
(AdamW, learning rate $10^{-3}$, 40k steps, EMA checkpoints). Its forecast adds to the regressed mean 16 residual
trajectories drawn from those of the same checkpoint on all validation windows, an empirical predictive distribution; using
the validation residuals can only favour it. The checkpoint at 10k steps had the lowest validation criterion (1.011,
against 1.034 to 1.066 later and 0.972 for CondGaze). Without residuals, its 16 samples coincide, and CondGaze's energy
score is 27 to 29\% lower than its score on every test set ($\Delta$ as in \cref{tab:results}).

\section{Qualitative examples}
\label{sec:supp_qualitative}

\begin{figure*}[t]
\centering
\includegraphics[width=\textwidth]{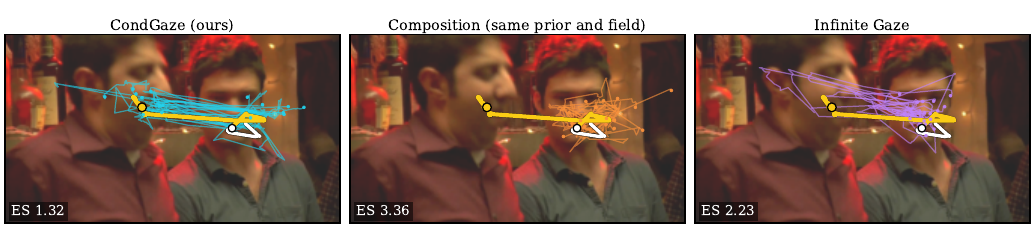}
\caption{\textbf{Where will this viewer look in the next two seconds?} The window of \cref{fig:mediation_teaser}. From
one second of a viewer's gaze (white, ending at the white dot) and the video, each method draws 16 possible
continuations (thin lines, dots at their ends); yellow: what the viewer actually did. CondGaze learns to read a
where-field predicted from the video; composition steers the same eye-movement prior with the same field at sampling
time; Infinite Gaze is a published video gaze generator. The energy score (ES, lower is better) rewards samples that are
close to the actual path and spread like the real uncertainty.}
\label{fig:teaser}
\end{figure*}

The windows of \cref{fig:teaser,fig:qualitative} were chosen to illustrate the methods' behaviour; the failure case comes from the worst decile of CondGaze's scores, and in it every method
misses a long sweep across the scene.

\section{Trajectory distances: full results}
\label{sec:supp_seq}

This secondary analysis was declared before it was computed. The forecasts of \cref{tab:main} were regenerated with the
same models, windows and seeds; their energy scores reproduce those of \cref{tab:main} exactly. Each of the 16 samples is
compared with the observer's next 2\,s by dynamic time warping~\cite{sakoe1978dynamic} and the discrete Fr\'echet
distance~\cite{eiter1994computing}, and the 16 distances of a window are summarized by their mean or their minimum. The
minimum plays the role of minADE and minFDE in trajectory forecasting, the best of $K$ samples, with DTW and Fr\'echet
in place of the frame-wise and final displacement errors.
\Cref{tab:seq} gives the test partitions and \cref{tab:seq_val} the validation partitions. On DIEM and DHF1K test,
CondGaze's best sample is the closest under both distances, whereas the averages over samples cannot tell it from staying
still on DIEM. On DIEM val, CondGaze is
clearly better than every baseline under the two best-of-16 distances, and than every baseline but composition under the
two averages; on DHF1K val, as on DHF1K test, composition is clearly better under the two averages over samples and
CondGaze under both best-of-16 distances. \Cref{tab:motion} compares four
movement statistics of the samples with those of the observers, and \cref{tab:seq_comparisons} lists every comparison
with CondGaze.

\section{Data, ethics and broader impact}
\label{sec:supp_ethics}

\paragraph{Human data.} All gaze recordings come from public datasets recorded and released by their creators for
research: DIEM~\cite{mital2011clustering}, DHF1K~\cite{wang2018revisiting}, GazeCom~\cite{dorr2010variability},
LEDOV~\cite{jiang2018deepvs} and EndoGaze~\cite{zhu2025eyetracking}, whose participants took part under the consent and
review procedures described in those publications. We collected no new data from people, so no further institutional
review was sought; we use the released gaze coordinates only, with no information that identifies a participant.

\paragraph{Possible misuse.} A forecast of where a particular viewer will look next could be used to place content
where it captures attention, for instance advertising, or, with other signals, to profile viewers from their gaze. In
endoscopy, gaze forecasts are a research tool for designing detector prompts: they must not replace detection, nor be
used to assess individual clinicians, without clinical validation. CondGaze forecasts from an observed second of gaze
and keeps no model of a person beyond it. Gaze it generates for whole videos is synthetic and must not be presented as
recorded data.

\end{document}